\documentclass{article}
\usepackage[preprint]{tmlr}

\usepackage{amsmath,amssymb,amsfonts}
\usepackage{graphicx}
\usepackage{booktabs}
\usepackage{array}
\usepackage{multirow}
\usepackage{xcolor}
\usepackage{caption}
\usepackage{subcaption}
\usepackage{enumitem}
\usepackage[section]{placeins}   
\usepackage{microtype}
\usepackage{pifont}
\usepackage{url}
\usepackage[hidelinks]{hyperref}

\graphicspath{{figures/}}

\newcommand{\sigh}{\sigma_h^2}
\newcommand{\sigch}{\sigma_{ch}^2}
\newcommand{\sigchz}{\sigma_{ch,0}^2}
\newcommand{\sight}{\tilde{\sigma}_h^2}
\newcommand{\sighct}{\tilde{\sigma}_{ch}^2}
\newcommand{\Str}{S_{\mathrm{train}}}
\newcommand{\Sstar}{S^{\ast}}
\newcommand{\Sg}{S^{\ast}_{\mathrm{grad}}}
\newcommand{\Sa}{S^{\ast}_{\mathrm{adam}}}
\newcommand{\Bc}{B_{\mathrm{crit}}}
\newcommand{\Bcg}{B_{\mathrm{crit}}^{\mathrm{grad}}}
\newcommand{\Bca}{B_{\mathrm{crit}}^{\mathrm{adam}}}
\newcommand{\Tr}{\mathrm{Tr}}
\newcommand{\Cov}{\mathrm{Cov}}
\newcommand{\nats}{\,\mathrm{nat}}

\title{Critical Sequence Length: A Note on How Document\\ Structure Bounds Gradient-Noise Reduction}

\author{%
  \name Sunny Guha\thanks{Work done in a personal capacity, outside the author's role at Oracle. Correspondence: \texttt{sunnyguha91@hotmail.com}.} \email sunny.guha@oracle.com \\
  \addr Oracle
}

\begin{document}
\maketitle

\begin{abstract}
LLM pre-training commonly treats every token in a training sequence as an independent sample of the gradient. Under this assumption, gradient noise scales as $1/(BS)$ for batch size $B$ and sequence length $S$, so $B$ is halved whenever $S$ is doubled. We show that this rule breaks down beyond a certain length, and that the point where it breaks down can be measured. Guided by a simple model of how gradient noise arises in next-token training, we split the noise into two parts: a per-token term that averages away as $1/S$, and a floor, caused by correlations between tokens of the same document, that does not. The two meet at a \emph{critical sequence length} $\Sstar$. Below it, longer sequences reduce gradient noise; above it, they add context but barely reduce the noise. We test this picture on GPT models from 125M to 1B parameters, trained on short web documents (FineWeb-Edu) and on whole books (Project Gutenberg), and find that it fits well, with informative exceptions on books and on artificially chopped data. Three findings stand out. First, $\Sstar$ is set by the data: it depends on the documents and on how they are packed into sequences, and chopping documents into short pieces halves the floor. Second, the critical length measured on the updates that AdamW actually applies is largely stable across model sizes and training time (and, at 1B, across corpora) and grows only with the training length, whereas the raw-gradient version varies widely. Third, validation loss is lowest when training near this length and changes little beyond it, but downstream performance is more fragile: it drops modestly as more documents are packed into each sequence and collapses when documents are chopped into short pieces. Intra-document attention masking keeps the critical length stable under heavy packing and lowers the loss. These results lead to a simple, regime-aware rule for trading batch size against sequence length.
\end{abstract}

\makeatletter
\if@accepted
\begin{center}
\small Code: \url{https://github.com/sol0invictus/nanoScaling/tree/main/experiments/sequence_scaling}
\end{center}
\fi
\makeatother

\section{Introduction}
\label{sec:intro}

The training context lengths of LLMs have grown steadily, and pre-training runs now routinely train on sequences of several thousand tokens before extending to longer contexts \citep{xiong2024effective,fu2024data,gao2024prolong}. Changing the training sequence length $S$ changes the optimization problem, and in particular the noise in each gradient step. Practitioners typically account for this with a rule of thumb inherited from the gradient-noise and scaling-law literature \citep{mccandlish2018empirical,shallue2019measuring,kaplan2020scaling}: the per-step gradient variance scales as $1/(BS)$, where $B$ is the number of sequences in the batch, so the batch should be \emph{halved whenever the sequence length is doubled} to keep the update noise fixed. This rule treats the $S$ tokens of a packed training sequence as $S$ independent examples, and recent convergence analyses adopt the same assumption explicitly, modeling the gradient variance as $\sigma_\star^2/(BS)$ \citep{islamov2026batch}.

In autoregressive pre-training, however, tokens are not independent. Tokens within the same document share context, so their gradients are correlated, and correlated gradients are known to limit the benefit of averaging \citep{yin2018gradient}. The practical consequence has received little attention. Beyond some sequence length, increasing $S$ no longer reduces the per-step gradient noise, while the $1/(BS)$ rule continues to prescribe a smaller batch. Applied in this regime, the rule shrinks the batch more than necessary: the run takes more optimizer steps for the same number of tokens, each with a noisier update, and gains little in return.

Choices about sequence length are made mostly by experience. Practitioners pick a training length, grow it in stages, and adjust the batch along the way, and these choices often work well in practice, but the mechanism behind them is rarely examined. In this note, we try to explore and understand that mechanism. We characterize the transition described above: where it occurs, what controls it, and what it implies for training. Our central finding is the \textbf{critical sequence length} $\Sstar$, the sequence length beyond which gradient noise stops falling as $1/S$. We measure it across three model sizes (125M, 350M and 1B parameters), training budgets of $10$ to $40$ tokens per parameter, and two corpora with very different document lengths: FineWeb-Edu, which consists of short web documents, and Project Gutenberg, which consists of whole books. We then relate it to validation loss, downstream performance, and the choice of batch size.

Our study is empirical, but it is guided throughout by theory. From a simple model of how gradient noise arises in next-token training, we derive a closed-form expression for the noise as a function of $B$ and $S$ (Eq.~\ref{eq:decomp}). It determines what we measure and how we interpret each fitted quantity, and it makes testable predictions, such as $1/B$ scaling and a floor that moves with the data, which we verify directly. Where the model does not fit, as on very long documents or artificially chopped data, we report the failure and rely on more robust measurements. Our goal is not a new training recipe but an understanding of the \emph{dynamics} of gradient noise in pre-training: how it depends on batch size, sequence length, model size and data, and how it evolves during training. These dynamics turn out to be richer than a single scaling law. The critical length shifts during training, depends on how documents are packed into sequences, and differs markedly between the raw gradient and the update that AdamW actually applies.

The starting point is a decomposition of the gradient covariance. We model each token's gradient covariance with a diagonal part $\Sigma_h$ shared by all tokens and an off-diagonal part $\Sigma_{ch}$ that couples tokens in the same sequence. Under three simple assumptions (\S\ref{sec:derivation}), this yields the two-parameter form
\begin{equation}
\Tr\!\big(\Cov(g)\big)\cdot B \;=\; \frac{\sigh}{S} \;+\; \sigch\!\left(1-\frac{1}{S}\right),
\qquad \sigh=\Tr(\Sigma_h),\ \ \sigch=\Tr(\Sigma_{ch}).
\label{eq:decomp}
\end{equation}
The first term is the familiar $1/S$ averaging; the second is a floor that persists as $S$ grows. The two are equal at the \textbf{critical sequence length}
\begin{equation}
\Sstar \;=\; \sigh/\sigch .
\label{eq:sstar}
\end{equation}
Empirically, $\sigh$ exceeds $\sigch$ by about multiple orders of magnitude. For $S\ll\Sstar$ longer sequences continue to reduce the noise; for $S\gg\Sstar$ they add context but little gradient signal.

\paragraph{Contributions.} Our main contributions are as follows.
\begin{itemize}
  \item \textbf{A validated model of gradient noise (\S\ref{sec:decomp}).} We derive Eq.~\ref{eq:decomp} and test it on about $15{,}000$ gradient-covariance measurements. It fits every FineWeb-Edu run ($R^2\ge0.93$), the noise scales as $1/B$ from $B{=}1$ to $B{=}64$, and in $S$ it follows two regimes rather than a single power law.
  \item \textbf{The critical length is set by the data (\S\ref{sec:nu}).} We show that the floor, and therefore $\Sstar$, depends on the documents and how they are packed into sequences. Chopping documents into short pieces halves the floor in each of three seeds, while filtering for long documents does not raise it. We trace the floor to two factors: how often two tokens share a document, a property of the data, and how strongly they are correlated when they do, a property the model learns.
  \item \textbf{A stable, optimizer-aware critical length (\S\ref{sec:adam}).} We measure the critical length on the updates AdamW applies rather than on raw gradients. This version, $\Sa$, changes little across model sizes and training time, and at 1B across corpora, so it can be measured early, and it stays stable with tokens seen, although it grows with the training sequence length. The gradient-frame value, by contrast, varies by more than an order of magnitude across corpora and data, drifts through training, and becomes unreliable to fit at long training lengths.
  \item \textbf{Loss and downstream performance respond differently (\S\ref{sec:consequences}).} We find that validation loss is lowest when the training length is close to $\Sa$ and rises only slightly beyond it. Downstream scores are more fragile: they drop modestly as more documents are packed into each sequence (higher $\nu$) and collapse when documents are chopped into short pieces, far more than the loss suggests. Intra-document attention masking \citep{krell2021packing,zhao2024sequence} holds $\Sa$ near $1{,}000$ at every training length, even under heavy packing, and lowers the loss.
  \item \textbf{A regime-aware batch-size rule (\S\ref{sec:rule}).} We propose trading batch size for sequence length as $B\propto1/S$ only up to $\Sa$ and holding it fixed beyond. We quantify how much the standard rule over-shrinks the batch and give an $\Sa$-aware variant of sequence-length warmup \citep{li2022stability,pouransari2024dataset}.
\end{itemize}

The remainder of the paper is organized as follows. Section~\ref{sec:setup} describes the models, data and measurement protocol. Section~\ref{sec:decomp} derives and validates the decomposition. Section~\ref{sec:nu} examines how document structure sets $\Sstar$, and Section~\ref{sec:adam} introduces the more stable AdamW frame. Section~\ref{sec:consequences} relates $\Sa$ to loss, downstream performance and attention masking, and Section~\ref{sec:rule} derives the batch-size rule. Section~\ref{sec:related} reviews related work, and Section~\ref{sec:discussion} discusses limitations and concludes.

\section{Background and Setup}
\label{sec:setup}

\subsection{Gradient noise and the critical batch size}
For a mini-batch gradient $g_{\mathrm{avg}}$ with mean $\mu=\mathbb{E}[g_{\mathrm{avg}}]$, the expected squared norm splits into a signal term and a noise term:
\begin{equation}
\mathbb{E}\lVert g_{\mathrm{avg}}\rVert^2 \;=\; \lVert\mu\rVert^2 \;+\; \Tr\!\big(\Cov(g_{\mathrm{avg}})\big),
\label{eq:secondmoment}
\end{equation}
where $\lVert\mu\rVert^2$ is the gradient \emph{signal} and the trace term is the \emph{noise}. \citet{mccandlish2018empirical} use this split to define the critical batch size, the batch at which noise equals signal:
\begin{equation}
\Bc \;=\; \Tr(\Sigma)\,/\,\lVert\mu\rVert^2,
\qquad \Tr(\Sigma)=\Tr(\Cov)\cdot B,
\label{eq:bcrit}
\end{equation}
where $\Tr(\Sigma)$ is the per-sample noise, which does not depend on $B$. A related critical mini-batch size, separating a linear-scaling regime from a saturation regime, appears in \citet{ma2018power}.

Prior work reasons almost entirely about $B$ (\S\ref{sec:related}), and the sequence length $S$ is either left implicit or assumed to enter as $1/(BS)$. The two are also rarely varied independently: context-length extension usually raises $S$ and lowers $B$ in proportion at a fixed token budget per step \citep{xiong2024effective,fu2024data}, which is the diagonal convention we adopt (\S\ref{sec:grid}). Our starting point is that, for an autoregressive loss, $S$ needs its own treatment because tokens within a document are not independent.

\subsection{Models, data, and the training grid}
\label{sec:grid}
All models are GPT-style Transformer decoders \citep{vaswani2017attention,radford2019gpt2} with a LLaMA-style block \citep{touvron2023llama}: RMSNorm \citep{zhang2019rmsnorm}, RoPE \citep{su2021rope}, SwiGLU \citep{shazeer2020glu}, and tied embeddings \citep{press2017tying}. We train them with AdamW \citep{loshchilov2019adamw} under a cosine schedule \citep{loshchilov2017sgdr} from $3\!\times\!10^{-4}$ to $3\!\times\!10^{-5}$, with $\beta_1{=}0.9$ and weight decay $0.1$. Table~\ref{tab:models} lists the three scales and their per-scale settings.

The main corpus is FineWeb-Edu \citep{penedo2024fineweb}, with a mean document length of $\approx$1.1k tokens. We tokenize it with the GPT-2 byte-level BPE tokenizer \citep{radford2019gpt2,sennrich2016bpe} and pack it with \texttt{<|endoftext|>}-aligned best-fit packing \citep{ding2024fewer}. As a second corpus we use Project Gutenberg English, the source of the PG-19 long-document benchmark \citep{rae2020compressive}, whose mean document is $\approx$85k tokens. Training budgets span 10--40 tokens per parameter (TPP).

The core training grid is \emph{diagonal}: the per-step token budget is fixed at $B\!\cdot\!S=524{,}288$, so the batch at each training length is $B=524{,}288/\Str$. At 125M we add a row sweep (fixed $B$, varying $S$) and a column sweep (fixed $S$, varying $B$).

\begin{table}[!ht]
\centering
\caption{Model scales and per-scale training settings.}
\label{tab:models}
\small
\begin{tabular}{lccccc}
\toprule
Scale & Layers & $d_{\mathrm{model}}$ & Heads & $\beta_2$ & $\Str$ grid \\
\midrule
125M & 12 & 768  & 12 & $0.999$ & $\{1024,2048,4096,8192\}$ \\
350M & 24 & 1024 & 16 & $0.95$  & $\{1024,2048,4096,8192\}$ \\
1B   & 24 & 2048 & 16 & $0.95$  & $\{1024,2048,4096,8192,16384\}$ \\
\bottomrule
\end{tabular}
\end{table}

\subsection{Noise-measurement protocol}
\label{sec:protocol}
At a frozen checkpoint $\theta$, together with its saved AdamW second-moment state $\hat v$, we draw $N{=}50$ mini-batches at each cell of a $(B,S)$ grid. We accumulate per-parameter Welford statistics \citep{welford1962note} in a single pass, which gives $\Tr(\Cov(g))=M_2/N$ and the squared mean $\lVert\hat\mu\rVert^2$ with no extra memory.

Two choices are essential. Both fix errors that gave unphysical results (negative $\sigh$, U-shaped curves) in our own earlier attempts:
\begin{enumerate}[label=(\alph*),leftmargin=2.4em,itemsep=2pt,topsep=3pt,parsep=0pt]
\item We measure the \emph{trace covariance} $\Tr(\Cov(g))=\mathbb{E}\lVert g-\mu\rVert^2$, not the variance of the gradient norm $\mathrm{Var}(\lVert g\rVert)$. The latter mixes magnitude with variance and does not decompose cleanly.
\item We measure only \emph{in distribution}, $S_{\mathrm{meas}}\le\Str$. RoPE positions beyond $\Str$ are out of distribution and corrupt the gradient, in the same way that RoPE models fail to extrapolate past their training length \citep{press2022alibi,chen2023pi}.
\end{enumerate}
All fits of Eqs.~\ref{eq:decomp}--\ref{eq:sstar} use $B\in\{16,32\}$ and $S\in[s_{\min},\Str]$. We report standard errors from the least-squares covariance and propagate them to $\Sstar$ with the delta method. Appendix~\ref{app:fit} gives the full fit-window details.

\section{The Two-Regime Decomposition}
\label{sec:decomp}

Our main claim is that the batch size $B$ and the sequence length $S$ are \emph{not} interchangeable. Adding sequences to a batch averages over independent draws, so the noise falls as $1/B$ without limit. Making a sequence longer averages over more tokens \emph{inside} the same document, and those tokens are correlated: only the uncorrelated part of their noise averages away, and the correlated part stays behind as a floor. Below we derive the decomposition and test it (\S\ref{sec:derivation}), check the $1/B$ law (\S\ref{sec:oneblaw}), and summarize how the two terms behave (\S\ref{sec:hch-evolution}).

\subsection{Derivation and validation}
\label{sec:derivation}
We first define the notation used throughout the derivation. Let $g_{b,s}\in\mathbb{R}^d$ be the gradient contribution of token $s$ in sequence $b$; the per-sequence average and the mini-batch average are then
\begin{equation}
g_b \;=\; \frac1S\sum_{s=1}^{S} g_{b,s},
\qquad\qquad
g_{\mathrm{avg}} \;=\; \frac1B\sum_{b=1}^{B} g_b \;=\; \frac{1}{BS}\sum_{b,s} g_{b,s}.
\label{eq:gdef}
\end{equation}
We make three covariance assumptions:
\begin{enumerate}[label=(\roman*),leftmargin=2.4em,itemsep=1pt,topsep=3pt,parsep=0pt]
\item sequences are drawn independently, so $\Cov(g_b,g_{b'})=0$ for $b\neq b'$;
\item every token shares the same marginal covariance $\Sigma_h=\Cov(g_{b,s})$;
\item every pair of \emph{distinct} tokens in a sequence shares the same cross-covariance $\Sigma_{ch}=\Cov(g_{b,s},g_{b,s'})$ for $s\neq s'$.
\end{enumerate}
Assumption (iii) is where autoregression enters: because tokens within a document are statistically dependent, $\Sigma_{ch}$ is not zero.

Now take the covariance of a single sequence average $g_b=\frac1S\sum_s g_{b,s}$. Because covariance is bilinear, it expands over every ordered pair of token positions, giving a double sum over all $S^2$ pairs:
\begin{equation}
\Cov(g_b)
\;=\; \Cov\!\Big(\tfrac1S\sum_{s} g_{b,s},\ \tfrac1S\sum_{s'} g_{b,s'}\Big)
\;=\; \frac{1}{S^2}\sum_{s=1}^{S}\sum_{s'=1}^{S}\Cov(g_{b,s},g_{b,s'}).
\label{eq:bilinear}
\end{equation}
Of these $S^2$ pairs, the $S$ diagonal ones ($s{=}s'$) each contribute the per-token covariance $\Sigma_h$ (assumption ii), and the $S(S{-}1)$ off-diagonal ones ($s\neq s'$) each contribute the cross-token covariance $\Sigma_{ch}$ (assumption iii). Grouping the two kinds of pair gives
\begin{equation}
\Cov(g_b)
\;=\; \frac{1}{S^2}\Big[\,S\,\Sigma_h + S(S{-}1)\,\Sigma_{ch}\,\Big]
\;=\; \frac1S\,\Sigma_h + \Big(1-\frac1S\Big)\Sigma_{ch}.
\label{eq:perseq}
\end{equation}
The two coefficients are just the fractions of token pairs that are diagonal ($1/S$) and off-diagonal ($1-1/S$). This is the classical \emph{design effect} of cluster sampling \citep{kish1965survey}: averaging $S$ draws with pairwise correlation $\rho$ reduces the variance by $[1+(S-1)\rho]/S$ rather than by $1/S$. Here the cluster is the training sequence and $\rho$ is the within-sequence gradient correlation. Averaging over $B$ independent sequences divides this by $B$. Taking the trace then gives the trace covariance $\mathbb{E}\lVert g_{\mathrm{avg}}-\mu\rVert^2$, which is the quantity we measure (rather than the variance of the gradient norm; Appendix~\ref{app:deriv}). With $\sigh\equiv\Tr(\Sigma_h)$ and $\sigch\equiv\Tr(\Sigma_{ch})$, this gives
\begin{equation}
\Cov(g_{\mathrm{avg}})=\frac1B\,\Cov(g_b)
\qquad\Longrightarrow\qquad
\Tr\!\big(\Cov(g_{\mathrm{avg}})\big)\cdot B
\;=\; \frac{\sigh}{S} + \sigch\Big(1-\frac1S\Big),
\label{eq:decomp-restate}
\end{equation}
which is Eq.~\ref{eq:decomp}; the full step-by-step version is in Appendix~\ref{app:deriv}. Two features of this result are important for the rest of the paper. First, $B$ and $S$ enter asymmetrically: the $1/B$ prefactor comes from averaging over \emph{independent} sequences and shrinks the noise without bound, whereas the $1/S$ multiplies only $\sigh$, the part of the noise that is uncorrelated across tokens. The correlated part $\sigch$ survives as an $S$-independent \textbf{floor}. Doubling $B$ and doubling $S$ are therefore not interchangeable, contrary to a $1/(BS)$ reading. Second, viewed as a function of $1/S$, Eq.~\ref{eq:decomp-restate} is a straight line with slope $\sigh-\sigch$ and intercept $\sigch$. Since $\sigh$ exceeds $\sigch$ by about three orders of magnitude in practice, the slope is essentially $\sigh$ and the intercept is the cross-token floor. The two terms are equal at the critical sequence length $\Sstar=\sigh/\sigch$ (Eq.~\ref{eq:sstar}), which separates two regimes:
\begin{itemize}[leftmargin=1.5em,itemsep=1pt,topsep=3pt,parsep=0pt]
\item for $S\ll\Sstar$, the $\sigh/S$ term dominates and per-step noise falls as $1/S$;
\item for $S\gg\Sstar$, the floor $\sigch$ dominates and longer context buys almost no further reduction in gradient noise.
\end{itemize}

\begin{figure}[t]
\centering
\includegraphics[width=0.85\textwidth]{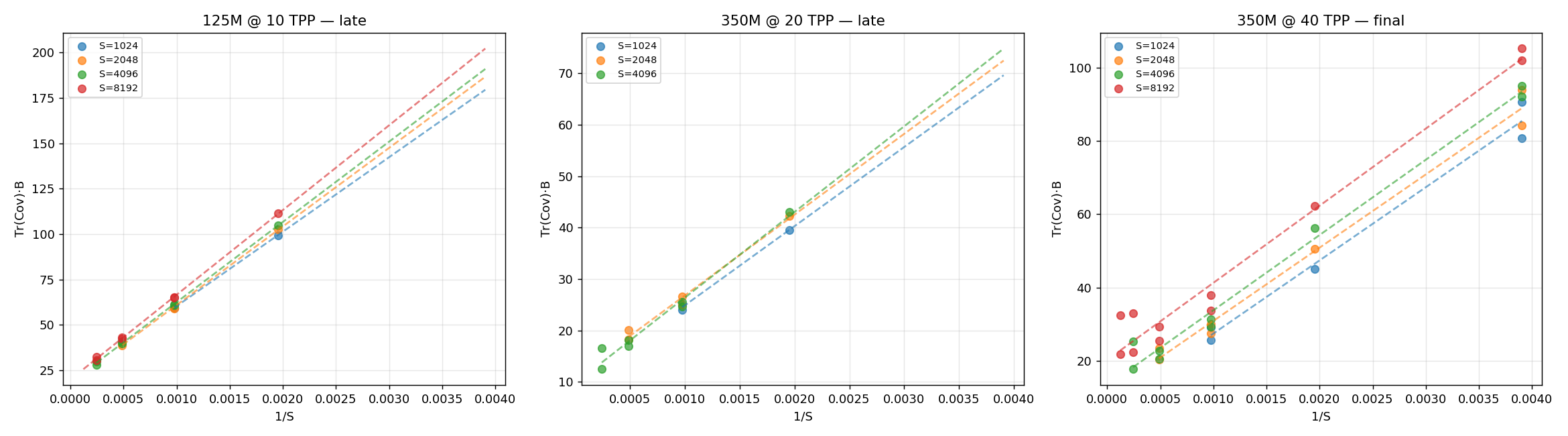}
\caption{\textbf{The decomposition fits the measured noise.} $\Tr(\Cov)\cdot B$ vs $1/S$ at the final checkpoint, for 125M at 10 TPP (left) and 350M at 20 and 40 TPP (middle, right). Each colour is one training length $\Str$; dashed lines are per-run two-parameter fits (Eq.~\ref{eq:decomp}). The points follow straight lines, and the fit gives $R^2\ge0.93$ per run at every scale from 125M to 1B.}
\label{fig:linearity}
\end{figure}

\textbf{Validation.} Eq.~\ref{eq:decomp} makes a simple prediction: plotted against $1/S$, the noise times $B$ should fall on a straight line, with slope $\approx\sigh$ and intercept $\sigch$. Figure~\ref{fig:linearity} tests this at the final checkpoint of each run, for 125M at 10 TPP and 350M at 20 and 40 TPP. In every run the points follow a straight line, and across all scales from 125M to 1B the fit gives $R^2\ge0.93$ per run.

\subsection{The $1/B$ averaging}
\label{sec:oneblaw}
If the $B$ sequences in a batch are independent (assumption (i) in \S\ref{sec:derivation}), the noise falls as $1/B$, the standard mini-batch result \citep{dekel2012optimal,bottou2018optimization}. The per-sample noise $\Tr(\Cov)\cdot B=\Tr(\Sigma)$ should then be the same at every batch size. We test this at frozen checkpoints, keeping the measurement length $S_{\mathrm{meas}}$ fixed.

\begin{figure}[t]
\centering
\includegraphics[width=0.85\textwidth]{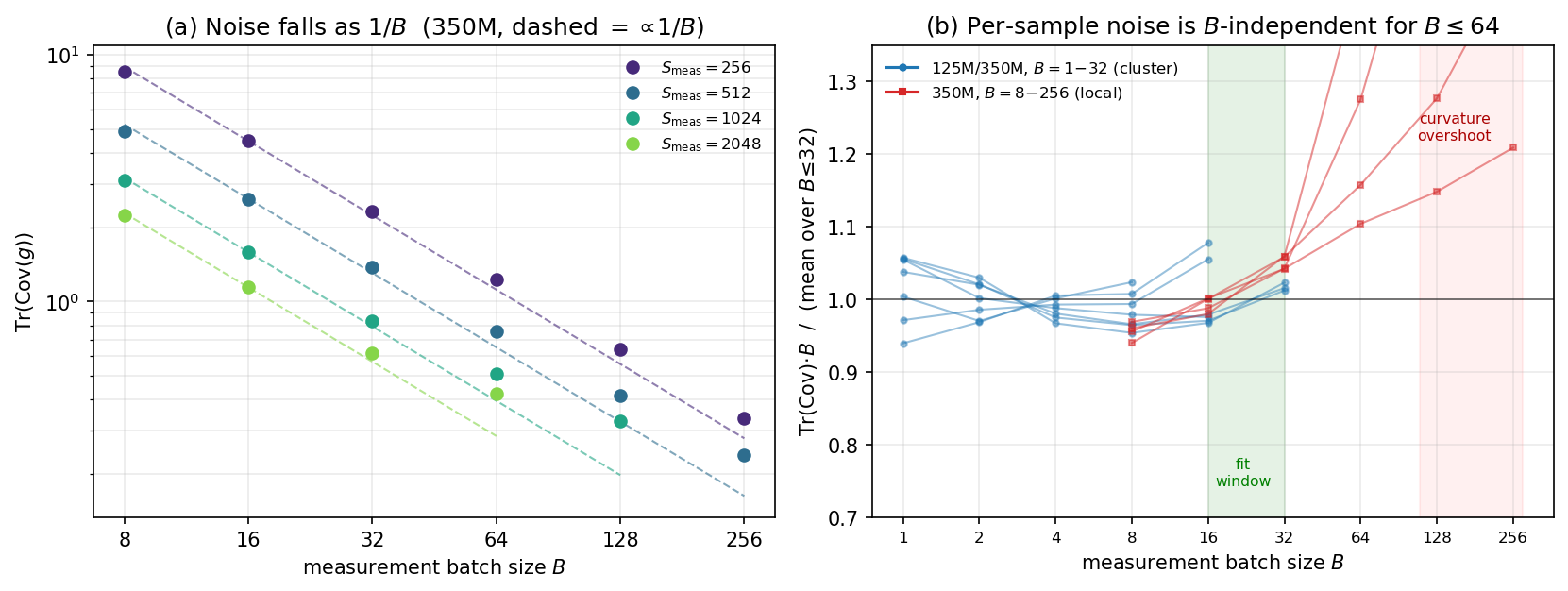}
\caption{\textbf{The $1/B$ law.} \textbf{(a)} Noise $\Tr(\Cov(g))$ vs measurement batch size $B$ at a late 350M checkpoint, for four measurement lengths $S_{\mathrm{meas}}$. Dashed lines show the $1/B$ prediction of Eq.~\ref{eq:decomp}. \textbf{(b)} Per-sample noise $\Tr(\Cov)\cdot B$, normalized to each cell's mean over $B\le32$. It stays flat at 1 from $B{=}1$ to $B{=}64$, in both the low-$B$ sweep (blue; 125M and 350M, $B{=}1$--$32$) and the high-$B$ sweep (red; 350M, $B{=}8$--$256$), and rises only at $B\ge128$, where a small correlation between sequences in the same batch becomes visible (see text). All decomposition fits use the shaded $B\in\{16,32\}$ window.}
\label{fig:oneb}
\end{figure}

\textbf{The noise falls as $1/B$.} Every curve in Figure~\ref{fig:oneb}a follows the $1/B$ line over a $32\times$ range of batch sizes. The per-sample noise at $B{=}16$ and $B{=}32$ agrees to within $\pm7\%$ of their average, and typically to within $\pm2\%$ of perfect $1/B$ scaling. The law holds down to a single sequence: at $B\in\{1,2,4,8\}$ the per-sample noise changes by only about $5\%$ (Figure~\ref{fig:oneb}b, blue).

\textbf{Why we fit only $B\in\{16,32\}$.} At $B\ge128$ the per-sample noise rises $5$--$25\%$ above the flat line (Figure~\ref{fig:oneb}b, red). The weights are frozen during a measurement, so this cannot come from curvature; it means that sequences in the same measurement batch are slightly correlated, for example consecutive chunks of one long document (Appendix~\ref{app:hch}). The fit window $B\in\{16,32\}$ stays well clear of this region.

\subsection{How $\sigh$ and $\sigch$ behave}
\label{sec:hch-evolution}
Appendix~\ref{app:hch} tracks the two terms in detail. We identify three things that will matter for the rest of the paper. First, both terms grow during training, but at different rates: $\sigh$ changes by at most about $2\times$, while $\sigch$ starts near zero and grows $2$ to $6\times$ as the model learns to use document context, so $\Sstar$ usually falls during training. Second, $\sigh$ follows the number of tokens per step, $B_{\rm tr}\!\cdot\!\Str$. It barely moves along our diagonal grid, which holds that product fixed, so a change in $\sigch$ with $\Str$ can be traced to document structure rather than to the training batch. Third, the floor is a property of documents that end inside the window. On Project Gutenberg, whose books are longer than any training sequence, the noise never settles to a floor, the two-term fit degrades (median $R^2\approx0.75$ at 350M and $0.87$ at 1B, against $\ge0.98$ on FineWeb), and we analyze those runs with the AdamW frame of \S\ref{sec:adam} instead.

\section{What Sets the Critical Sequence Length: Document Structure}
\label{sec:nu}

Read as a function of $S$, the two terms of Eq.~\ref{eq:decomp} move in opposite directions. The per-token term $\sigh/S$ falls as $1/S$, because a longer sequence averages over more tokens. The cross-token term rises toward the floor $\sigch$, which averaging cannot remove because it comes from tokens in the same document pushing the gradient the same way. Setting the two terms equal and solving for $S$ takes three steps:
\begin{align}
\frac{\sigh}{S} &\;=\; \sigch\Big(1-\frac1S\Big), && \text{set the two terms equal} \nonumber\\
\frac{\sigh}{S}+\frac{\sigch}{S} &\;=\; \sigch, && \text{collect the $1/S$ pieces} \nonumber\\
S &\;=\; \frac{\sigh}{\sigch}+1 \;\approx\; \frac{\sigh}{\sigch} \;\equiv\; \Sstar. && \sigh\gg\sigch
\label{eq:sstar-cross}
\end{align}
The $+1$ is a single token, which we can ignore because the per-token noise is about a thousand times larger than the floor. So the crossover is the $\Sstar$ of Eq.~\ref{eq:sstar}. Well below $\Sstar$, each doubling of $S$ nearly halves the noise per step; well above it, a longer context barely helps. For the 350M model at the shortest training length, the crossover is near $2{,}300$ tokens.

What makes this useful is that the two terms have different sources. $\sigh$ is a general optimization quantity: the variance of a single token's gradient, which exists for any loss and is set by the model and the training setup (\S\ref{sec:hch-evolution}). $\sigch$ is specific to autoregressive training: it is the gradient correlation between tokens that share a document. Their ratio $\Sstar$ is therefore large when tokens in the same document are weakly correlated and small when they are strongly correlated. It acts as a \emph{correlation length} of the data, measured in gradient space. So $\Sstar$ should depend on \emph{document structure}, and the rest of this section studies that dependence, starting from a simple count of document boundaries per sequence, $\nu$.

\textbf{Two versions of $\Sstar$.} $\Sstar$ can be computed on the raw gradient, $\Sg=\sigh/\sigch$, or on the update that AdamW actually applies, $\Sa$ (\S\ref{sec:adam}). Both mark the same crossover and respond to the data in the same direction, but $\Sg$ is far less stable: it is not monotone in $\Str$ and varies widely across corpora, while $\Sa$ stays stable. We start with $\Sg$, where the effect of document structure is easiest to see, and switch to $\Sa$, the number a practitioner would use.

\subsection{How $\Sstar$ varies}
\label{sec:sstar-varies}
\begin{figure}[t]
\centering
\includegraphics[width=0.8\textwidth]{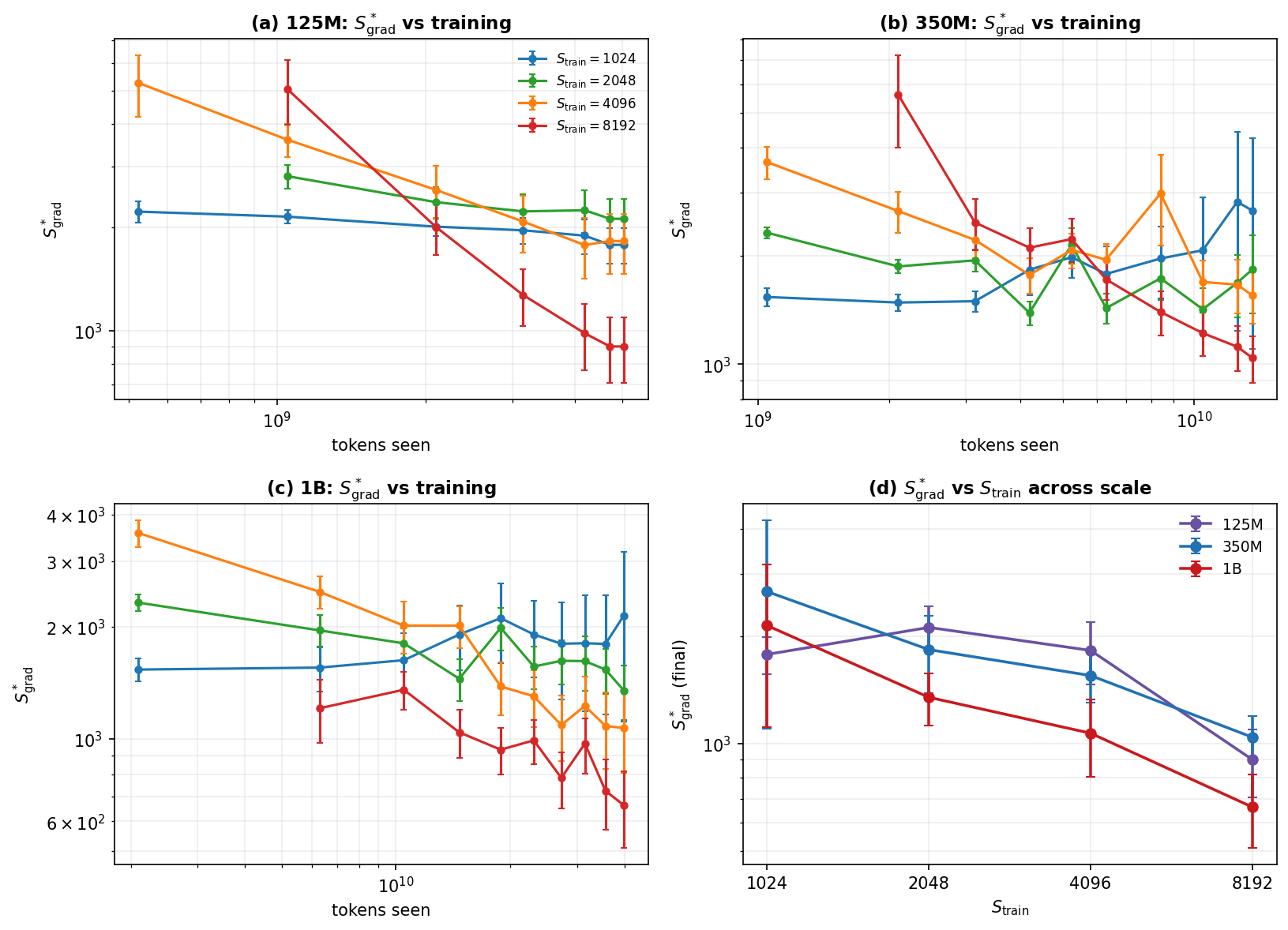}
\caption{\textbf{$\Sg$ falls during training and with longer $\Str$} (FineWeb-Edu, 40 TPP). \textbf{(a)--(c)} $\Sg$ over training at each model size. \textbf{(d)} $\Sg$ at the end of training against $\Str$. Error bars are $\pm1$ standard error.}
\label{fig:sstar}
\end{figure}

We start by looking at how $\Sstar$ behaves in practice. Figure~\ref{fig:sstar} tracks the gradient-frame $\Sg=\sigh/\sigch$ through training, across training lengths, and across model sizes (using the dense trajectory window, $s_{\min}{=}256$). Two patterns stand out.

\textbf{$\Sstar$ is a moving target} (Figure~\ref{fig:sstar}a--c). It is not a fixed property of a model. In most runs, $\Sg$ falls as training goes on, because the floor $\sigch$ grows faster than $\sigh$ (\S\ref{sec:hch-evolution}). A plausible reason is that the model gradually learns to use the structure within each document, which ties together the gradients of tokens from the same document. The exception is $\Str{=}1024$, where each sequence holds about one document ($\nu\approx0$). There the floor barely grows, and $\Sg$ stays flat or drifts up.

\textbf{$\Sstar$ falls as $\Str$ grows} (Figure~\ref{fig:sstar}d). At every scale, $\Sg$ is lower at $\Str{=}8192$ than at $\Str{=}1024$. Longer training sequences pack in more document boundaries, which raises the floor and lowers $\Sg$. This is the first sign that $\Str$ affects the noise through document structure, and the rest of this section makes that link precise.

\subsection{Document boundaries per sequence}
\label{sec:nu-def}
The previous subsection showed $\Sstar$ moves with $\Str$. But $\Str$ is only a stand-in for what really matters to the floor $\sigch$: how much of each packed training sequence comes from a \emph{single} document. We measure this with
\begin{equation}
\nu \;=\; \max\!\Big(0,\ \frac{\Str}{\overline{\ell_{\mathrm{doc}}}} - 1\Big),
\label{eq:nu}
\end{equation}
the expected number of document \emph{boundaries} inside a packed sequence of length $\Str$, where $\overline{\ell_{\mathrm{doc}}}$ is the mean document length of the corpus. The reasoning is: Packing places whole documents end to end, separated by \texttt{<|endoftext|>}, until the sequence holds $\Str$ tokens \citep{ding2024fewer}. On average a sequence then holds $\Str/\overline{\ell_{\mathrm{doc}}}$ documents, and so $\Str/\overline{\ell_{\mathrm{doc}}}-1$ boundaries between them. We clamp this at zero when a single document fills the sequence. So $\nu{=}0$ means one document fills the whole sequence, and $\nu{=}6$ means a sequence contains about six document boundaries.

\textbf{Why count boundaries?} The floor $\sigch$ adds up the gradient correlation between pairs of tokens in a sequence. Two tokens from different documents share no topic or content, so their gradients are only weakly correlated, even though attention can reach across the boundary. The floor therefore depends on how many token pairs share a document, and $\nu$ is a simple count of how often that sharing is broken. Section~\ref{sec:factorization} makes this precise by splitting the floor into how often two tokens share a document and how strongly they are correlated when they do. Document boundaries also serve as sink tokens.

\textbf{$\nu$ depends on both $\Str$ and the corpus.} Our two corpora sit at opposite ends (Table~\ref{tab:nu}). FineWeb-Edu documents are short (about $1{,}100$ tokens on average), so $\nu$ climbs from $0$ at $\Str{=}1024$ to about $14$ at $\Str{=}16384$. Gutenberg documents are whole books (about $85{,}000$ tokens), longer than any sequence we train on, so $\nu\approx0$ at every $\Str$. The same $\Str$ therefore means something very different on the two corpora.

\begin{table}[t]
\centering
\caption{\textbf{Document boundaries per sequence, $\nu$} (Eq.~\ref{eq:nu}). The same $\Str$ gives a high $\nu$ on FineWeb-Edu, with its short documents, and $\nu\approx0$ on Gutenberg, with its long ones.}
\label{tab:nu}
\small
\begin{tabular}{lcccccc}
\toprule
Corpus & $\overline{\ell_{\mathrm{doc}}}$ & $\Str{=}1024$ & $2048$ & $4096$ & $8192$ & $16384$ \\
\midrule
FineWeb-Edu & $1{,}115$ & $0.00$ & $0.84$ & $2.67$ & $6.35$ & $13.7$ \\
Gutenberg & $\approx$$85{,}000$ & $0.00$ & $0.00$ & $0.00$ & $0.00$ & $0.00$ \\
\bottomrule
\end{tabular}
\end{table}

\begin{figure}[t]
\centering
\includegraphics[width=0.85\textwidth]{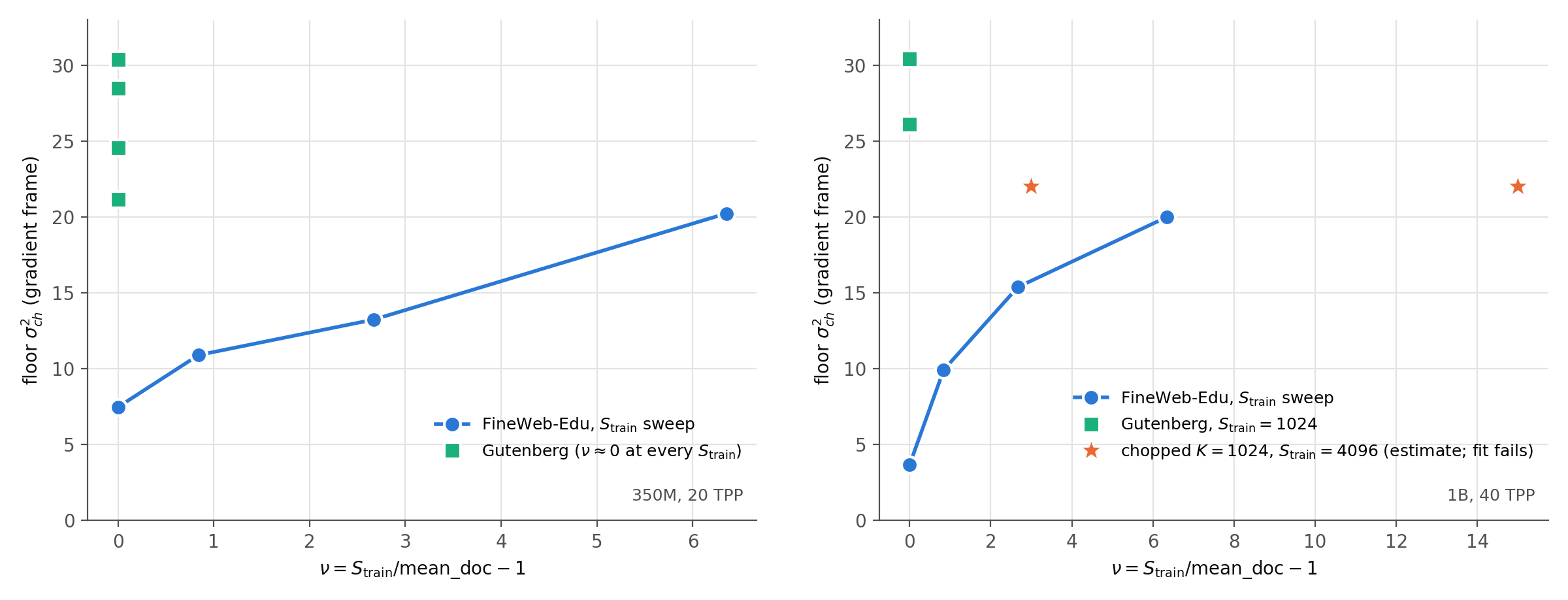}
\caption{\textbf{The floor $\sigch$ depends on the data.} The floor against $\nu$ for three ways of changing $\nu$: sweeping $\Str$, switching to Gutenberg, and chopping. Figure~\ref{fig:chopping} studies chopping in detail, and Figure~\ref{fig:chop-seed} in Appendix~\ref{app:docs} shows that the chopping gap appears in each of three seeds.}
\label{fig:fig-nu}\label{fig:nucollapse}
\end{figure}

\textbf{Three ways to move $\nu$.} We can move $\nu$ by sweeping $\Str$ on one corpus, by switching corpora at a fixed $\Str$ (\S\ref{sec:gutenberg}), and by \emph{chopping} every document into $K$-token pieces before training (\S\ref{sec:chop}). Figure~\ref{fig:fig-nu} places all three on one axis. On FineWeb-Edu the floor rises steadily with $\nu$, nearly tripling at 350M between $\nu{=}0$ and $\nu{=}6.4$. At $\nu\approx0$, however, Gutenberg has a much higher floor than FineWeb-Edu, because its long documents give the model more structure to learn. So $\nu$ alone does not set the floor; how much structure each document carries matters too (\S\ref{sec:factorization}).

\subsection{The chopping experiment: a causal handle on $\sigch$}
\label{sec:chop}
The $\Str$ sweep and the corpus swap both move $\nu$, but they change other things too, such as the data distribution. \emph{Chopping} is the clean intervention, a controlled version of the truncation that concatenate-and-split packing does by accident \citep{ding2024fewer}. Before training, we insert an \texttt{<|endoftext|>} token every $K$ tokens of every FineWeb-Edu document. This caps the longest correlation in the data at $K$ tokens while leaving the model, optimizer, schedule and token budget untouched. We sweep $K\in\{128,256,512,1024,2048,\text{orig}\}$ at 125M, with a separate run for each $K$, and repeat $K\in\{256,1024\}$ at 350M (Figure~\ref{fig:chopping}; Table~\ref{tab:chop} in Appendix~\ref{app:docs}).

\textbf{What chopping does to the two terms}:
\begin{itemize}
\item \emph{It collapses the floor $\sigch$} (Figure~\ref{fig:chopping}a). Cutting documents removes same-document correlated pairs, so the floor falls: chopping to $K{=}1024$ at 350M roughly \emph{halves} $\sigch$, with the same gap in each of three seeds (Figure~\ref{fig:chop-seed} in Appendix~\ref{app:docs}).
\item \emph{It leaves the per-token noise $\sigh$ roughly unchanged}, or even slightly \emph{rising} (Figure~\ref{fig:chopping}b). $\sigh$ is each token's own noise and carries no cross-document information, so chopping cannot collapse it. If anything it climbs as $K$ shrinks, because the frequent \texttt{<|endoftext|>} resets make per-row predictions more independent.
\end{itemize}
Because $\sigh$ barely moves while $\sigch$ halves, $\Sstar=\sigh/\sigch$ just tracks $1/\sigch$: the same $K{=}1024$ cut at 350M nearly \emph{triples} $\Sstar$. A change to the data alone moves $\sigch$ and $\Sstar$ together, while $\sigh$ stays nearly constant.

\textbf{A rebound at the smallest $K$.} At the very smallest $K$ the floor jumps back up (shaded in Figure~\ref{fig:chopping}a). Cross-token correlation has two sources: shared content within a document, and the \texttt{<|endoftext|>} reset. Right after a reset the model has no context, so the first tokens of every piece are predicted in a similar, generic way and their gradients point in similar directions. At large $K$ these early tokens are a small fraction of each sequence. At $K{=}128$, every token is at most 128 positions from a reset, and we read the rebound as this shared reset pattern raising the floor even though no content is shared.

\emph{Filtering} the trainingdata to long documents ($\ge$12k characters) should \emph{raise} the correlation length, but it does not lift $\sigch$ above the FineWeb ceiling (detailed in Figure~\ref{fig:longdoc} in Appendix~\ref{app:docs}), because the model has already learned all the within-document structure the corpus supports. Chopping can destroy structure; filtering cannot create structure the corpus does not have. To raise the ceiling you need a genuinely different corpus, and books do, by $1.30\times$ (\S\ref{sec:gutenberg}), in line with their use as long-context training data \citep{rae2020compressive,gao2024prolong}.

\begin{figure}[t]
\centering
\includegraphics[width=0.85\textwidth]{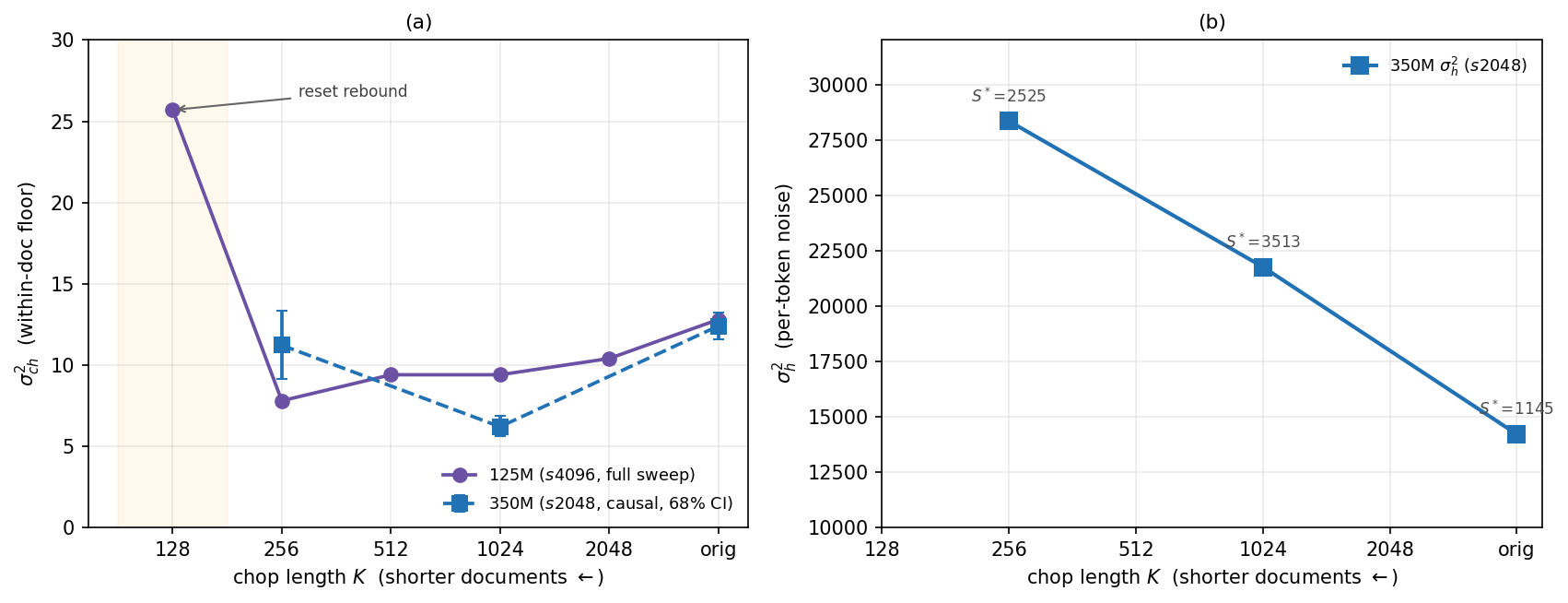}
\caption{\textbf{Chopping results} (FineWeb; model, optimizer, and budget fixed). \textbf{(a)} The within-document floor $\sigch$ vs chop length $K$: the full $K$-sweep at 125M ($s4096$, step 1200) and the causal $K\in\{256,1024\}$ cells at 350M ($s2048$, step 11k, with $68\%$ CIs) both collapse as $K$ shrinks. At 125M the floor then \emph{rebounds} at $K{=}128$ (shaded), where correlation from the \texttt{<|endoftext|>} resets takes over. \textbf{(b)} The per-token noise $\sigh$ does \emph{not} collapse; it rises with chopping, so the $\Sstar$ swing (annotated) is driven by $\sigch$, not $\sigh$.}
\label{fig:chopping}
\end{figure}

\subsection{Splitting the correlation: opportunity and strength}
\label{sec:factorization}
The $\nu$ argument of previous section says the floor $\sigch$ grows with document boundaries, but it does not say what the floor is \emph{made of}. If we respect those boundaries in the cross-token covariance, we can hypothesize that the floor splits cleanly into a data part and a model part:
\begin{equation}
\sigch(\Str)\;=\;\underbrace{\sigchz(\text{scale},t)}_{\text{model factor}}\cdot\underbrace{p_{\mathrm{same}}(\Str,\text{data})}_{\text{data factor}},
\label{eq:psame-fact}
\end{equation}
This can be read as \emph{opportunity} $\times$ \emph{strength}. The data factor $p_{\mathrm{same}}$ is the probability that two tokens in a packed sequence land in the \emph{same} document. It is pure data: a function of the document-length histogram and the packing rule, with no model and no free parameters. The model factor $\sigchz$ is the strength of that correlation once the two tokens are in the same document, \textit{the part the model actually learns}.

\textbf{Opportunity falls, strength rises.} The opportunity $p_{\mathrm{same}}$ falls as $\Str$ grows, because longer sequences pack more documents: on FineWeb it drops from $0.79$ at $\Str{=}1024$ to $0.23$ at $16384$, while on Gutenberg, whose books overflow the window, it stays near $1$. The strength $\sigchz=\sigma_{ch}^{2,\mathrm{meas}}/p_{\mathrm{same}}$ is not constant. It rises with $\Str$, by about $3\times$ at 125M and $13\times$ at 1B (Tables~\ref{tab:psame} and~\ref{tab:sigch0} in Appendix~\ref{app:docs}). At 350M the two nearly cancel in the product; at 1B the strength wins, and $\sigch$ rises with $\Str$.

\subsection{Cross-corpus replication: Project Gutenberg}
\label{sec:gutenberg}
Gutenberg is the sharpest test of the document-structure account, and the opposite extreme from chopping. Its documents are enormous (mean $\approx$85k tokens), far longer than any training window, so a single book fills each packed sequence and $\nu\!\approx\!0$ at \emph{every} $\Str$ (Table~\ref{tab:nu}). This gives a clean prediction: if within-document correlation sets $\Sstar$, not the architecture, then books, which are all within-document, should give the model the most structure to learn, and so the highest floor $\sigch$ and the lowest $\Sstar$. That is what we find (Table~\ref{tab:gut-sstar}). At 1B the gradient-frame $\Sg$ sits at $225$ ($\Str{=}1024$) and $444$ ($\Str{=}4096$), several times to an order of magnitude below FineWeb's $1{,}069$--$2{,}145$ (Table~\ref{tab:sa-corpus}), and below any length one would actually train at. It stays pinned there for the whole run (Figure~\ref{fig:gut-evol}a in Appendix~\ref{app:docs}), while the floor $\sigch$ climbs steadily from $\sim$$10$ to $\sim$$30$ as the model learns more of the book's long-range structure (Figure~\ref{fig:gut-evol}b). 

\begin{table}[t]
\centering
\caption{\textbf{Gutenberg gradient-frame $\Sstar$, end-of-run.} Across scale and $\Str$, the long-document floor $\sigch$ is large ($21$--$30$) and $\Sg$ is several times to an order of magnitude below FineWeb (whose $\Sg$ runs from about $700$ to $2{,}700$; Table~\ref{tab:crossscale}, and Table~\ref{tab:gut-sigma} in Appendix~\ref{app:docs}). The borderline $R^2$ ($0.7$--$0.9$) reflects the non-saturating floor explained below.}
\label{tab:gut-sstar}
\small
\begin{tabular}{llcccc}
\toprule
Scale & $\Str$ & $\sigh$ & $\sigch$ & $\Sg$ & $R^2$ \\
\midrule
\multirow{3}{*}{350M}
 & $1024$ & $2{,}989$ & $21.2$ & $141$ & $0.78$ \\
 & $4096$ & $5{,}252$ & $24.6$ & $214$ & $0.80$ \\
 & $8192$ & $5{,}475$ & $30.4$ & $180$ & $0.72$ \\
\midrule
\multirow{2}{*}{1B}
 & $1024$ & $6{,}841$ & $30.4$ & $225$ & $0.92$ \\
 & $4096$ & $11{,}590$ & $26.1$ & $444$ & $0.93$ \\
\bottomrule
\end{tabular}
\end{table}

\textbf{Why the fit is only borderline.} Measuring the floor requires the noise curve to flatten as $S$ grows, which happens once a sequence covers a whole document. On FineWeb, with documents of about $1{,}100$ tokens, this happens well inside the window. On Gutenberg, with books of about $85{,}000$ tokens, it never does, so the curve keeps bending and the two-term fit degrades. This is a structural limit of the gradient-frame fit on long documents.

\textbf{Why the corpora differ.} At 1B and $\Str{=}1024$ the floor is $5.3\times$ higher on Gutenberg ($30.4$ against $5.8$). A book is one long, coherent document, so even distant tokens share content, whereas FineWeb's short documents break this at every boundary ($p_{\mathrm{same}}\approx1$ against $p_{\mathrm{same}}<1$). The per-token noise moves the other way: it is $1.8\times$ lower on books, which are locally easier to predict. Both effects lower $\Sg$, by about $10\times$ in total (Table~\ref{tab:gut-sigma} in Appendix~\ref{app:docs}).

The gradient frame therefore exaggerates the corpus gap. Much of the $2.4$--$9.5\times$ difference in $\Sg$ at 1B is the overall gradient scale, which is larger on FineWeb, rather than a real shift in the regime boundary. The AdamW frame of \S\ref{sec:adam} divides this scale out.

\textbf{One knob seen from both ends.} Chopping and books move the same quantity: how much long-range correlation the training data contains. With the 350M model, optimizer and schedule held fixed, $\Sstar$ ranges from $3{,}513$ on chopped data to about $141$ on whole books, a $25\times$ range driven entirely by the data (Table~\ref{tab:ladder} in Appendix~\ref{app:docs}). Along this range the floor rises and the per-token noise falls, so both changes push $\Sstar$ down.

\subsection{Cross-scale behavior}
\label{sec:crossscale}
How do the two noise terms change with model size? We compare the 125M, 350M, and 1B models at $\nu{=}0$ ($\Str{=}1024$ on FineWeb at 40 TPP), where a typical document fills the sequence and packing does not affect the floor. Both terms shrink as the model grows, and at roughly the same rate: across the $8\times$ range in size, $\sigh$ falls about $2.5\times$ and $\sigch$ about $3\times$. A plausible reason is that a larger model predicts each token more confidently, which shrinks every gradient, whether or not it is shared with other tokens of the same document. Because the two terms move together, $\Sg$ shows no clear trend with scale and stays between about $1{,}800$ and $2{,}700$ (Table~\ref{tab:crossscale}). The floor is small at this length, so its standard error is large ($40$ to $50\%$ at 350M and 1B), and these numbers should be read as a rough picture.

\begin{table}[!ht]
\centering
\caption{\textbf{Cross-scale fits at the $\nu{=}0$ anchor} ($\Str{=}1024$, FineWeb, 40 TPP, end-of-run, $s_{\min}{=}256$ window for every row, $\pm1$ standard error). Both terms fall with $N$ at similar rates, so $\Sg$ has no clear trend with scale. Exponents are log--log slopes across the three points, using the nominal sizes.}
\label{tab:crossscale}
\small
\begin{tabular}{lccc}
\toprule
$N$ & $\sigh$ & $\sigch$ & $\Sg$ \\
\midrule
125M & $30{,}503\pm647$ & $17.1\pm1.8$ & $1{,}780$ \\
350M & $19{,}969\pm1{,}449$ & $7.5\pm3.9$ & $2{,}672$ \\
1B   & $12{,}414\pm895$ & $5.8\pm2.4$ & $2{,}145$ \\
\midrule
scaling & $\propto N^{-0.43}$ & $\propto N^{-0.52}$ & no clear trend \\
\bottomrule
\end{tabular}
\end{table}

At longer training lengths the floor grows with $\Str$ at every scale, because each sequence packs in more documents and the model learns more long-range structure (\S\ref{sec:factorization}). At 1B, $\Sg$ falls about $3\times$ between $\Str{=}1024$ and $\Str{=}8192$ ($2{,}145\to1{,}348\to1{,}069\to663$; Figure~\ref{fig:sstar}d).

At short training lengths, larger models have less noise of both kinds, and the within-document floor falls fastest. But whether $\Sg$ rises or falls with model size depends on the training length at which it is measured, so a gradient-frame $\Sg$ from a small proxy model should not be carried over to a larger one. The AdamW-frame $\Sa$ of \S\ref{sec:adam} does not have this problem: at $\Str{=}1024$ it is about $800$ at both 350M and 1B.

\section{The AdamW-Corrected Critical Sequence Length}
\label{sec:adam}

\textbf{Why we need an AdamW-frame $\Sstar$.} So far we have measured noise in gradient space, which is exact for SGD. But LLMs are pre-trained almost universally with Adam-family optimizers \citep{brown2020gpt3,grattafiori2024llama3}, which outperform SGD on transformers \citep{zhang2020adaptive,kunstner2023noise}, and AdamW does not step along $g$: it divides each coordinate by a running estimate of its size. The noise that limits a step therefore lives in this rescaled update space. This matters because $\Sg$ is fragile: in \S\ref{sec:nu} it drifted through training, moved with $\Str$, and differed by up to $10\times$ between corpora, and at long $\Str$ its fit depends strongly on the window (\S\ref{sec:sa-stable}).

\textbf{The update-space decomposition.} AdamW keeps a per-parameter estimate $\hat v_i$ of the gradient's size, namely a running average of $g_i^2$, and takes a step proportional to $g_i/(\sqrt{\hat v_i}+\epsilon)$. (We drop the first-moment average, which smooths recent steps but keeps their direction; the full rule is in Appendix~\ref{app:adam}.) The update is therefore the gradient passed through a fixed diagonal preconditioner,
\begin{equation}
\Delta\theta \;\propto\; P\,g,\qquad P=\mathrm{diag}\!\Big(\tfrac{1}{\sqrt{\hat v_i}+\epsilon}\Big).
\label{eq:precond}
\end{equation}
What matters now is not how $g$ scatters about its mean $\mu$, but how $Pg$ scatters about $P\mu$. Since $P$ is fixed within a measurement, it carries through the trace derivation unchanged (Appendix~\ref{app:adam}), and we get the \emph{same} two-regime form as before (Eq.~\ref{eq:decomp}), now with each parameter's contribution reweighted by $1/(\sqrt{\hat v_i}+\epsilon)^2$:
\begin{equation}
\Tr(P\,\Cov\,P)\cdot B \;=\; \frac{\sight}{S}+\sighct\!\Big(1-\frac1S\Big),
\quad
\sight=\sum_i\frac{(\Sigma_h)_{ii}}{(\sqrt{\hat v_i}+\epsilon)^2},\ \
\sighct=\sum_i\frac{(\Sigma_{ch})_{ii}}{(\sqrt{\hat v_i}+\epsilon)^2},\ \
\Sa=\frac{\sight}{\sighct}.
\label{eq:adam-decomp}
\end{equation}
The $\hat v_i$ come directly from the saved optimizer state, so $\Sa$ costs one extra weighted sum, and because both frames use the same fit window, every comparison between them is on identical data.

\textbf{Why the $\hat v$-weighting does not cancel.} The common factor $1/(\sqrt{\hat v_i}+\epsilon)^2$ does not cancel in the ratio $\Sa=\sight/\sighct$, because the two terms are dominated by different parameters. The per-token noise comes mostly from parameters that are active on every token; these build up a large $\hat v$ and are divided down hard. The floor comes more from content-specific parameters that fire selectively; these build up a smaller $\hat v$ and are divided down less. At the $\nu{=}0$ anchor this gives $\Sa<\Sg$: at 350M ($\Str{=}1024$, final checkpoint) the same measurement gives $\Sg=2{,}324$ and $\Sa=833$ (Appendix~\ref{app:adam}).

\subsection{How $\Sa$ varies}
\label{sec:sa-varies}
\begin{figure}[t]
\centering
\includegraphics[width=0.8\textwidth]{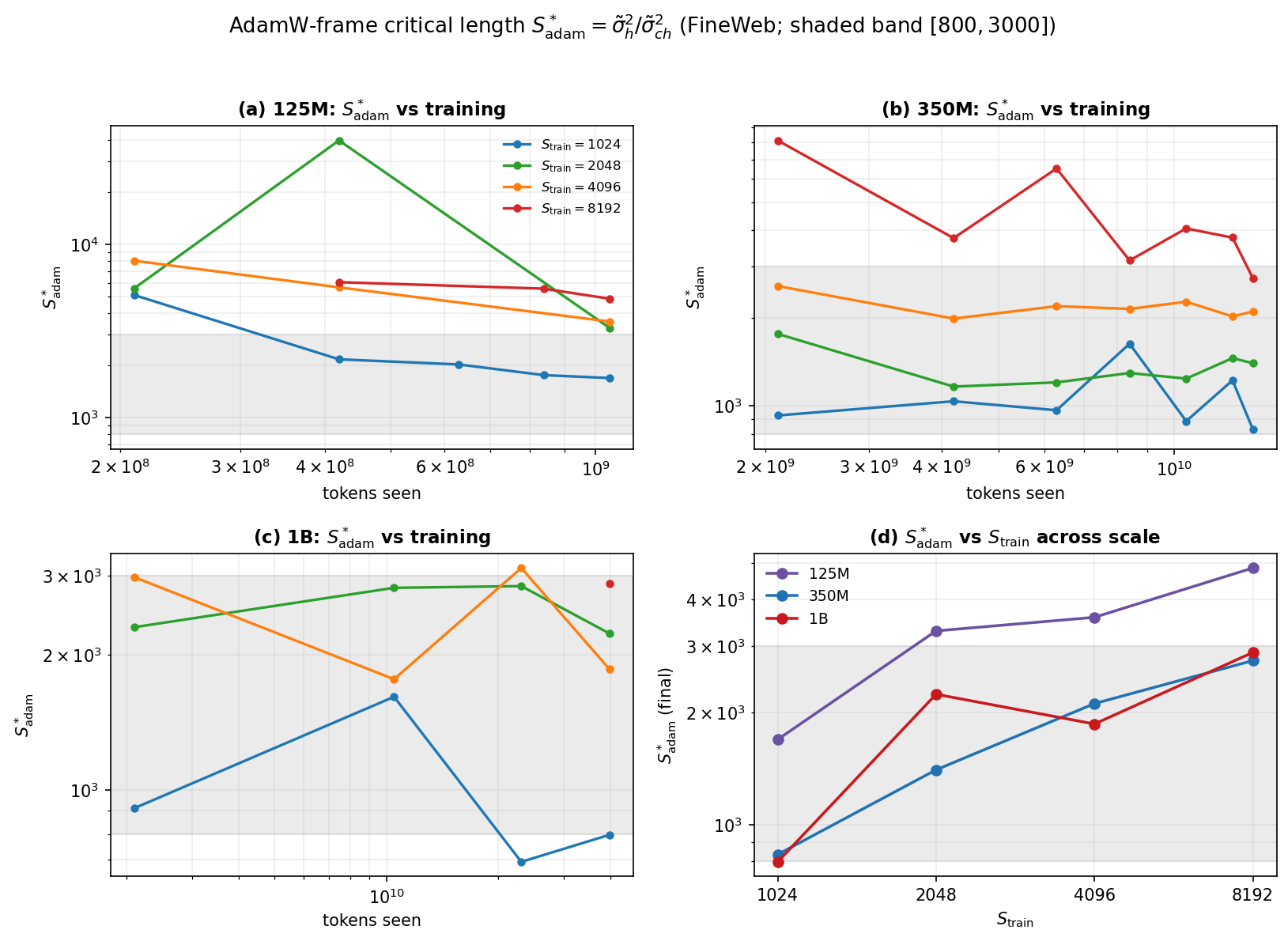}
\caption{\textbf{How the AdamW-frame critical length $\Sa=\sight/\sighct$ varies} (FineWeb; the AdamW-frame analogue of Figure~\ref{fig:sstar}; shaded band $[800,3000]$). \textbf{(a)--(c)} $\Sa$ vs tokens seen, one line per $\Str$, at 125M/10\,TPP, 350M/40\,TPP, and 1B/40\,TPP: at each scale the trajectories settle early and stay roughly level (cf.\ the several-fold gradient-frame drift of Figure~\ref{fig:sstar}). \textbf{(d)} Final-checkpoint $\Sa$ vs $\Str$, one line per scale: $\Sa$ rises with $\Str$ at every scale, with the curves stacked by model size and almost all of the grid inside the band. Well-posed checkpoints only ($\sighct>0$, $R^2\!\ge\!0.75$); diagonal runs ($B\!\cdot\!\Str{=}524{,}288$); canonical AdamW window (Appendix~\ref{app:fit}).}
\label{fig:sstar-adam}
\end{figure}

We now measure $\Sa$ across the whole grid, at every scale, budget and sequence length and on both corpora (Table~\ref{tab:sa-headline}, Figure~\ref{fig:sstar-adam}). Four facts stand out, each a cleaner version of its gradient-frame counterpart in \S\ref{sec:sstar-varies}.

\underline{\textbf{$\Sa$ grows with $\Str$.}} At every scale, a longer training sequence (more packed documents, higher $\nu$) pushes the boundary out, with a similar slope across scales (Figure~\ref{fig:sstar-adam}d). The rise is monotone everywhere except for one small reversal at 1B ($2{,}232$ at $\Str{=}2048$, $1{,}859$ at $4096$). Because of this growth, $\Sa$ is not a fixed constant of a model and corpus, and it should be measured at the training length of interest. The gradient-frame $\Sg$ did the opposite: it fell with $\Str$ (\S\ref{sec:sstar-varies}), and its fit became unreliable at long $\Str$ (\S\ref{sec:sa-stable}).

\underline{\textbf{$\Sa$ is far more stable across model size.}} At the same budget (40 TPP), $\Sa$ is essentially unchanged from 350M to 1B: $833$ and $796$ at the clean $\nu{=}0$ anchor, a difference well within the standard error, and it grows with $\Str$ at a similar rate at both sizes (Table~\ref{tab:sa-headline}; Figure~\ref{fig:framesplit} in Appendix~\ref{app:adamx}). The 125M value is about twice as large ($1{,}690$), but that model was measured only at 10 TPP, so it is not a like-for-like comparison. We therefore do not claim a scaling law for $\Sa$ in model size, only that it does not move between our two well-trained sizes.

\underline{\textbf{$\Sa$ is nearly flat through training.}} At each scale the trajectories settle quickly and then stay roughly level for the rest of the run (Figure~\ref{fig:sstar-adam}a--c), whereas the gradient-frame value drifts several-fold (Figure~\ref{fig:sstar}). This stability is what lets us ``measure once, early'' (\S\ref{sec:sa-early}).

\underline{\textbf{$\Sa$ stays in a narrow range.}} In the well-trained FineWeb panels (350M and 1B) and on Gutenberg at 1B, $\Sa$ lies between about $800$ and $3000$ (the shaded band in Figure~\ref{fig:sstar-adam}). There are two exceptions. In the small, under-trained 125M/10\,TPP panel, $\Sa$ reaches $3{,}300$ to $4{,}900$ at $\Str\ge2048$. On Gutenberg at 350M it falls well below the band (\S\ref{sec:sa-corpus}). Over the same grid the gradient-frame $\Sg$ spans more than an order of magnitude. The ratio $\Str/\Sa$ in Table~\ref{tab:sa-headline} previews \S\ref{sec:consequences}: validation loss is lowest within a factor of about $1.5$ of $\Str/\Sa=1$.

\begin{table}[t]
\centering
\caption{\textbf{$\Sa$ and validation loss across the FineWeb grid} (final checkpoint, fit window of Appendix~\ref{app:fit}). Within each scale $\Sa$ rises with $\Str$ (with one small reversal at 1B) and stays between about $800$ and $3000$, except in the under-trained 125M/10\,TPP panel. In every panel the lowest loss (\textbf{bold}) sits at $\Str/\Sa$ between $0.6$ and $1.5$ (\S\ref{sec:valloss}); $\Delta$ is the gap to that minimum, in nats. Loss is held-out FineWeb-Edu validation loss for 350M/40\,TPP and 1B, and a per-token proxy for 125M and 350M/20\,TPP, so absolute values are not comparable across panels, but $\Delta$ within a panel is. $\nu$ is from Table~\ref{tab:nu}.}
\label{tab:sa-headline}\label{tab:valloss}
\small
\begin{tabular}{lcccccc}
\toprule
Panel & $\Str$ & $\nu$ & $\Sa$ & $\Str/\Sa$ & val loss & $\Delta$ (nat) \\
\midrule
\multirow{4}{*}{125M @ 10 TPP}
 & $1024$ & $0.00$ & $1{,}690$ & $0.61$ & $3.618$ & $+0.046$ \\
 & $2048$ & $0.84$ & $3{,}296$ & $0.62$ & $\mathbf{3.572}$ & --- \\
 & $4096$ & $2.67$ & $3{,}583$ & $1.14$ & $3.726$ & $+0.154$ \\
 & $8192$ & $6.35$ & $4{,}853$ & $1.69$ & $3.633$ & $+0.061$ \\
\midrule
\multirow{3}{*}{350M @ 20 TPP}
 & $1024$ & $0.00$ & $970$    & $1.06$ & $\mathbf{2.838}$ & --- \\
 & $2048$ & $0.84$ & $1{,}731$ & $1.18$ & $2.844$ & $+0.006$ \\
 & $4096$ & $2.67$ & $2{,}975$ & $1.38$ & $2.875$ & $+0.037$ \\
\midrule
\multirow{4}{*}{350M @ 40 TPP}
 & $1024$ & $0.00$ & $833$    & $1.23$ & $2.748$ & $+0.031$ \\
 & $2048$ & $0.84$ & $1{,}402$ & $1.46$ & $\mathbf{2.717}$ & --- \\
 & $4096$ & $2.67$ & $2{,}108$ & $1.94$ & $2.743$ & $+0.026$ \\
 & $8192$ & $6.35$ & $2{,}745$ & $2.98$ & $2.783$ & $+0.066$ \\
\midrule
\multirow{4}{*}{1B \ @ 40 TPP}
 & $1024$ & $0.00$ & $796$    & $1.29$ & $2.401$ & $+0.003$ \\
 & $2048$ & $0.84$ & $2{,}232$ & $0.92$ & $\mathbf{2.398}$ & --- \\
 & $4096$ & $2.67$ & $1{,}859$ & $2.20$ & $2.404$ & $+0.006$ \\
 & $8192$ & $6.35$ & $2{,}886$ & $2.84$ & $2.417$ & $+0.019$ \\
\bottomrule
\end{tabular}
\end{table}

\textbf{Shape, not scale.} Since $\hat v_i\approx\mathbb{E}[g_i^2]$, dividing by it removes the overall size of the gradients and keeps only how the variance is spread across parameters. Anything that rescales gradients, such as a bigger model, a different corpus or a later checkpoint, moves $\sigh$ and $\sigch$ together and pulls $\Sg$ with them, while $\Sa$ divides the common factor out. This is why $\Sa$ is more stable along exactly the axes that break $\Sg$.

\subsection{$\Sa$ is the more stable quantity}
\label{sec:sa-stable}
Both frames are computed from the same measurements, so any difference between them comes from the AdamW weighting alone. Side by side, the gradient frame is unreliable in four ways, and the AdamW frame avoids each of them.
\begin{itemize}[leftmargin=1.5em,itemsep=1pt,topsep=3pt,parsep=0pt]
\item \textbf{Across training lengths.} At long $\Str$ the raw-gradient curve stops falling at large $S$, so the gradient-frame fit depends on which points it includes. At 1B and $\Str{=}4096$, a fit over $S\in[1024,4096]$ breaks down ($R^2\approx0.04$) because of the single $S{=}4096$ point; dropping that point gives $989$, and starting at $S{=}256$ gives $1{,}069$. At 350M, where the AdamW frame was also measured at $S{=}4096$, the raw curve flattens between $S{=}2048$ and $4096$ (at $B{=}16$, $22.1\to22.8$ for $\Str{=}4096$) while the AdamW-frame curve keeps falling ($2.00\to1.65$, in units of $10^{11}$), and the gradient-frame fit at $\Str{=}2048$ fails outright ($R^2{=}0.24$; Figure~\ref{fig:framesplit} in Appendix~\ref{app:adamx}). Across the same 350M runs $\Sa$ rises smoothly from $833$ to $2{,}745$.
\item \textbf{Across corpora.} At 1B, $\Sg$ differs by $2.4$ to $9.5\times$ between FineWeb and Gutenberg, while $\Sa$ places both corpora in the same band (\S\ref{sec:sa-corpus}).
\item \textbf{Across training time.} $\Sg$ keeps drifting as training goes on, while $\Sa$ settles early and stays near one level (\S\ref{sec:sa-early}).
\item \textbf{Across fit windows.} Changing the fit window at 350M moves $\Sa$ by only $15$ to $20\%$, compared with $30$ to $50\%$ for the gradient-frame floor $\sigch$ (Appendix~\ref{app:fit}). The exception is the highest-$\nu$ cell, where the AdamW-frame floor is close to zero (\S\ref{sec:masking}).
\end{itemize}

\textbf{Why the two frames differ.} The instability of $\Sg$ is a real property of the raw gradient, not measurement error. Late in training, and at long $\Str$, the raw noise curve turns back up at large $S$ instead of settling onto its floor. This comes from a small set of parameters that every token uses, such as general attention heads and common MLP projections, which start to pick up new long-range correlations. These same parameters have the largest $\hat v$, so AdamW divides them down, and the effect largely disappears in the frame that matches the actual update (Appendix~\ref{app:adamx}).

\textbf{Takeaway.} $\Sg$ correctly describes the raw gradient, but it shifts with the training length, the corpus, the training time and the fit window, so it is not a number one can act on. $\Sa$ measures the noise in the update AdamW actually applies. It stays in a narrow range as the training length changes, and it is steady across corpora, training time and fit windows. This is why we use $\Sa$ for the rest of the paper.

\subsection{$\Sa$ is approximately corpus-invariant}
\label{sec:sa-corpus}
The corpus swap is the sharpest test of ``shape, not scale,'' because FineWeb and Gutenberg differ far more in gradient \emph{scale} than in \emph{shape} (\S\ref{sec:gutenberg}). In the gradient frame the two corpora look almost unrelated: at 1B, $\Sg$ is $1{,}069$--$2{,}145$ on FineWeb but only $225$--$444$ on Gutenberg, a $2.4$--$9.5\times$ gap at the same $\Str$ (Table~\ref{tab:sa-corpus}; Figure~\ref{fig:corpus} in Appendix~\ref{app:adamx}). Almost all of that gap is just the per-token scale $\sigh$: books are locally more predictable, so their gradients are smaller everywhere ($\sigh$ is $1.8\times$ lower at $\Str{=}1024$; Table~\ref{tab:gut-sigma} in Appendix~\ref{app:docs}). The $\hat v$-weighting divides this scale out parameter by parameter, and $\Sa$ brings both corpora into the \emph{same} $[796,2{,}100]$ band, a $2.6\times$ spread instead of $9.5\times$. This comparison uses two training lengths at one scale, so it shows that the AdamW frame removes most of the corpus gap at 1B, not that $\Sa$ is identical across corpora. At 350M the gap does not close: on Gutenberg $\Sa$ is only $125$ to $405$ across $\Str\in\{1024,4096,8192\}$, and the fit fails at $\Str{=}2048$ ($R^2{=}0.14$), against $833$ to $2{,}745$ on FineWeb. The gradient-frame fits for these Gutenberg cells are also poor ($R^2$ from $0.29$ to $0.80$), so the two-term model may simply describe the smaller model on books less well, but we cannot claim corpus robustness for $\Sa$ below 1B.

\begin{table}[t]
\centering
\caption{\textbf{Cross-corpus at 1B} (final checkpoint; every fit starts at $s_{\min}{=}256$). The gradient-frame $\Sg$ differs by $2.4$--$9.5\times$ between the two corpora, while the AdamW frame keeps both inside $[796,2{,}100]$. $\Sg$ comes from the dedicated gradient measurements, which extend to $S{=}\Str$. $\dagger$~The AdamW-frame measurements at 1B extend only to $S{=}2048$, so both $\Str{=}4096$ values of $\Sa$ use $S\le2048$. On exactly the AdamW-frame measurement points, $\Sg$ is $2{,}060$ and $1{,}502$ on FineWeb and $152$ and $350$ on Gutenberg, a $4.3$--$13.6\times$ gap, so restricting to identical points widens the gradient-frame gap rather than closing it.}
\label{tab:sa-corpus}
\small
\begin{tabular}{llcc}
\toprule
Corpus & $\Str$ & $\Sg$ & $\Sa$ \\
\midrule
FineWeb-Edu & $1024$ & $2{,}145$ & $796$ \\
FineWeb-Edu & $4096$ & $1{,}069$ & $2{,}100^\dagger$ \\
Gutenberg   & $1024$ & $225$     & $1{,}217$ \\
Gutenberg   & $4096$ & $444$     & $1{,}218^\dagger$ \\
\bottomrule
\end{tabular}
\end{table}

\subsection{Measure once, early}
\label{sec:sa-early}
The third kind of stability is over training time, and it is the one with the most direct payoff for a practitioner. At the 350M $\nu{=}0$ anchor, $\Sa$ stays between $833$ and $1{,}635$, within about a factor of two, across the entire run; over the same checkpoints the gradient-frame $\Sg$ drifts steadily from $1{,}295$ to $2{,}324$ (Table~\ref{tab:sa-evolution} in Appendix~\ref{app:adamx}). The 1B run behaves the same way: $\Sa$ holds in $[693,1{,}614]$ and settles to $796$ (Figure~\ref{fig:collapse} in Appendix~\ref{app:adamx} shows the full 1B trajectory in both frames). The reason is again ``shape, not scale.'' As training proceeds the gradient scale changes, because the loss landscape sharpens and $\hat v$ grows, so $\Sg$ rides that change while $\Sa$ divides it out and tracks only the slowly-moving shape. This gives a simple recipe: \emph{measure $\Sa$ once, on an early checkpoint} (about 15\% of the way through training, e.g.\ step 4{,}000 of a 40-TPP run), and it stays within about a factor of two for the rest of pre-training, with no need to re-measure as the run continues.

\textbf{The companion batch-size quantity.} The same correction applies to the critical batch size, $\Bca=\Tr(P\,\Sigma\,P)/\lVert P\mu\rVert^2$ (Eq.~\ref{eq:appb-bcrit} in Appendix~\ref{app:adam}). Across every run $\Bca$ is $2$ to $7\times$ larger than the gradient-frame $\Bcg$, consistent with the prediction that preconditioned optimizers have larger critical batches than SGD \citep{zhang2019algorithmic}. If the noise scale guides batch size at all, it should be computed in the AdamW frame. Like $\Bcg$, $\Bca$ falls during training (Appendix~\ref{app:bcrit}).

\section{Consequences: Loss, Capability, and Attention Masking}
\label{sec:consequences}

This section asks whether $\Sa$ also predicts what practitioners care about: validation loss, downstream capability, and the effect of attention masking.

Our results do not say that long sequences are unnecessary: a model that must use thousands of tokens of context has to be trained on them. We ask a narrower question: for a fixed corpus and token budget, how does the training length affect gradient noise, and where does a longer $\Str$ stop paying off?

We find that validation loss is lowest near $\Sa$ (\S\ref{sec:valloss}). A high $\nu$ costs little in loss but a lot in capability (\S\ref{sec:nu-cost}), while longer sequences on an ordinary corpus cost little on their own (Appendix~\ref{sec:seqlen-sweep}). Finally, intra-document attention masking removes the high-$\nu$ problem (\S\ref{sec:masking}).

\subsection{Validation loss is lowest near $\Str\approx\Sa$}
\label{sec:valloss}
We ask whether the boundary that splits the two noise regimes also predicts the \textit{training length that gives the lowest loss}: is held-out loss lowest near $\Str\approx\Sa$?

We use the four diagonal sweeps of \S\ref{sec:grid}, which we call \emph{panels}: 125M at 10 TPP, 350M at 20 and 40 TPP, and 1B at 40 TPP. Within a panel every run sees the same tokens and the same $524{,}288$ tokens per step, so a longer $\Str$ means a smaller batch. Below $\Sa$ this costs nothing in noise and gives each token more context; above $\Sa$ the noise grows with $\Str$. Loss should therefore fall with $\Str$ up to about $\Sa$ and rise beyond it.

Table~\ref{tab:valloss} gives the held-out loss for each panel and $\Str$, with the lowest loss in each panel in \textbf{bold}.

\textbf{\underline{The best run is close to $\Sa$.}} In every panel the lowest loss comes from a training length within a factor of about $1.5$ of $\Sa$. The minima is shallow, so the data point to a broad sweet spot rather than a sharp optimum. Because $\Sa$ grows with $\Str$, our grid also has few runs well below $\Sa$, so the table mainly tests the upper half of the prediction. It supports it: training well past $\Sa$ does not help.

\textbf{\underline{Going past the minimum costs little.}} Training longer than the best $\Str$ raises the loss by a few percent at most, and less at larger scale: at 1B the loss is almost flat across the full $8\times$ range of $\Str$. Past the minimum the loss rises steadily in every panel (except the noisy 125M/10\,TPP one).

\textbf{\underline{$\Sg$ does not line up with the loss.}} Repeating the comparison with the gradient-frame $\Sg$ gives no clear pattern. At 1B, $\Sg$ swings by more than an order of magnitude across training lengths that give almost the same loss. Only in the AdamW frame does ``train at $\Str\approx\Sstar$'' give a usable rule.

Held-out losses on code, math and WikiText, which we kept for two panels, show the same pattern: the minimum sits near the regime boundary, and other training lengths cost little (Appendix~\ref{app:consx}).

\subsection{The cost of $\nu$: small on loss, larger on capability}
\label{sec:nu-cost}
On a fixed corpus, $\nu$ grows with $\Str$, so the sweeps of \S\ref{sec:valloss} are also sweeps in $\nu$, and the small loss rise seen there past $\Sa$ can equally be read as a cost of packing more documents into each sequence. Either way, the cost is small. In the three well-trained panels, even with about seven documents in each sequence ($\nu\approx6$), the loss rises by less than $0.07\nats$ (Figure~\ref{fig:valloss} in Appendix~\ref{app:consx}). Judged by loss alone, $\nu$ would hardly matter.

\textbf{Capability is more fragile, especially when documents are broken apart} (Table~\ref{tab:downstream}). We evaluate the final 1B checkpoints on MMLU \citep{hendrycks2021mmlu}, HellaSwag \citep{zellers2019hellaswag}, and ARC \citep{clark2018arc}, and measure perplexity on held-out long Gutenberg documents. Raising $\Str$ on FineWeb-Edu raises $\nu$ slowly, and the benchmark average drops by only a few points. Chopping documents into short pieces (\S\ref{sec:chop}) raises $\nu$ much further at a fixed $\Str$, and the effect is drastic: the benchmark average falls to chance, and long-document perplexity grows by more than two orders of magnitude.

\textbf{Capability moves much more than loss.} Across these 1B checkpoints the validation loss changes by only about $3\%$, while the benchmark average and the long-document perplexity change by far more. A packing choice that looks harmless on the loss curve can therefore damage what the model can do. Most of this gap comes from the chopped runs, however, and chopping does two things at once: it adds document boundaries, and it cuts documents into incoherent fragments. We therefore cannot attribute the collapse to $\nu$ alone. On unchopped FineWeb the effect is modest: the benchmark average falls by between two and three points from $\Str{=}1024$ to $8192$, at a scale where MMLU is still close to chance.

\textbf{Two caveats.} First, the chopped runs do not fit the two-term model in either frame, because the inserted end-of-text tokens break its assumption that tokens within a sequence are alike, so we can place them on the $\nu$ axis but cannot give them a clean $\Sstar$. Second, low $\nu$ is not enough on its own. A run trained only on long FineWeb-Edu documents ($\nu\approx0$) still scores below the standard $\Str{=}1024$ run, and models trained on Gutenberg books ($\nu\approx0$) score near chance on these benchmarks even though their long-document perplexity is much lower. How well the training corpus matches the evaluation matters separately from $\nu$.

\begin{table}[t]
\centering
\caption{\textbf{Downstream capability against $\nu$ at 1B.} Final checkpoints, evaluated on MMLU, HellaSwag, and ARC-Easy/Challenge with lm-eval-harness \citep{biderman2024lessons}, and by perplexity on held-out long Gutenberg documents ($T{=}2048$, capped at the trained context). Raising $\Str$ on FineWeb (top) raises $\nu$ slowly and lowers capability slightly. Chopping documents (middle; \S\ref{sec:chop}) raises $\nu$ at a fixed $\Str$ and drives the benchmark average to chance. The Gutenberg-trained models (bottom) have $\nu\approx0$ but score near chance, because books differ from the benchmark domains, even though their long-document perplexity is about $8\times$ lower. Low $\nu$ alone does not guarantee good scores: the training corpus must also match the evaluation.}
\label{tab:downstream}
\small
\begin{tabular}{lccccccc}
\toprule
Variant & $\nu$ & MMLU & HellaSw. & ARC-E & ARC-C & \textbf{avg} & PPL$_{\rm Gut}$ \\
\midrule
FineWeb $s1024$  & $0$    & $30.40$ & $50.33$ & $45.92$ & $33.70$ & $\mathbf{40.09}$ & $89.8$ \\
FineWeb $s2048$  & $0.8$  & $30.41$ & $49.70$ & $46.84$ & $32.17$ & $39.78$ & $115.5$ \\
FineWeb $s4096$  & $2.7$  & $30.19$ & $48.65$ & $45.41$ & $33.28$ & $39.38$ & $90.6$ \\
FineWeb $s8192$  & $6.3$  & $29.77$ & $46.61$ & $42.13$ & $31.31$ & $37.46$ & $172.1$ \\
FineWeb $s16384$ & $13.7$ & $29.76$ & $46.68$ & $43.56$ & $31.83$ & $37.96$ & $121.1$ \\
\midrule
chop1024 $s4096$ & $3.0$  & $26.60$ & $27.74$ & $28.70$ & $22.44$ & $26.37$ & $2{,}405$ \\
chop256 $s4096$  & $15.0$ & $26.37$ & $25.03$ & $25.63$ & $25.09$ & $\mathbf{25.53}$ & $14{,}233$ \\
\midrule
\multicolumn{8}{l}{\emph{Gutenberg-trained 1B (different training corpus; $\nu\approx0$ since mean book $\gg\Str$):}} \\
Gutenberg $s1024$ & $0$ & $26.29$ & $31.02$ & $33.50$ & $25.09$ & $28.97$ & $11.7$ \\
Gutenberg $s4096$ & $0$ & $26.02$ & $29.86$ & $33.38$ & $24.06$ & $28.33$ & $11.5$ \\
\bottomrule
\end{tabular}
\end{table}

\subsection{Intra-document attention masking removes the high-$\nu$ problem}
\label{sec:masking}
When a sequence is packed with many short documents (high $\nu$), each token can attend to unrelated documents earlier in the same sequence. Section~\ref{sec:nu-cost} showed that this barely changes the loss but can badly hurt downstream capability. It also shapes the noise. Part of the growth of $\Sa$ with $\Str$ seen in \S\ref{sec:sa-varies} comes from this packing: as $\nu$ rises, the AdamW-frame floor falls, and at the highest $\nu$ it becomes small enough that $\Sa$ is hard to pin down. A simple architectural fix is to stop tokens from attending across document boundaries. Studying this fix also shows what cross-document packing does to the gradient.

Intra-document masking is a standard way to pack sequences without cross-contamination \citep{krell2021packing}, and it has been reported to improve language modeling \citep{zhao2024sequence}. Recent open models differ on whether they use it: Llama~3, SmolLM3 and Apertus mask during pre-training \citep{grattafiori2024llama3,smollm3,apertus2025}, OLMo~3 only during long-context extension \citep{olmo3}, DeepSeek-V3 explicitly does not \citep{deepseek2024v3}, and many recent reports do not say \citep{qwen3,kimik2,glm45,nemotron3super,maithinking1}. We use masking as a controlled experiment on the gradient. We retrain the 350M/40\,TPP grid at all four values of $\Str$ with one change: each token attends only to earlier tokens in its own document. The boundary tokens, RoPE positions, loss positions, optimizer, schedule, batch, seed and data order all stay the same.

\textbf{Effect on the noise.} In the case of no-masking, as $\nu$ grows, the AdamW-frame floor $\sighct$ falls. In the window of Table~\ref{tab:sa-headline} it roughly halves between $\nu{=}0$ and $\nu{\approx}6$, at all three scales. Meanwhile the per-token term $\sight$ rises by about $1.6$ to $2\times$. Both changes push $\Sa=\sight/\sighct$ up, by about $3\times$ in total, and they contribute about equally.

Why would the floor fall? The floor measures how much the tokens of a sequence agree, that is, how much they push the parameters in the same direction. Tokens from the same document mostly agree. When a sequence holds several unrelated documents, their tokens can pull shared parameters in opposite directions, and this disagreement cancels part of the agreement within each document. The more documents per sequence, the more cancellation. We see this only in the AdamW frame, since the raw-gradient floor does not fall with $\nu$. If this explanation is right, the cancellation must therefore sit mostly in parameters with a small $\hat v$, which AdamW scales up.

\textbf{What masking changes.} Masking stops tokens from attending to other documents in their sequence, so a token's gradient no longer depends on unrelated text. Table~\ref{tab:masking} shows the result on the 350M/40\,TPP grid. The floor no longer falls: across all four training lengths it stays within about $20\%$ of its value at $\Str{=}1024$, whereas without masking it drops steadily and is no longer positive at $\Str{=}8192$. Masking also removes most of the rise in the per-token term: from $\Str{=}1024$ to $8192$, $\sight$ grows by about $1.3\times$ with masking and $2.6\times$ without. With both terms nearly flat, $\Sa$ stays between about $900$ and $1{,}400$ at every training length instead of growing with $\Str$. In other words, once cross-document attention is removed, the critical length no longer depends on how many documents are packed into each sequence. At $\Str{=}1024$, where sequences contain few document boundaries, masking changes $\Sa$ very little ($833$ to $954$), as expected.

Masking also helps the loss. It lowers the training loss at every $\Str$, by $0.03$ to $0.07\nats$ at the shorter lengths and by $0.17\nats$ at $\Str{=}8192$. The gain is largest exactly where packing mixes the most documents.

\textbf{The highest-$\nu$ run.} At $\Str{=}8192$ the unmasked floor is small enough that $\Sa$ depends strongly on the fit window: about $2{,}700$ in the window of Table~\ref{tab:sa-headline}, about $10{,}700$ when the fit stops at $S{=}4096$, and unbounded on the short range of Table~\ref{tab:masking}, where the fitted floor is not positive. The trend is the same in every fit: without masking, $\Sa$ rises steadily with $\nu$. Gradients from different documents are indeed opposed: on packed FineWeb we measure a gradient correlation of about $-0.7$ between tokens from different documents in the same sequence. Masking removes the cross-document attention behind these correlations, and $\Sa$ stays near $1{,}000$.

\begin{table}[t]
\centering
\caption{\textbf{Intra-document attention masking at 350M/40\,TPP} (final checkpoint). Masking keeps $\Sa$ near $1{,}000$ at every $\Str$ and improves loss most at the highest $\nu$. Both $\Sa$ columns are fitted on the same range, $S\in[256,1024]$, the longest range measured for the masked runs; Table~\ref{tab:sa-headline} uses a longer window, so its unmasked values differ. $^\star$Unbounded, because the fitted AdamW-frame floor $\sighct$ is not positive (\S\ref{sec:masking}). $^{\star\star}$Sensitive to the number of sampled batches ($768$ to $2{,}580$).}
\label{tab:masking}
\small
\begin{tabular}{lcccc}
\toprule
$\Str$ & $\nu$ & $\Sa$ unmasked & $\Sa$ masked & $\Delta$ loss (msk$-$unm) \\
\midrule
1024 & 0.00 & 833 & 954 & $-0.047\nats$ \\
2048 & 0.84 & 1{,}795 & 1{,}148 & $-0.065\nats$ \\
4096 & 2.67 & 2{,}970 & 899 & $-0.032\nats$ \\
8192 & 6.35 & unbounded$^\star$ & ${\sim}$1{,}400$^{\star\star}$ & $-0.168\nats$ \\
\midrule
avg & --- & --- & ${\sim}$1{,}000 & --- \\
\bottomrule
\end{tabular}
\end{table}

\section{A Regime-Aware Batch-Sizing Rule}
\label{sec:rule}

The batch size sets how many tokens each optimizer step processes, and therefore how many steps, and how much wall-clock time, a fixed token budget takes. A wrong rule for $B(S)$ does not break the model, but it can quietly slow training down. Batch size is usually tuned with care, through batch-size warmup \citep{brown2020gpt3,merrill2025critical} or fitted scaling laws \citep{deepseek2024llm,bergsma2025power}, but these methods treat $B$ on its own. This section turns our decomposition into a rule that accounts for $S$.

When changing $S$, a natural goal is to keep the noise in each update the same, so that the new run behaves like the one you already tuned. In the AdamW frame, the update noise at batch $B$ is
\begin{equation}
\mathcal N(B,S)\;\approx\;\frac1B\Big[\frac{\sight}{S}+\sighct\Big].
\label{eq:rule-noise}
\end{equation}
Keeping it fixed means choosing $B$ in proportion to $\sight/S+\sighct$. This has two regimes as discussed earlier, split at $\Sa=\sight/\sighct$. Putting the two regimes together gives a simple rule:
\begin{equation}
B_{\mathrm{new}}=B_{\mathrm{old}}\cdot\frac{S_{\mathrm{old}}}{\min(S_{\mathrm{new}},\,\Sa)} .
\label{eq:rule}
\end{equation}
In short, follow the folklore trade only up to $\Sa$, then hold the batch fixed. For $B_{\mathrm{old}}$, use the batch you have already tuned; if it comes from a noise-scale estimate, compute that estimate in the AdamW frame (\S\ref{sec:sa-early}).

\begin{figure}[t]
\centering
\includegraphics[width=0.85\textwidth]{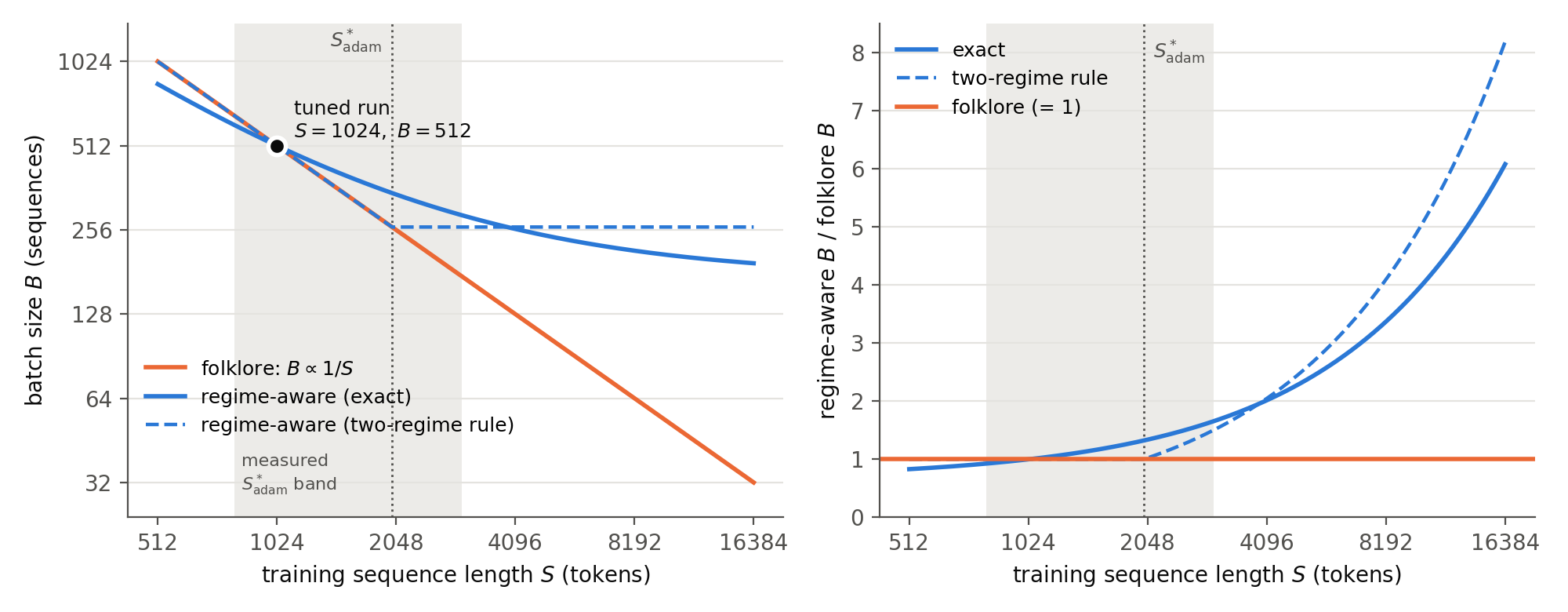}
\caption{\textbf{How the batch should change with sequence length.} We start from a tuned run at $S{=}1024$ and $B{=}512$ with $\Sa\approx2000$, the 1B example in the text. \textbf{Left:} the folklore rule halves the batch every time $S$ doubles. The regime-aware rule, which holds the AdamW update noise fixed (Eq.~\ref{eq:rule-noise}), follows it up to about $\Sa$ and then levels off. The dashed line is the simpler two-regime rule of Eq.~\ref{eq:rule}. The shaded band is the range of $\Sa$ we measured across scales and corpora. \textbf{Right:} how many times larger the regime-aware batch is than the folklore one. For the same number of tokens, this is also how many times fewer optimizer steps the regime-aware run needs.}
\label{fig:batchrule}
\end{figure}

At $S=k\,\Sa$ the folklore batch is $k$ times smaller than the regime-aware one, so the folklore run needs $k$ times more optimizer steps for the same tokens, and its updates are noisier than those of the run it was tuned from. Because $\Sa$ is at most a few thousand tokens in every panel we measured, almost any long-context run is already in this regime.

Take a 1B model with $\Sa\approx2000$, trained at $S=1024$ with $B=512$, that we move to $S=4096$. The folklore rule quarters the batch to $128$; the regime-aware rule stops the trade at $\Sa$ and gives $B\approx260$, about half as many steps. Over a sequence-length warmup to $S=8192$ \citep{li2022stability} the regime-aware batch grows to more than three times the folklore one (Figure~\ref{fig:batchrule}). Far above $\Sa$, the two-regime form of Eq.~\ref{eq:rule} overestimates the exact batch by up to about $1.5\times$, because it drops the per-token term.

\textbf{The rule assumes the data stays the same.} $\Sa$ is a fixed property of a run only while its data mix is fixed, because the floor is set by document structure (\S\ref{sec:nu}). Labs often switch mixes between phases, for example upweighting high-quality data during annealing \citep{hu2024minicpm,grattafiori2024llama3} or moving to long documents for context extension \citep{fu2024data,gao2024prolong,olmo3}. The rule should then be applied phase by phase: re-estimate $\Sa$ from an early checkpoint of each new phase (\S\ref{sec:sa-early}) and anchor Eq.~\ref{eq:rule} to the batch of the phase being left. Section~\ref{sec:discussion} collects the resulting practical advice.

\textbf{A sequence-length schedule.} A single $\Str$ forces a compromise. A short one never builds long-range capability, while a long one spends most of training in the floor regime and, on a corpus of short documents, packs many documents into each sequence. Sequence-length warmup and variable-length curricula already grow $\Str$ in stages \citep{devlin2019bert,li2022stability,pouransari2024dataset}. Our results add one ingredient: match the data to each stage so that $\nu$ stays low, using ordinary short documents in short stages and genuinely long documents in long ones \citep{shi2024incontext,staniszewski2025structured,gao2024prolong}. Eq.~\ref{eq:rule} then sets the batch at each stage.

\section{Related Work}
\label{sec:related}

\paragraph{Gradient noise and critical batch size.} \citet{mccandlish2018empirical} defined the noise scale $\Bc=\Tr(\Sigma)/\lVert\mu\rVert^2$, \citet{kaplan2020scaling} used it to fit critical batch sizes for language models, and \citet{shallue2019measuring} showed that the benefit of larger batches depends on the task and the architecture. Others documented the diminishing returns of very large batches \citep{golmant2018computational} and linked them to gradient diversity \citep{yin2018gradient}, an idea close to ours: correlated tokens are gradients that lack diversity. SGD noise has also been described through the ratio of learning rate to batch size \citep{mandt2017sgd,smith2018bayesian,jastrzebski2017three,smith2018dontdecay}, alongside work on how large batches affect generalization \citep{keskar2017largebatch,hoffer2017train,goyal2017accurate,masters2018revisiting,smith2020generalization} and on layer-wise adaptive optimizers \citep{you2020lamb}. Recent language-model work measures how the critical batch grows with data and model size \citep{zhang2024critbatch,bergsma2025power,deepseek2024llm}, measures it directly \citep{merrill2025critical}, estimates the noise scale cheaply \citep{gray2024normalization}, and shows that small batches remain efficient \citep{marek2025small}. Almost all of this work is about $B$; the sequence length is held fixed or treated as just another way to add tokens.

\paragraph{The closest work.} \citet{islamov2026batch} study batch size and sequence length together under a fixed token budget, for conditional-gradient optimizers such as Scion \citep{pethick2025training}. They model the gradient variance as $\sigma_\star^2/(BS)$, find this a reasonable approximation for a 124M model on FineWeb, and propose growing batch size and sequence length together. Our decomposition agrees with their model for $S\ll\Sstar$ and predicts where it breaks: as $S$ approaches $\Sstar$, the batch should be held fixed rather than traded against $S$ (\S\ref{sec:rule}). To our knowledge, no prior work splits language-model gradient noise into a per-token term and a within-document floor. Our noise scale $\Bc$ falls during training, while \citet{kaplan2020scaling} and \citet{merrill2025critical} report a rising critical batch; Appendix~\ref{app:bcrit} explains why these do not conflict.

\paragraph{Adaptive optimizers and batch size.} Transformers are usually trained with adaptive optimizers, partly because their gradient noise is heavy-tailed \citep{zhang2020adaptive}, and preconditioning changes how an optimizer responds to batch size. Adam and K-FAC have larger critical batches than SGD \citep{zhang2019algorithmic}, adaptive methods follow a square-root learning-rate rule \citep{malladi2022sdes}, Adam gains more from large batches \citep{kunstner2023noise}, and the best Adam learning rate is not monotone in batch size \citep{li2024surge}. We approach this from the measurement side, reading the preconditioner directly from AdamW's saved state \citep{kingma2015adam,loshchilov2019adamw}. Optimizers without a per-coordinate second moment, such as Muon \citep{jordan2024muon}, would need a different weighting.

\paragraph{Sequence packing and document boundaries.} Packing several documents into each training sequence is standard practice \citep{brown2020gpt3}, and how it is done matters. Masking attention across documents avoids cross-contamination \citep{krell2021packing,grattafiori2024llama3}, intra-document masking and retrieval-based construction improve language modeling \citep{zhao2024sequence}, best-fit packing reduces harmful truncation \citep{ding2024fewer}, and grouping related documents improves long-context ability \citep{shi2024incontext,staniszewski2025structured}. These studies measure how document boundaries affect loss and accuracy; we measure how they affect the gradient.

\paragraph{Sequence length, long context, and curricula.} Training on short sequences before long ones is a form of curriculum learning \citep{bengio2009curriculum} that goes back to BERT \citep{devlin2019bert} and has been studied as sequence-length warmup \citep{li2022stability} and variable-length curricula \citep{pouransari2024dataset}. Long-context extension usually keeps the tokens per step fixed \citep{xiong2024effective,fu2024data}, benefits from long documents such as books \citep{gao2024prolong}, and relies on positional encodings \citep{su2021rope,press2022alibi} and efficient attention \citep{dao2022flashattention}. These works ask what a longer context buys; we ask what it costs in gradient noise.

\paragraph{Scaling laws and training dynamics.} Compute-optimal scaling laws \citep{kaplan2020scaling,hoffmann2022chinchilla} and their data-constrained versions \citep{muennighoff2023scaling} choose model size and token count but treat $S$ as fixed. Our results add the training length, chosen relative to a critical length that can be measured early in training. The growing gradient signal we observe also fits with rising curvature early in training \citep{jastrzebski2020breakeven} and with edge-of-stability dynamics \citep{cohen2021eos}.

\section{Conclusion}
\label{sec:discussion}

The usual rule for trading batch size against sequence length treats every token in a batch as an independent sample. Our measurements show where that picture holds and where it breaks. Tokens in the same document share context, so their gradients are correlated, and a longer sequence reduces gradient noise only up to a critical length $\Sstar=\sigh/\sigch$. Below it, more tokens per sequence act much like more sequences per batch; above it, they add context but little new signal. The floor that sets this length comes from the data, in particular from how many documents each training sequence holds. Measured in AdamW's update space, the critical length becomes a practical quantity: $\Sa$ settles early in training and stays mostly stable across our model sizes, and at 1B across both corpora, although it rises with the training length. Gradient noise and capability are separate questions, however. Going past $\Sa$ costs little in validation loss, but what the model learns depends on what fills each sequence, and building long sequences from short or broken documents can hurt downstream scores. Sequence length is therefore not just another way to add tokens to a batch. It is a design choice to be made together with the batch size, the data mix and the attention mask.

\paragraph{What this means in practice.} Our results suggest the following steps for choosing the training sequence length and the batch size. Appendix~\ref{sec:practitioner} collects the evidence behind each one.
\begin{enumerate}
\item \textbf{Measure $\Sa$ early.} Take a checkpoint about $15\%$ of the way into training, measure the gradient covariance on a small grid of batch sizes and sequence lengths, and fit the two-term equation in the AdamW frame, with $\hat v$ read from the saved optimizer state (\S\ref{sec:sa-early}). In our runs $\Sa$ then stayed within about a factor of two for the rest of training. Because $\Sa$ rises with the training length, measure it at the length you plan to use.
\item \textbf{Spend most of training near $\Sa$.} An $\Str$ between about $0.6\,\Sa$ and $1.5\,\Sa$ gave the lowest validation loss in our runs (Table~\ref{tab:valloss}). With the tokens per step fixed, a longer sequence below $\Sa$ gives each token more context at no cost in gradient noise; above $\Sa$, the smaller batch makes each update noisier.
\item \textbf{Go longer for capability, not for efficiency.} If the model needs a long context window, a long-$\Str$ stage is affordable: in our three well-trained panels, training past $\Sa$ raised the validation loss by less than $0.07\nats$ (\S\ref{sec:nu-cost}). Plan that stage for what it adds to the model, not to reduce gradient noise.
\item \textbf{Fill long sequences with long documents.} When $\Str$ is much longer than a typical document, each sequence becomes a stack of unrelated texts and $\nu$ is high. This barely shows in the loss but can show in downstream scores (\S\ref{sec:nu-cost}), so track both. Build long stages from genuinely long documents, or mask attention across documents, which kept $\Sa$ near $1{,}000$ and lowered the loss in our 350M runs (\S\ref{sec:masking}).
\item \textbf{Stop shrinking the batch once $\Str$ passes $\Sa$.} Below $\Sa$, halving the batch when the sequence length doubles keeps the update noise roughly constant. Above $\Sa$, it only adds optimizer steps and noise. Eq.~\ref{eq:rule} handles both regimes: in our 1B example, moving from $S{=}1024$ to $4096$ calls for $B\approx260$ instead of the folklore $128$, about half as many steps (\S\ref{sec:rule}).
\item \textbf{Re-measure when the data changes.} The floor, and with it $\Sa$, depends on document structure. When a new training phase changes the mix, as in annealing or long-context extension, measure $\Sa$ again on an early checkpoint of that phase and apply the batch rule from there.
\end{enumerate}

\paragraph{Limitations.} We study sequence length only through gradient noise. In practice $\Str$ is also set by the context window the model must support and by the cost of attention, and long-context abilities such as retrieval or reasoning across documents need long training sequences whatever the noise says. Our downstream evaluation uses short-context benchmarks at 1B, so it shows what training past $\Sa$ costs but not what it buys. Real pre-training also mixes many sources (web, code, books, mathematics, multilingual and synthetic data) and changes the mix between phases, while we study two single-source corpora; how $\Sa$ behaves for a mixture is open. Our models reach only 1B parameters and use one architecture family, AdamW and a cosine schedule. Most runs use a single seed, $\nu$ rises with $\Str$ on FineWeb, masking was tested only at 350M, and the batch-size rule has not yet been checked in end-to-end training.

\makeatletter
\if@accepted
\section*{Acknowledgments}
The author thanks Volkan Cevher for early discussions during the project. The author also thanks colleagues at Amazon AGI, where part of this work was done, in particular Mayank Kulkarni, Valentyn Boreiko and Moritz Haas.
\fi
\makeatother

\bibliographystyle{tmlr}
\bibliography{references}

\begin{thebibliography}{87}
\providecommand{\natexlab}[1]{#1}
\providecommand{\url}[1]{\texttt{#1}}
\expandafter\ifx\csname urlstyle\endcsname\relax
  \providecommand{\doi}[1]{doi: #1}\else
  \providecommand{\doi}{doi: \begingroup \urlstyle{rm}\Url}\fi

\bibitem[Bakouch et~al.(2025)Bakouch, Ben~Allal, et~al.]{smollm3}
Elie Bakouch, Loubna Ben~Allal, et~al.
\newblock {SmolLM3}: smol, multilingual, long-context reasoner.
\newblock \url{https://huggingface.co/blog/smollm3}, 2025.

\bibitem[Bengio et~al.(2009)Bengio, Louradour, Collobert, and
  Weston]{bengio2009curriculum}
Yoshua Bengio, J{\'e}r{\^o}me Louradour, Ronan Collobert, and Jason Weston.
\newblock Curriculum learning.
\newblock In \emph{International Conference on Machine Learning (ICML)}, pp.\
  41--48, 2009.

\bibitem[Bergsma et~al.(2025)Bergsma, Dey, Gosal, Gray, Soboleva, and
  Hestness]{bergsma2025power}
Shane Bergsma, Nolan Dey, Gurpreet Gosal, Gavia Gray, Daria Soboleva, and Joel
  Hestness.
\newblock Power lines: Scaling laws for weight decay and batch size in {LLM}
  pre-training.
\newblock In \emph{Advances in Neural Information Processing Systems
  (NeurIPS)}, 2025.

\bibitem[Biderman et~al.(2024)Biderman, Schoelkopf, Sutawika,
  et~al.]{biderman2024lessons}
Stella Biderman, Hailey Schoelkopf, Lintang Sutawika, et~al.
\newblock Lessons from the trenches on reproducible evaluation of language
  models.
\newblock \emph{arXiv preprint arXiv:2405.14782}, 2024.

\bibitem[Bottou et~al.(2018)Bottou, Curtis, and
  Nocedal]{bottou2018optimization}
L{\'e}on Bottou, Frank~E. Curtis, and Jorge Nocedal.
\newblock Optimization methods for large-scale machine learning.
\newblock \emph{SIAM Review}, 60\penalty0 (2):\penalty0 223--311, 2018.

\bibitem[Brown et~al.(2020)Brown, Mann, Ryder, Subbiah, et~al.]{brown2020gpt3}
Tom~B. Brown, Benjamin Mann, Nick Ryder, Melanie Subbiah, et~al.
\newblock Language models are few-shot learners.
\newblock In \emph{Advances in Neural Information Processing Systems
  (NeurIPS)}, 2020.

\bibitem[Chen et~al.(2023)Chen, Wong, Chen, and Tian]{chen2023pi}
Shouyuan Chen, Sherman Wong, Liangjian Chen, and Yuandong Tian.
\newblock Extending context window of large language models via positional
  interpolation.
\newblock \emph{arXiv preprint arXiv:2306.15595}, 2023.

\bibitem[Clark et~al.(2018)Clark, Cowhey, Etzioni, Khot, Sabharwal, Schoenick,
  and Tafjord]{clark2018arc}
Peter Clark, Isaac Cowhey, Oren Etzioni, Tushar Khot, Ashish Sabharwal, Carissa
  Schoenick, and Oyvind Tafjord.
\newblock Think you have solved question answering? try {ARC}, the {AI2}
  reasoning challenge.
\newblock \emph{arXiv preprint arXiv:1803.05457}, 2018.

\bibitem[Cohen et~al.(2021)Cohen, Kaur, Li, Kolter, and
  Talwalkar]{cohen2021eos}
Jeremy~M. Cohen, Simran Kaur, Yuanzhi Li, J.~Zico Kolter, and Ameet Talwalkar.
\newblock Gradient descent on neural networks typically occurs at the edge of
  stability.
\newblock In \emph{International Conference on Learning Representations
  (ICLR)}, 2021.

\bibitem[Dao et~al.(2022)Dao, Fu, Ermon, Rudra, and
  R{\'e}]{dao2022flashattention}
Tri Dao, Daniel~Y. Fu, Stefano Ermon, Atri Rudra, and Christopher R{\'e}.
\newblock {FlashAttention}: Fast and memory-efficient exact attention with
  {IO}-awareness.
\newblock In \emph{Advances in Neural Information Processing Systems
  (NeurIPS)}, 2022.

\bibitem[{DeepSeek-AI}(2024{\natexlab{a}})]{deepseek2024llm}
{DeepSeek-AI}.
\newblock {DeepSeek LLM}: Scaling open-source language models with longtermism.
\newblock \emph{arXiv preprint arXiv:2401.02954}, 2024{\natexlab{a}}.

\bibitem[{DeepSeek-AI}(2024{\natexlab{b}})]{deepseek2024v3}
{DeepSeek-AI}.
\newblock {DeepSeek-V3} technical report.
\newblock \emph{arXiv preprint arXiv:2412.19437}, 2024{\natexlab{b}}.

\bibitem[Defazio(2025)]{defazio2025gradients}
Aaron Defazio.
\newblock Why gradients rapidly increase near the end of training.
\newblock \emph{arXiv preprint arXiv:2506.02285}, 2025.

\bibitem[Dekel et~al.(2012)Dekel, Gilad-Bachrach, Shamir, and
  Xiao]{dekel2012optimal}
Ofer Dekel, Ran Gilad-Bachrach, Ohad Shamir, and Lin Xiao.
\newblock Optimal distributed online prediction using mini-batches.
\newblock \emph{Journal of Machine Learning Research}, 13:\penalty0 165--202,
  2012.

\bibitem[Devlin et~al.(2019)Devlin, Chang, Lee, and Toutanova]{devlin2019bert}
Jacob Devlin, Ming-Wei Chang, Kenton Lee, and Kristina Toutanova.
\newblock {BERT}: Pre-training of deep bidirectional transformers for language
  understanding.
\newblock In \emph{Proceedings of NAACL-HLT}, 2019.

\bibitem[Ding et~al.(2024)Ding, Wang, Paolini, Kumar, Deoras, Roth, and
  Soatto]{ding2024fewer}
Hantian Ding, Zijian Wang, Giovanni Paolini, Varun Kumar, Anoop Deoras, Dan
  Roth, and Stefano Soatto.
\newblock Fewer truncations improve language modeling.
\newblock In \emph{International Conference on Machine Learning (ICML)}, pp.\
  11030--11048, 2024.

\bibitem[Efron(1979)]{efron1979bootstrap}
Bradley Efron.
\newblock Bootstrap methods: Another look at the jackknife.
\newblock \emph{The Annals of Statistics}, 7\penalty0 (1):\penalty0 1--26,
  1979.

\bibitem[Fu et~al.(2024)Fu, Panda, Niu, Yue, Hajishirzi, Kim, and
  Peng]{fu2024data}
Yao Fu, Rameswar Panda, Xinyao Niu, Xiang Yue, Hannaneh Hajishirzi, Yoon Kim,
  and Hao Peng.
\newblock Data engineering for scaling language models to 128{K} context.
\newblock In \emph{International Conference on Machine Learning (ICML)}, 2024.

\bibitem[Gao et~al.(2025)Gao, Wettig, Yen, and Chen]{gao2024prolong}
Tianyu Gao, Alexander Wettig, Howard Yen, and Danqi Chen.
\newblock How to train long-context language models (effectively).
\newblock In \emph{Proceedings of the 63rd Annual Meeting of the Association
  for Computational Linguistics (ACL)}, pp.\  7376--7399, 2025.

\bibitem[{GLM-4.5 Team}(2025)]{glm45}
{GLM-4.5 Team}.
\newblock {GLM-4.5}: Agentic, reasoning, and coding ({ARC}) foundation models.
\newblock \emph{arXiv preprint arXiv:2508.06471}, 2025.

\bibitem[Golmant et~al.(2018)Golmant, Vemuri, Yao, Feinberg, Gholami, Rothauge,
  Mahoney, and Gonzalez]{golmant2018computational}
Noah Golmant, Nikita Vemuri, Zhewei Yao, Vladimir Feinberg, Amir Gholami, Kai
  Rothauge, Michael~W. Mahoney, and Joseph Gonzalez.
\newblock On the computational inefficiency of large batch sizes for stochastic
  gradient descent.
\newblock \emph{arXiv preprint arXiv:1811.12941}, 2018.

\bibitem[Goyal et~al.(2017)Goyal, Doll{\'a}r, Girshick,
  et~al.]{goyal2017accurate}
Priya Goyal, Piotr Doll{\'a}r, Ross Girshick, et~al.
\newblock Accurate, large minibatch {SGD}: Training {ImageNet} in 1 hour.
\newblock \emph{arXiv preprint arXiv:1706.02677}, 2017.

\bibitem[Grattafiori et~al.(2024)Grattafiori, Dubey,
  et~al.]{grattafiori2024llama3}
Aaron Grattafiori, Abhimanyu Dubey, et~al.
\newblock The {Llama} 3 herd of models.
\newblock \emph{arXiv preprint arXiv:2407.21783}, 2024.

\bibitem[Gray et~al.(2024)Gray, Tiwari, Bergsma, and
  Hestness]{gray2024normalization}
Gavia Gray, Aman Tiwari, Shane Bergsma, and Joel Hestness.
\newblock Normalization layer per-example gradients are sufficient to predict
  gradient noise scale in transformers.
\newblock In \emph{Advances in Neural Information Processing Systems
  (NeurIPS)}, 2024.

\bibitem[H{\"a}gele et~al.(2024)H{\"a}gele, Bakouch, Kosson, Ben~Allal,
  Von~Werra, and Jaggi]{hagele2024scaling}
Alexander H{\"a}gele, Elie Bakouch, Atli Kosson, Loubna Ben~Allal, Leandro
  Von~Werra, and Martin Jaggi.
\newblock Scaling laws and compute-optimal training beyond fixed training
  durations.
\newblock In \emph{Advances in Neural Information Processing Systems
  (NeurIPS)}, 2024.

\bibitem[Hendrycks et~al.(2021)Hendrycks, Burns, Basart, Zou, Mazeika, Song,
  and Steinhardt]{hendrycks2021mmlu}
Dan Hendrycks, Collin Burns, Steven Basart, Andy Zou, Mantas Mazeika, Dawn
  Song, and Jacob Steinhardt.
\newblock Measuring massive multitask language understanding.
\newblock In \emph{International Conference on Learning Representations
  (ICLR)}, 2021.

\bibitem[Hochreiter \& Schmidhuber(1997)Hochreiter and
  Schmidhuber]{hochreiter1997flat}
Sepp Hochreiter and J{\"u}rgen Schmidhuber.
\newblock Flat minima.
\newblock \emph{Neural Computation}, 9\penalty0 (1):\penalty0 1--42, 1997.

\bibitem[Hoffer et~al.(2017)Hoffer, Hubara, and Soudry]{hoffer2017train}
Elad Hoffer, Itay Hubara, and Daniel Soudry.
\newblock Train longer, generalize better: Closing the generalization gap in
  large batch training of neural networks.
\newblock In \emph{Advances in Neural Information Processing Systems
  (NeurIPS)}, 2017.

\bibitem[Hoffmann et~al.(2022)Hoffmann, Borgeaud, Mensch, Buchatskaya, Cai,
  Rutherford, de~Las~Casas, Hendricks, Welbl, Clark,
  et~al.]{hoffmann2022chinchilla}
Jordan Hoffmann, Sebastian Borgeaud, Arthur Mensch, Elena Buchatskaya, Trevor
  Cai, Eliza Rutherford, Diego de~Las~Casas, Lisa~Anne Hendricks, Johannes
  Welbl, Aidan Clark, et~al.
\newblock Training compute-optimal large language models.
\newblock In \emph{Advances in Neural Information Processing Systems
  (NeurIPS)}, 2022.

\bibitem[Hu et~al.(2024)]{hu2024minicpm}
Shengding Hu et~al.
\newblock {MiniCPM}: Unveiling the potential of small language models with
  scalable training strategies.
\newblock \emph{arXiv preprint arXiv:2404.06395}, 2024.

\bibitem[Islamov et~al.(2026)Islamov, Machacek, Lucchi, Silveti-Falls,
  Gorbunov, and Cevher]{islamov2026batch}
Rustem Islamov, Roman Machacek, Aurelien Lucchi, Antonio Silveti-Falls, Eduard
  Gorbunov, and Volkan Cevher.
\newblock On the role of batch size in stochastic conditional gradient methods.
\newblock In \emph{International Conference on Machine Learning (ICML)}, 2026.

\bibitem[Jastrz{\k{e}}bski et~al.(2017)Jastrz{\k{e}}bski, Kenton, Arpit,
  Ballas, Fischer, Bengio, and Storkey]{jastrzebski2017three}
Stanis{\l}aw Jastrz{\k{e}}bski, Zachary Kenton, Devansh Arpit, Nicolas Ballas,
  Asja Fischer, Yoshua Bengio, and Amos Storkey.
\newblock Three factors influencing minima in {SGD}.
\newblock \emph{arXiv preprint arXiv:1711.04623}, 2017.

\bibitem[Jastrz{\k{e}}bski et~al.(2020)]{jastrzebski2020breakeven}
Stanis{\l}aw Jastrz{\k{e}}bski et~al.
\newblock The break-even point on optimization trajectories of deep neural
  networks.
\newblock In \emph{International Conference on Learning Representations
  (ICLR)}, 2020.

\bibitem[Jordan et~al.(2024)Jordan, Jin, Boza, You, Cesista, Newhouse, and
  Bernstein]{jordan2024muon}
Keller Jordan, Yuchen Jin, Vlado Boza, Jiacheng You, Franz Cesista, Laker
  Newhouse, and Jeremy Bernstein.
\newblock Muon: An optimizer for hidden layers in neural networks.
\newblock \url{https://kellerjordan.github.io/posts/muon/}, 2024.

\bibitem[Kaplan et~al.(2020)Kaplan, McCandlish, Henighan, Brown, Chess, Child,
  Gray, Radford, Wu, and Amodei]{kaplan2020scaling}
Jared Kaplan, Sam McCandlish, Tom Henighan, Tom~B. Brown, Benjamin Chess, Rewon
  Child, Scott Gray, Alec Radford, Jeffrey Wu, and Dario Amodei.
\newblock Scaling laws for neural language models.
\newblock \emph{arXiv preprint arXiv:2001.08361}, 2020.

\bibitem[Keskar et~al.(2017)Keskar, Mudigere, Nocedal, Smelyanskiy, and
  Tang]{keskar2017largebatch}
Nitish~Shirish Keskar, Dheevatsa Mudigere, Jorge Nocedal, Mikhail Smelyanskiy,
  and Ping Tak~Peter Tang.
\newblock On large-batch training for deep learning: Generalization gap and
  sharp minima.
\newblock In \emph{International Conference on Learning Representations
  (ICLR)}, 2017.

\bibitem[{Kimi Team}(2025)]{kimik2}
{Kimi Team}.
\newblock {Kimi K2}: Open agentic intelligence.
\newblock \emph{arXiv preprint arXiv:2507.20534}, 2025.

\bibitem[Kingma \& Ba(2015)Kingma and Ba]{kingma2015adam}
Diederik~P. Kingma and Jimmy Ba.
\newblock Adam: A method for stochastic optimization.
\newblock In \emph{International Conference on Learning Representations
  (ICLR)}, 2015.

\bibitem[Kish(1965)]{kish1965survey}
Leslie Kish.
\newblock \emph{Survey Sampling}.
\newblock John Wiley \& Sons, New York, 1965.

\bibitem[Krell et~al.(2021)Krell, Kosec, Perez, and
  Fitzgibbon]{krell2021packing}
Mario~Michael Krell, Matej Kosec, Sergio~P. Perez, and Andrew Fitzgibbon.
\newblock Efficient sequence packing without cross-contamination: Accelerating
  large language models without impacting performance.
\newblock \emph{arXiv preprint arXiv:2107.02027}, 2021.

\bibitem[Kunstner et~al.(2023)Kunstner, Chen, Lavington, and
  Schmidt]{kunstner2023noise}
Frederik Kunstner, Jacques Chen, Jonathan~Wilder Lavington, and Mark Schmidt.
\newblock Noise is not the main factor behind the gap between {SGD} and {Adam}
  on transformers, but sign descent might be.
\newblock In \emph{International Conference on Learning Representations
  (ICLR)}, 2023.

\bibitem[Li et~al.(2022)Li, Zhang, and He]{li2022stability}
Conglong Li, Minjia Zhang, and Yuxiong He.
\newblock The stability-efficiency dilemma: Investigating sequence length
  warmup for training {GPT} models.
\newblock In \emph{Advances in Neural Information Processing Systems
  (NeurIPS)}, 2022.

\bibitem[Li et~al.(2024)]{li2024surge}
Shuaipeng Li et~al.
\newblock Surge phenomenon in optimal learning rate and batch size scaling.
\newblock In \emph{Advances in Neural Information Processing Systems
  (NeurIPS)}, 2024.

\bibitem[Loshchilov \& Hutter(2017)Loshchilov and Hutter]{loshchilov2017sgdr}
Ilya Loshchilov and Frank Hutter.
\newblock {SGDR}: Stochastic gradient descent with warm restarts.
\newblock In \emph{International Conference on Learning Representations
  (ICLR)}, 2017.

\bibitem[Loshchilov \& Hutter(2019)Loshchilov and Hutter]{loshchilov2019adamw}
Ilya Loshchilov and Frank Hutter.
\newblock Decoupled weight decay regularization.
\newblock In \emph{International Conference on Learning Representations
  (ICLR)}, 2019.

\bibitem[Ma et~al.(2018)Ma, Bassily, and Belkin]{ma2018power}
Siyuan Ma, Raef Bassily, and Mikhail Belkin.
\newblock The power of interpolation: Understanding the effectiveness of {SGD}
  in modern over-parametrized learning.
\newblock In \emph{International Conference on Machine Learning (ICML)}, pp.\
  3325--3334, 2018.

\bibitem[Malladi et~al.(2022)Malladi, Lyu, Panigrahi, and
  Arora]{malladi2022sdes}
Sadhika Malladi, Kaifeng Lyu, Abhishek Panigrahi, and Sanjeev Arora.
\newblock On the {SDE}s and scaling rules for adaptive gradient algorithms.
\newblock In \emph{Advances in Neural Information Processing Systems
  (NeurIPS)}, 2022.

\bibitem[Mandt et~al.(2017)Mandt, Hoffman, and Blei]{mandt2017sgd}
Stephan Mandt, Matthew~D. Hoffman, and David~M. Blei.
\newblock Stochastic gradient descent as approximate {B}ayesian inference.
\newblock \emph{Journal of Machine Learning Research}, 18\penalty0
  (134):\penalty0 1--35, 2017.

\bibitem[Marek et~al.(2025)Marek, Lotfi, Somasundaram, Wilson, and
  Goldblum]{marek2025small}
Martin Marek, Sanae Lotfi, Aditya Somasundaram, Andrew~Gordon Wilson, and Micah
  Goldblum.
\newblock Small batch size training for language models: When vanilla {SGD}
  works, and why gradient accumulation is wasteful.
\newblock In \emph{Advances in Neural Information Processing Systems
  (NeurIPS)}, 2025.

\bibitem[Masters \& Luschi(2018)Masters and Luschi]{masters2018revisiting}
Dominic Masters and Carlo Luschi.
\newblock Revisiting small batch training for deep neural networks.
\newblock \emph{arXiv preprint arXiv:1804.07612}, 2018.

\bibitem[McCandlish et~al.(2018)McCandlish, Kaplan, Amodei, and {OpenAI Dota
  Team}]{mccandlish2018empirical}
Sam McCandlish, Jared Kaplan, Dario Amodei, and {OpenAI Dota Team}.
\newblock An empirical model of large-batch training.
\newblock \emph{arXiv preprint arXiv:1812.06162}, 2018.

\bibitem[Merity et~al.(2017)Merity, Xiong, Bradbury, and
  Socher]{merity2017pointer}
Stephen Merity, Caiming Xiong, James Bradbury, and Richard Socher.
\newblock Pointer sentinel mixture models.
\newblock In \emph{International Conference on Learning Representations
  (ICLR)}, 2017.

\bibitem[Merrill et~al.(2025)Merrill, Arora, Groeneveld, and
  Hajishirzi]{merrill2025critical}
William Merrill, Shane Arora, Dirk Groeneveld, and Hannaneh Hajishirzi.
\newblock Critical batch size revisited: A simple empirical approach to
  large-batch language model training.
\newblock In \emph{Advances in Neural Information Processing Systems
  (NeurIPS)}, 2025.

\bibitem[{Microsoft AI}(2026)]{maithinking1}
{Microsoft AI}.
\newblock {MAI-Thinking-1}: Building a hill-climbing machine.
\newblock Technical report,
  \url{https://microsoft.ai/wp-content/uploads/2026/06/main_20260602_2.pdf},
  2026.

\bibitem[Muennighoff et~al.(2023)Muennighoff, Rush, Barak, Le~Scao, Piktus,
  Tazi, Pyysalo, Wolf, and Raffel]{muennighoff2023scaling}
Niklas Muennighoff, Alexander~M. Rush, Boaz Barak, Teven Le~Scao, Aleksandra
  Piktus, Nouamane Tazi, Sampo Pyysalo, Thomas Wolf, and Colin Raffel.
\newblock Scaling data-constrained language models.
\newblock In \emph{Advances in Neural Information Processing Systems
  (NeurIPS)}, 2023.

\bibitem[{NVIDIA}(2026)]{nemotron3super}
{NVIDIA}.
\newblock {Nemotron 3 Super}: Open, efficient mixture-of-experts hybrid
  {Mamba-Transformer} model for agentic reasoning.
\newblock \emph{arXiv preprint arXiv:2604.12374}, 2026.

\bibitem[Penedo et~al.(2024)Penedo, Kydl{\'\i}{\v{c}}ek, Ben~Allal, Lozhkov,
  Mitchell, Raffel, Von~Werra, and Wolf]{penedo2024fineweb}
Guilherme Penedo, Hynek Kydl{\'\i}{\v{c}}ek, Loubna Ben~Allal, Anton Lozhkov,
  Margaret Mitchell, Colin Raffel, Leandro Von~Werra, and Thomas Wolf.
\newblock The {FineWeb} datasets: Decanting the web for the finest text data at
  scale.
\newblock In \emph{Advances in Neural Information Processing Systems (NeurIPS),
  Datasets and Benchmarks Track}, 2024.

\bibitem[Pethick et~al.(2025)Pethick, Xie, Antonakopoulos, Zhu, Silveti-Falls,
  and Cevher]{pethick2025training}
Thomas Pethick, Wanyun Xie, Kimon Antonakopoulos, Zhenyu Zhu, Antonio
  Silveti-Falls, and Volkan Cevher.
\newblock Training deep learning models with norm-constrained {LMO}s.
\newblock In \emph{International Conference on Machine Learning (ICML)}, pp.\
  49069--49104, 2025.

\bibitem[Pouransari et~al.(2024)]{pouransari2024dataset}
Hadi Pouransari et~al.
\newblock Dataset decomposition: Faster {LLM} training with variable sequence
  length curriculum.
\newblock In \emph{Advances in Neural Information Processing Systems
  (NeurIPS)}, 2024.

\bibitem[Press \& Wolf(2017)Press and Wolf]{press2017tying}
Ofir Press and Lior Wolf.
\newblock Using the output embedding to improve language models.
\newblock In \emph{Proceedings of the 15th Conference of the European Chapter
  of the Association for Computational Linguistics (EACL)}, 2017.

\bibitem[Press et~al.(2022)Press, Smith, and Lewis]{press2022alibi}
Ofir Press, Noah~A. Smith, and Mike Lewis.
\newblock Train short, test long: Attention with linear biases enables input
  length extrapolation.
\newblock In \emph{International Conference on Learning Representations
  (ICLR)}, 2022.

\bibitem[{Project Apertus}(2025)]{apertus2025}
{Project Apertus}.
\newblock {Apertus}: Democratizing open and compliant {LLMs} for global
  language environments.
\newblock \emph{arXiv preprint arXiv:2509.14233}, 2025.

\bibitem[{Qwen Team}(2025)]{qwen3}
{Qwen Team}.
\newblock {Qwen3} technical report.
\newblock \emph{arXiv preprint arXiv:2505.09388}, 2025.

\bibitem[Radford et~al.(2019)Radford, Wu, Child, Luan, Amodei, and
  Sutskever]{radford2019gpt2}
Alec Radford, Jeffrey Wu, Rewon Child, David Luan, Dario Amodei, and Ilya
  Sutskever.
\newblock Language models are unsupervised multitask learners.
\newblock \emph{OpenAI Technical Report}, 2019.

\bibitem[Rae et~al.(2020)Rae, Potapenko, Jayakumar, Hillier, and
  Lillicrap]{rae2020compressive}
Jack~W. Rae, Anna Potapenko, Siddhant~M. Jayakumar, Chloe Hillier, and
  Timothy~P. Lillicrap.
\newblock Compressive transformers for long-range sequence modelling.
\newblock In \emph{International Conference on Learning Representations
  (ICLR)}, 2020.

\bibitem[Sennrich et~al.(2016)Sennrich, Haddow, and Birch]{sennrich2016bpe}
Rico Sennrich, Barry Haddow, and Alexandra Birch.
\newblock Neural machine translation of rare words with subword units.
\newblock In \emph{Proceedings of the 54th Annual Meeting of the Association
  for Computational Linguistics (ACL)}, 2016.

\bibitem[Shallue et~al.(2019)Shallue, Lee, Antognini, Sohl-Dickstein, Frostig,
  and Dahl]{shallue2019measuring}
Christopher~J. Shallue, Jaehoon Lee, Joseph Antognini, Jascha Sohl-Dickstein,
  Roy Frostig, and George~E. Dahl.
\newblock Measuring the effects of data parallelism on neural network training.
\newblock \emph{Journal of Machine Learning Research}, 20\penalty0
  (112):\penalty0 1--49, 2019.

\bibitem[Shazeer(2020)]{shazeer2020glu}
Noam Shazeer.
\newblock {GLU} variants improve transformer.
\newblock \emph{arXiv preprint arXiv:2002.05202}, 2020.

\bibitem[Shi et~al.(2024)]{shi2024incontext}
Weijia Shi et~al.
\newblock In-context pretraining: Language modeling beyond document boundaries.
\newblock In \emph{International Conference on Learning Representations
  (ICLR)}, 2024.

\bibitem[Smith \& Le(2018)Smith and Le]{smith2018bayesian}
Samuel~L. Smith and Quoc~V. Le.
\newblock A bayesian perspective on generalization and stochastic gradient
  descent.
\newblock In \emph{International Conference on Learning Representations
  (ICLR)}, 2018.

\bibitem[Smith et~al.(2018)Smith, Kindermans, Ying, and Le]{smith2018dontdecay}
Samuel~L. Smith, Pieter-Jan Kindermans, Chris Ying, and Quoc~V. Le.
\newblock Don't decay the learning rate, increase the batch size.
\newblock In \emph{International Conference on Learning Representations
  (ICLR)}, 2018.

\bibitem[Smith et~al.(2020)Smith, Elsen, and De]{smith2020generalization}
Samuel~L. Smith, Erich Elsen, and Soham De.
\newblock On the generalization benefit of noise in stochastic gradient
  descent.
\newblock In \emph{International Conference on Machine Learning (ICML)}, pp.\
  9058--9067, 2020.

\bibitem[Staniszewski et~al.(2025)Staniszewski, Tworkowski,
  et~al.]{staniszewski2025structured}
Konrad Staniszewski, Szymon Tworkowski, et~al.
\newblock Structured packing in {LLM} training improves long context
  utilization.
\newblock In \emph{Proceedings of the AAAI Conference on Artificial
  Intelligence}, 2025.

\bibitem[Su et~al.(2024)Su, Lu, Pan, Murtadha, Wen, and Liu]{su2021rope}
Jianlin Su, Yu~Lu, Shengfeng Pan, Ahmed Murtadha, Bo~Wen, and Yunfeng Liu.
\newblock Roformer: Enhanced transformer with rotary position embedding.
\newblock \emph{Neurocomputing}, 568:\penalty0 127063, 2024.

\bibitem[{Team Olmo} et~al.(2025){Team Olmo}, Ettinger, Bertsch, Kuehl, Graham,
  et~al.]{olmo3}
{Team Olmo}, Allyson Ettinger, Amanda Bertsch, Bailey Kuehl, David Graham,
  et~al.
\newblock Olmo 3.
\newblock \emph{arXiv preprint arXiv:2512.13961}, 2025.

\bibitem[Touvron et~al.(2023)Touvron, Lavril, Izacard,
  et~al.]{touvron2023llama}
Hugo Touvron, Thibaut Lavril, Gautier Izacard, et~al.
\newblock {LLaMA}: Open and efficient foundation language models.
\newblock \emph{arXiv preprint arXiv:2302.13971}, 2023.

\bibitem[Vaswani et~al.(2017)Vaswani, Shazeer, Parmar, Uszkoreit, Jones, Gomez,
  Kaiser, and Polosukhin]{vaswani2017attention}
Ashish Vaswani, Noam Shazeer, Niki Parmar, Jakob Uszkoreit, Llion Jones,
  Aidan~N. Gomez, {\L}ukasz Kaiser, and Illia Polosukhin.
\newblock Attention is all you need.
\newblock In \emph{Advances in Neural Information Processing Systems
  (NeurIPS)}, 2017.

\bibitem[Welford(1962)]{welford1962note}
B.~P. Welford.
\newblock Note on a method for calculating corrected sums of squares and
  products.
\newblock \emph{Technometrics}, 4\penalty0 (3):\penalty0 419--420, 1962.

\bibitem[Xiong et~al.(2024)Xiong, Liu, Molybog, Zhang, Bhargava, Hou, Martin,
  Rungta, Sankararaman, Oguz, et~al.]{xiong2024effective}
Wenhan Xiong, Jingyu Liu, Igor Molybog, Hejia Zhang, Prajjwal Bhargava, Rui
  Hou, Louis Martin, Rashi Rungta, Karthik~Abinav Sankararaman, Barlas Oguz,
  et~al.
\newblock Effective long-context scaling of foundation models.
\newblock In \emph{Proceedings of NAACL-HLT}, 2024.

\bibitem[Yin et~al.(2018)Yin, Pananjady, Lam, Papailiopoulos, Ramchandran, and
  Bartlett]{yin2018gradient}
Dong Yin, Ashwin Pananjady, Max Lam, Dimitris Papailiopoulos, Kannan
  Ramchandran, and Peter Bartlett.
\newblock Gradient diversity: a key ingredient for scalable distributed
  learning.
\newblock In \emph{International Conference on Artificial Intelligence and
  Statistics (AISTATS)}, pp.\  1998--2007, 2018.

\bibitem[You et~al.(2020)You, Li, Reddi, et~al.]{you2020lamb}
Yang You, Jing Li, Sashank Reddi, et~al.
\newblock Large batch optimization for deep learning: Training {BERT} in 76
  minutes.
\newblock In \emph{International Conference on Learning Representations
  (ICLR)}, 2020.

\bibitem[Zellers et~al.(2019)Zellers, Holtzman, Bisk, Farhadi, and
  Choi]{zellers2019hellaswag}
Rowan Zellers, Ari Holtzman, Yonatan Bisk, Ali Farhadi, and Yejin Choi.
\newblock {HellaSwag}: Can a machine really finish your sentence?
\newblock In \emph{Annual Meeting of the Association for Computational
  Linguistics (ACL)}, 2019.

\bibitem[Zhang \& Sennrich(2019)Zhang and Sennrich]{zhang2019rmsnorm}
Biao Zhang and Rico Sennrich.
\newblock Root mean square layer normalization.
\newblock In \emph{Advances in Neural Information Processing Systems
  (NeurIPS)}, 2019.

\bibitem[Zhang et~al.(2019)Zhang, Li, Nado, Martens, Sachdeva, Dahl, Shallue,
  and Grosse]{zhang2019algorithmic}
Guodong Zhang, Lala Li, Zachary Nado, James Martens, Sushant Sachdeva,
  George~E. Dahl, Christopher~J. Shallue, and Roger Grosse.
\newblock Which algorithmic choices matter at which batch sizes? insights from
  a noisy quadratic model.
\newblock In \emph{Advances in Neural Information Processing Systems
  (NeurIPS)}, 2019.

\bibitem[Zhang et~al.(2025)Zhang, Morwani, Vyas, Wu, Zou, Ghai, Foster, and
  Kakade]{zhang2024critbatch}
Hanlin Zhang, Depen Morwani, Nikhil Vyas, Jingfeng Wu, Difan Zou, Udaya Ghai,
  Dean Foster, and Sham Kakade.
\newblock How does critical batch size scale in pre-training?
\newblock In \emph{International Conference on Learning Representations
  (ICLR)}, 2025.

\bibitem[Zhang et~al.(2020)Zhang, Karimireddy, Veit, Kim, Reddi, Kumar, and
  Sra]{zhang2020adaptive}
Jingzhao Zhang, Sai~Praneeth Karimireddy, Andreas Veit, Seungyeon Kim, Sashank
  Reddi, Sanjiv Kumar, and Suvrit Sra.
\newblock Why are adaptive methods good for attention models?
\newblock In \emph{Advances in Neural Information Processing Systems
  (NeurIPS)}, 2020.

\bibitem[Zhao et~al.(2024)Zhao, Qu, et~al.]{zhao2024sequence}
Yu~Zhao, Yuanbin Qu, et~al.
\newblock Analysing the impact of sequence composition on language model
  pre-training.
\newblock In \emph{Proceedings of the 62nd Annual Meeting of the Association
  for Computational Linguistics (ACL)}, pp.\  7897--7912, 2024.

\end{thebibliography}

\appendix
\makeatletter\setlength{\@fptop}{0pt}\makeatother 
\section{Derivation of the Trace Decomposition}
\label{app:deriv}
This appendix works through the derivation behind Eq.~\ref{eq:decomp} one step at a time. Section~\ref{sec:derivation} gives the same argument in words.

\textbf{What we measure.} We need one number that says how noisy a mini-batch gradient is. A natural choice is the average squared distance between the mini-batch gradient and the true mean gradient $\mu$. For any random vector $x$, this average squared distance equals the trace of its covariance:
\begin{align}
\mathbb{E}\lVert x-\mathbb{E}x\rVert^2 &= \Tr(\Cov(x)),
\qquad\text{hence}\qquad
\mathbb{E}\lVert g_{\mathrm{avg}}-\mu\rVert^2 = \Tr(\Cov(g_{\mathrm{avg}})). \label{eq:appa-trace}
\end{align}
This trace is what every one of our measurements estimates. It is not the same as the variance of the gradient norm, $\mathrm{Var}(\lVert g\rVert)$, which only tracks how the length of the gradient fluctuates and misses changes in its direction.

\textbf{The derivation.} Recall the per-sequence average $g_b=\tfrac1S\sum_s g_{b,s}$ and the three assumptions of \S\ref{sec:derivation}: sequences are independent; every token has the same covariance $\Sigma_h=\Cov(g_{b,s})$; and every pair of distinct tokens in a sequence has the same cross-covariance $\Sigma_{ch}=\Cov(g_{b,s},g_{b,s'})$ for $s\neq s'$. The derivation then takes four lines:
\begin{align}
\Cov(g_b)        &= \tfrac{1}{S^2}\big[\,S\,\Sigma_h + S(S-1)\,\Sigma_{ch}\,\big], \label{eq:appa-seq}\\[2pt]
                 &= \tfrac1S\,\Sigma_h + \big(1-\tfrac1S\big)\,\Sigma_{ch}, \label{eq:appa-seq2}\\[2pt]
\Cov(g_{\mathrm{avg}}) &= \tfrac1B\,\Cov(g_b), \label{eq:appa-avg}\\[2pt]
\Tr\!\big(\Cov(g_{\mathrm{avg}})\big)\cdot B &= \frac{\sigh}{S} + \sigch\Big(1-\frac1S\Big),
\qquad \sigh=\Tr(\Sigma_h),\ \ \sigch=\Tr(\Sigma_{ch}). \label{eq:appa-final}
\end{align}
The first line counts pairs of tokens. A sequence of $S$ tokens has $S$ pairs of a token with itself, each contributing $\Sigma_h$, and $S(S-1)$ pairs of distinct tokens, each contributing $\Sigma_{ch}$. Dividing through by $S^2$ gives the second line. The third line uses the independence of sequences: averaging $B$ of them divides the covariance by $B$. Taking the trace and multiplying by $B$ gives the last line, which is Eq.~\ref{eq:decomp}.

\textbf{What the two terms mean.} $\sigh$ is the total variance of a single token's gradient. $\sigch$ is the total covariance between the gradients of two different tokens in the same sequence. In our runs $\sigh/\sigch$ is around $10^3$, so most of the noise belongs to individual tokens. The small shared part is what sets the floor and stops the noise from falling as $1/S$ forever.

\textbf{A link to survey statistics.} The same formula appears in survey sampling, where it is called the \emph{design effect} of cluster sampling \citep{kish1965survey}. If you survey people in clusters, such as whole households, people in the same cluster tend to answer alike, so each extra person adds less information than an independent draw would. Here the cluster is the training sequence and the within-cluster correlation is $\rho=\sigch/\sigh$. The critical length is then simply $\Sstar=1/\rho$: the cluster size at which the shared part of the noise catches up with the individual part.

\section{AdamW Update-Space Derivation and the $\hat v$ Floor}
\label{app:adam}
The main text measures noise in two frames. The gradient frame looks at the raw gradient. The AdamW frame looks at the update AdamW actually applies to the weights. This appendix explains how the second frame is defined and computed.

\textbf{From gradients to updates.} AdamW does not step along the raw gradient. It divides each coordinate by a running estimate of that coordinate's typical size, $\sqrt{\hat v_i}$. Ignoring momentum, the update and the matrix that produces it are
\begin{align}
\Delta\theta_i &\propto \frac{g_i}{\sqrt{\hat v_i}+\epsilon}, \label{eq:appb-step}\\[2pt]
P &= \mathrm{diag}\!\Big(\tfrac{1}{\sqrt{\hat v_i}+\epsilon}\Big). \label{eq:appb-P}
\end{align}
$P$ is a diagonal preconditioner. Coordinates with large gradients (large $\hat v_i$) are scaled down, and coordinates with small gradients are scaled up.

\textbf{Noise in update space.} What moves the weights is $Pg$, so the noise that matters is the noise in $Pg$. At a given checkpoint $P$ is fixed, so the covariance of $Pg$ is just $P\,\Cov(g)\,P$. Applying this to each term of the decomposition gives the AdamW-frame quantities. Each one is a sum over parameters, weighted by $1/(\sqrt{\hat v_i}+\epsilon)^2$:
\begin{align}
\sight  &= \Tr(P\,\Sigma_h\,P)  = \sum_i \frac{(\Sigma_h)_{ii}}{(\sqrt{\hat v_i}+\epsilon)^2}, \label{eq:appb-sigh}\\[2pt]
\sighct &= \Tr(P\,\Sigma_{ch}\,P) = \sum_i \frac{(\Sigma_{ch})_{ii}}{(\sqrt{\hat v_i}+\epsilon)^2}, \label{eq:appb-sigch}\\[2pt]
\Sa     &= \sight/\sighct, \label{eq:appb-sstar}\\[2pt]
\Bca    &= \Tr(P\,\Sigma\,P)\,/\,\lVert P\mu\rVert^2. \label{eq:appb-bcrit}
\end{align}
The last line is the AdamW-frame version of the noise-scale critical batch, used in \S\ref{sec:adam} and Appendix~\ref{app:bcrit}.

\textbf{Why the weighting does not cancel.} Since the same $P$ appears in the numerator and the denominator, one might expect it to cancel in the ratio $\Sa=\sight/\sighct$. It does not, because the two terms are dominated by different parameters. The per-token noise $\sigh$ comes mostly from parameters that are active on almost every token. These tend to have large gradients, and hence large $\hat v$, so AdamW scales them down. The floor $\sigch$ comes more from parameters that respond to particular documents. These fire less often and tend to have smaller $\hat v$, so AdamW scales them up. The reweighting therefore changes the two terms by different amounts, and the ratio moves.

\textbf{Handling $\hat v\approx0$.} About $0.1\%$ of parameters have $\hat v$ close to zero, for example embeddings of rare tokens that have hardly been seen, or normalization gains that barely change. Dividing by such tiny values would let these few parameters dominate the sums. To prevent this, we raise every $\hat v_i$ below the 5th percentile (taken over all parameters) up to that percentile before weighting. The exact cutoff hardly matters: moving it anywhere from the 1st to the 10th percentile changes $\Sa$ by less than $5\%$.

\section{The Noise-Scale $\Bc$ During Training}
\label{app:bcrit}
Every measurement also gives us the signal, the squared length of the mean gradient $\lVert\hat\mu\rVert^2$. That lets us follow the noise-scale critical batch $\Bc=\Tr(\Sigma)/\lVert\mu\rVert^2$ (Eq.~\ref{eq:bcrit}) through training. $\Bc$ compares noise with signal. When it is large, each gradient is mostly noise and a large batch is needed to average it out. When it is small, the signal is strong and a small batch is enough.

\begin{figure}[t]
\centering
\includegraphics[width=0.92\textwidth]{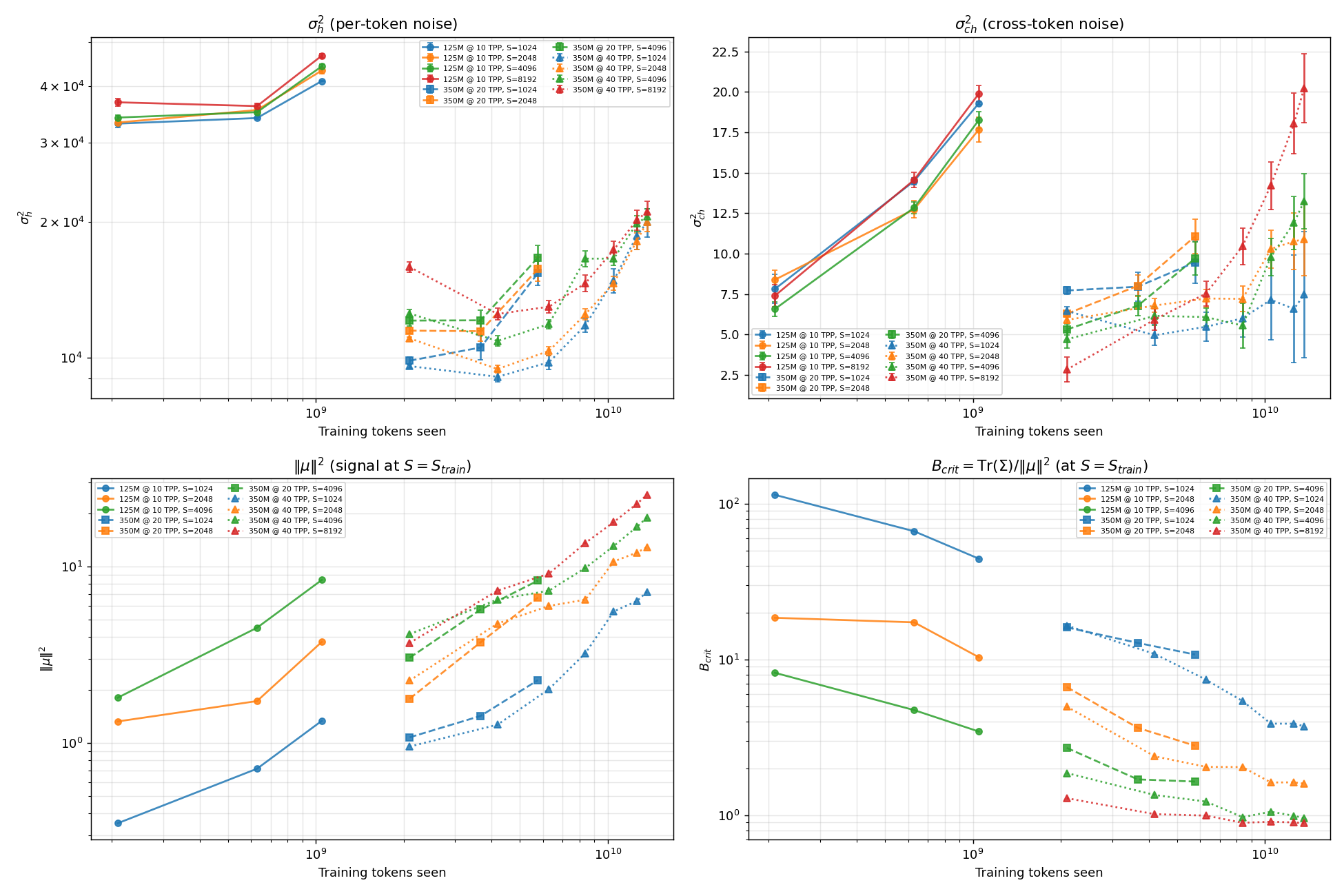}
\caption{\textbf{How the noise terms, the signal and $\Bc$ change during training}, with all three model sizes overlaid. The signal $\lVert\mu\rVert^2$ grows fastest, $\sigch$ second and $\sigh$ slowest, so $\Bc$ (bottom right) falls through training.}
\label{fig:traj}
\end{figure}

\textbf{$\Bc$ falls during training.} Figure~\ref{fig:traj} shows the trajectories. The noise terms grow only modestly (\S\ref{sec:hch-evolution}), while the signal grows $2$ to $4$ times over the same span. As a result, $\Bc$ falls by $30$ to $60\%$ from early to late checkpoints in most series. The AdamW-frame $\Bca$ falls too, by about $35$ to $60\%$ in most series and by $8\%$ in the 350M, 20 TPP run at $\Str{=}1024$.

\textbf{This does not contradict the rising critical batch reported for language models.} \citet{kaplan2020scaling} and \citet{merrill2025critical} find that the critical batch grows as training goes on. But they measure something different: the \emph{operational} critical batch, defined by the trade-off between the number of optimizer steps and the number of training examples needed to reach a given loss. We measure the ratio of noise to signal at a frozen checkpoint. The two agree only under strong assumptions (a quadratic loss and plain SGD), and \citet{merrill2025critical} note that the noise scale need not follow the operational critical batch for language models trained with Adam. Our values of $\Bc$ also sit far below our own training batch ($64$ to $512$ sequences), so we do not read them as batch-size recommendations. Finally, our falling $\Bc$ is the opposite of the rising noise scale in \citet{mccandlish2018empirical}. Their tasks were trained close to a loss plateau, where the signal shrinks and $\Bc$ grows. Our runs, at $10$ to $40$ tokens per parameter, are still far from a plateau, and the signal is still growing.

\textbf{What drives the signal growth.} The fall in $\Bc$ comes entirely from the growing signal, so it is worth asking where that growth comes from. One known cause of rising gradient norms late in training is the interaction between weight decay and normalization layers as the learning rate decays \citep{defazio2025gradients}. If that were the whole story, the growth would just be a side effect of the cosine schedule. To test this, we trained the 350M model at 20 TPP with a Warmup-Stable-Decay schedule \citep{hu2024minicpm,hagele2024scaling}, which holds the learning rate at its peak for the first $80\%$ of training. The signal still grows $1.3$ to $2.6$ times \emph{during the constant-learning-rate phase}, so most of the growth is not caused by learning-rate decay. It fits better with the loss landscape becoming sharper as training goes on \citep{jastrzebski2020breakeven,cohen2021eos}. Learning-rate decay adds an extra boost only at short $\Str$: per-step growth is about $5$ times faster at $\Str{=}1024$, and negligible at $8192$. Under WSD the noise terms $\sigh$ and $\sigch$ actually \emph{shrink} while the signal grows, so $\Bc$ falls at least as fast as under cosine. This also means that the growth of the noise terms we report in \S\ref{sec:hch-evolution} is specific to the cosine schedule.

\section{Fit Methodology and Robustness}
\label{app:fit}
This appendix collects the details of how we fit Eq.~\ref{eq:decomp}, and how much the results depend on those choices.

\textbf{The fit.} For each checkpoint we fit Eq.~\ref{eq:decomp} by ordinary least squares, using measurements at $B\in\{16,32\}$ over a window of sequence lengths $S\in[s_{\min},\Str]$. We use two windows. The \emph{long-range window} starts at $s_{\min}=256$ for $\Str=1024$ and at $s_{\min}=1024$ for longer $\Str$, so that the fit covers the large-$S$ end of the curve; it is used for the AdamW-frame grid (Table~\ref{tab:sa-headline}, Figure~\ref{fig:sstar-adam}). The \emph{short window} starts at $s_{\min}=256$ at every $\Str$ and gives more points per fit; it is used for the gradient-frame trajectories (Figure~\ref{fig:sstar}) and for the cross-scale and cross-corpus comparisons (Tables~\ref{tab:crossscale}, \ref{tab:sa-corpus} and \ref{tab:gut-sigma}), so that every row of a comparison shares one window. Within any one comparison the two frames use the same $s_{\min}$. At long $\Str$ the gradient-frame fit on the long-range window can break down, because the raw curve turns back up at large $S$ (Appendix~\ref{app:adamx}); at 1B and $\Str{=}4096$ it gives $R^2\approx0.04$. We treat such fits as failures and do not report them as estimates. The AdamW-frame measurements at 1B extend only to $S{=}2048$ (at $B{=}16$; $B{=}32$ stops at $S{=}1024$), so for $\Str\ge2048$ the 1B values of $\Sa$ on the long-range window rest on three points and one residual degree of freedom; their standard errors are $10$ to $40\%$. At 125M and 350M the AdamW frame was measured up to $S{=}4096$ or $8192$.

\textbf{Uncertainties.} Standard errors on $\sigh$ and $\sigch$ come from the least-squares covariance. The uncertainty on the ratio $\Sstar$ follows from these by the delta method, the standard first-order approximation for the error of a function of fitted parameters. Where we report confidence intervals, they come from a bootstrap with $2000$ resamples \citep{efron1979bootstrap}.

\textbf{How much the window matters.} The fitted floor $\sigch$ is sensitive to the window: its point estimate shifts by $30$ to $50\%$ under other reasonable choices of $s_{\min}$. This is why we focus on comparisons and trends rather than absolute values. $\Sa$ is less sensitive: at 350M it moves by $15$ to $20\%$, except in the highest-$\nu$ cell, where the AdamW-frame floor is small (\S\ref{sec:masking}). The qualitative results do not depend on the window: chopping moves $\sigch$ and $\Sstar$, filtering for long documents does not, and $\Sa$ stays far more stable than $\Sg$.

\textbf{Only in-distribution lengths.} We measure only at sequence lengths the model was trained on, $S_{\mathrm{meas}}\le\Str$. A model trained at $\Str$ has never seen RoPE positions beyond it, so its gradients at longer lengths are not representative of training. In early attempts, including such lengths produced fits with $\sigh<0$, which is impossible because $\sigh$ is a variance.

\section{More on the Two Noise Terms}
\label{app:hch}
\begin{figure}[t]
\centering
\includegraphics[width=0.95\textwidth]{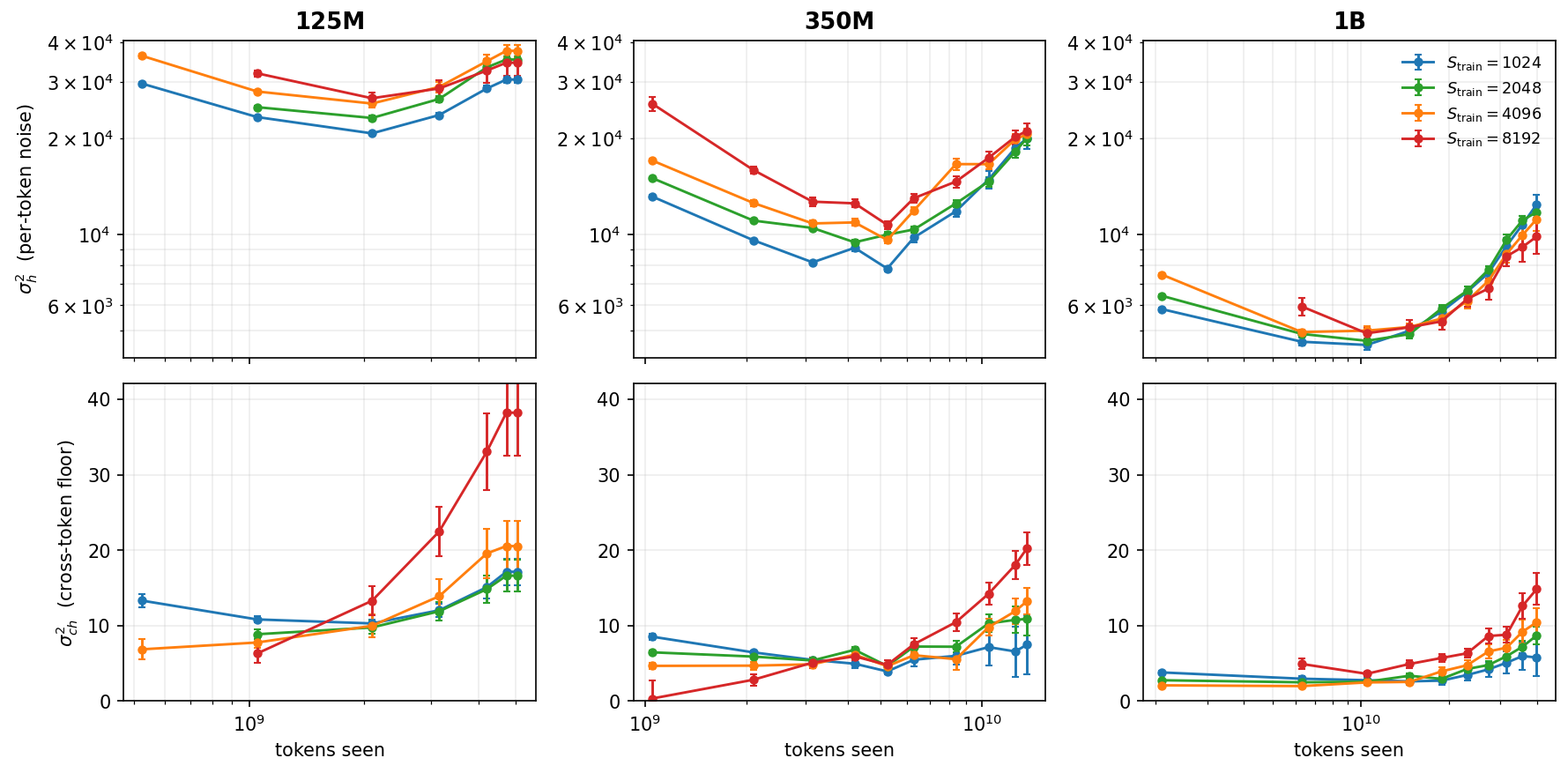}
\caption{\textbf{How the two noise terms change during training} (FineWeb-Edu, 40 TPP). Each point is a 2-term fit at one checkpoint of a diagonal run, with one colour per $\Str$ and error bars of $\pm1$ standard error. \textbf{Top:} the per-token noise $\sigh$ (log axis) is of order $10^4$, depends little on $\Str$, and is lower for larger models. It dips early in training and rises late, changing by at most about $2\times$ from the first to the last checkpoint. \textbf{Bottom:} the cross-token floor $\sigch$ (linear axis) stays roughly flat early and grows late in training, and it grows more for longer $\Str$, where each sequence holds more document boundaries. Because $\sigch$ usually grows faster than $\sigh$, $\Sstar=\sigh/\sigch$ usually falls during training. It drifts up only at $\Str{=}1024$, where $\nu\approx0$ and $\sigch$ barely grows (\S\ref{sec:sstar-varies}). Early checkpoints whose fit gives $\sigch\le0$ are left out.}
\label{fig:hch}
\end{figure}

\begin{figure}[t]
\centering
\includegraphics[width=0.86\textwidth]{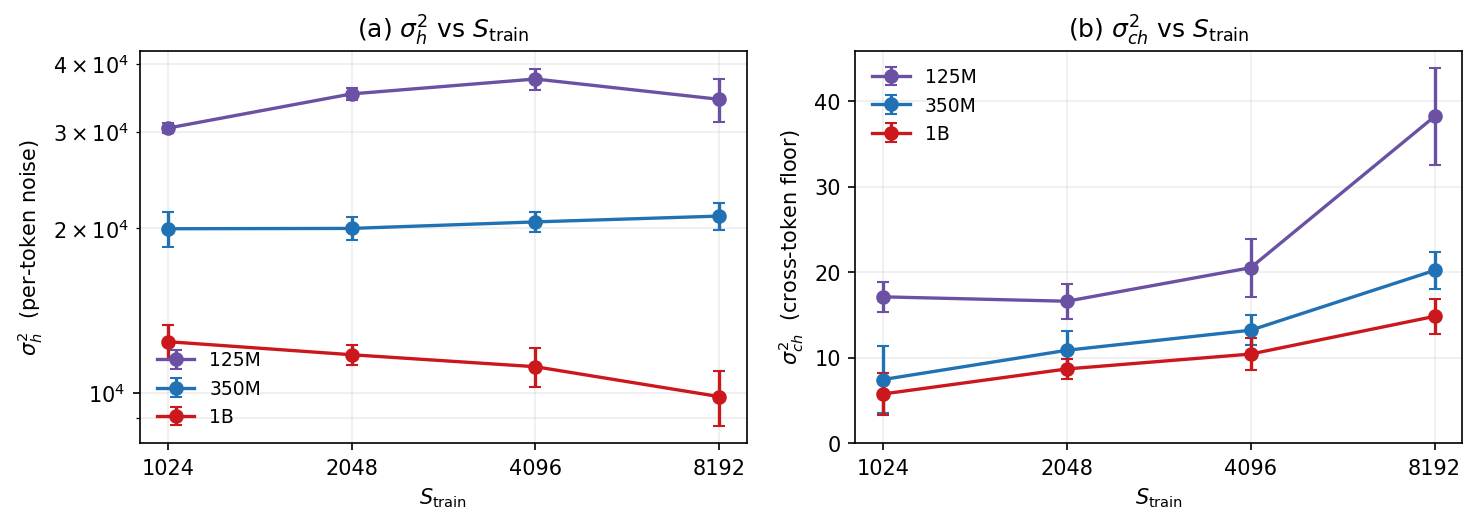}
\caption{\textbf{$\sigh$ and $\sigch$ vs $\Str$ at the final checkpoint} (FineWeb-Edu, 40 TPP), one line per model size. \textbf{(a)} $\sigh$ is nearly flat in $\Str$ and is lower for larger models. \textbf{(b)} $\sigch$ rises with $\Str$ at every size and is lower for larger models at the same $\Str$. Error bars are $\pm1$ standard error.}
\label{fig:hch-xs}
\end{figure}

This appendix gives the details behind \S\ref{sec:hch-evolution}: how $\sigh$ and $\sigch$ change during training and across the $(B,S)$ grid, and why the $1/B$ law bends at large measurement batches. Figure~\ref{fig:hch} follows both terms through training for the diagonal runs at all three scales, Figure~\ref{fig:hch-xs} plots them against $\Str$ at the final checkpoint, and Table~\ref{tab:hch} compares three ways of moving on the $(B,S)$ grid at 125M.

\textbf{During training.} Both terms grow, at different rates. $\sigh$ grows only a little: about $1.3$ to $1.5\times$ from early to late checkpoints at 125M and 350M, and up to $2\times$ at 1B. It is also lower for larger models, from about $3\times10^4$ at 125M to about $1.2\times10^4$ at 1B ($\sigh\propto N^{-0.43}$; \S\ref{sec:crossscale}), plausibly because larger models predict each token more confidently. $\sigch$ starts near zero, because the model has not yet learned to use document context, so the two-term fit is ill-posed at the earliest checkpoints. It then grows by $2$ to $6\times$. Because $\sigch$ usually grows faster than $\sigh$, $\Sstar=\sigh/\sigch$ usually falls during training. This drift is one reason we prefer the AdamW frame (\S\ref{sec:adam}).

\textbf{Across the $(B,S)$ grid.} Table~\ref{tab:hch} separates batch size from sequence length at 125M:
\begin{itemize}
\item \emph{Diagonal} ($B_{\rm tr}\!\cdot\!\Str$ fixed): both terms are nearly flat. $\sigh$ varies by only $14\%$ and $\sigch$ stays between $18$ and $20$ over an $8\times$ change in $\Str$.
\item \emph{Column} (fixed $\Str{=}2048$, vary $B_{\rm tr}$): $\sigh$ grows strongly with the training batch, roughly as $B_{\rm tr}^{0.81}$, and $\sigch$ as $B_{\rm tr}^{0.47}$. Runs trained with larger batches end up noisier.
\item \emph{Row} (fixed $B_{\rm tr}{=}256$, vary $\Str$): $\sigh$ rises $4.3\times$, and $\sigch$ rises and then falls. This row changes the tokens per step by $8\times$ as well as $\Str$, so it is the hardest to read.
\end{itemize}
Together, the three grids show that $\sigh$ follows the number of tokens per step, $B_{\rm tr}\!\cdot\!\Str$, rather than $B_{\rm tr}$ or $\Str$ alone. This fits the picture of larger-batch runs settling into sharper regions of the loss landscape \citep{hochreiter1997flat,keskar2017largebatch}, where per-token gradients vary more. The diagonal keeps the tokens per step fixed, so $\sigh$ barely moves there. This is why our controlled study uses the diagonal: any change in $\sigch$ with $\Str$ can then be traced to document structure (\S\ref{sec:nu}) rather than to a change in the training batch.

\textbf{What the floor is.} $\sigch$ is the small part of the gradient that all tokens of a document share: its topic, entities and style. It is learned, so it starts near zero and grows as the model learns to use context. It acts as a floor because this shared part stops growing once a sequence covers whole documents, since extra tokens then come from new, unrelated documents. When documents are longer than the sequence, as on Project Gutenberg, the floor never forms (Appendix~\ref{app:gut}).

\textbf{The $1/B$ law at large batches.} When we estimate $\sigh$ and $\sigch$, we use only the noise measured at $B{=}16$ and $B{=}32$, because the $1/B$ law breaks at large batches. At $B{=}128$ the per-sample noise rises $5$--$25\%$ above the flat line, and more at $B{=}256$ (Figure~\ref{fig:oneb}b, red). This rise is not a failure of the decomposition, and it cannot come from loss curvature: the weights are frozen during the measurement, and averaging $B$ truly independent sequences gives exactly $\Tr(\Sigma)/B$ at every $B$. The rise therefore means that sequences in the same measurement batch are not fully independent. If any two of them have a small positive gradient covariance $c$, the per-sample noise becomes $\Tr(\Sigma)+(B-1)\,c$, which looks flat while $(B-1)c$ is small and then grows linearly with $B$, the shape seen in Figure~\ref{fig:oneb}b. A likely source is that measurement batches are drawn from the training stream, so the sequences in one batch can share a source or domain, or be consecutive chunks of one long document. This is the design effect of \S\ref{sec:derivation} again, now with the batch as the cluster, and it fits the rise being largest at the shortest $S_{\mathrm{meas}}$, where long documents are split across the most rows. We have not isolated the cause, which would require re-measuring on shuffled held-out sequences. The window $B\in\{16,32\}$ (shaded in Figure~\ref{fig:oneb}b) stays well clear of this region.

\begin{table}[t]
\centering
\caption{\textbf{$\sigh$ and $\sigch$ on the three training grids} (125M, 10 TPP, late checkpoint). The diagonal keeps $B_{\rm tr}\!\cdot\!\Str=524$k tokens per step, the column varies $B_{\rm tr}$ at fixed $\Str$, and the row varies $\Str$ at fixed $B_{\rm tr}$. Each value comes from a 2-term fit over $B\in\{16,32\}$ and $S\in[256,\Str]$. Every fit has $R^2\ge0.996$, and the relative standard error is about $1$--$2\%$ for $\sigh$ and $3$--$6\%$ for $\sigch$. Along the column, $\sigh\propto B_{\rm tr}^{0.81}$ and $\sigch\propto B_{\rm tr}^{0.47}$.}
\label{tab:hch}
\small
\begin{tabular}{lrrrr}
\toprule
Grid & $\Str$ & $B_{\rm tr}$ & $\sigh$ & $\sigch$ \\
\midrule
\multirow{4}{*}{Diagonal ($B_{\rm tr}\!\cdot\!\Str$ fixed)}
 & 1024 & 512 & 41{,}022 & 19.3 \\
 & 2048 & 256 & 43{,}271 & 17.7 \\
 & 4096 & 128 & 44{,}218 & 18.3 \\
 & 8192 & 64  & 46{,}682 & 19.9 \\
\midrule
\multirow{4}{*}{Column (fixed $\Str{=}2048$)}
 & 2048 & 64  & 14{,}019 & \phantom{0}9.3 \\
 & 2048 & 128 & 24{,}516 & 11.4 \\
 & 2048 & 256 & 43{,}271 & 17.7 \\
 & 2048 & 512 & 74{,}885 & 24.0 \\
\midrule
\multirow{3}{*}{Row (fixed $B_{\rm tr}{=}256$)}
 & 1024 & 256 & 21{,}663 & 13.6 \\
 & 4096 & 256 & 76{,}493 & 26.8 \\
 & 8192 & 256 & 92{,}745 & 19.0 \\
\bottomrule
\end{tabular}
\end{table}

\section{More on Document Structure}
\label{app:docs}
This appendix gives the detailed document-structure results summarized in \S\ref{sec:nu}: chopping and filtering, the range of $\Sstar$ from chopped data to books, the factorization tables, the Gutenberg comparison, and the cross-scale fits.

\subsection{Chopping and filtering}
\begin{figure}[t]
\centering
\includegraphics[width=0.55\textwidth]{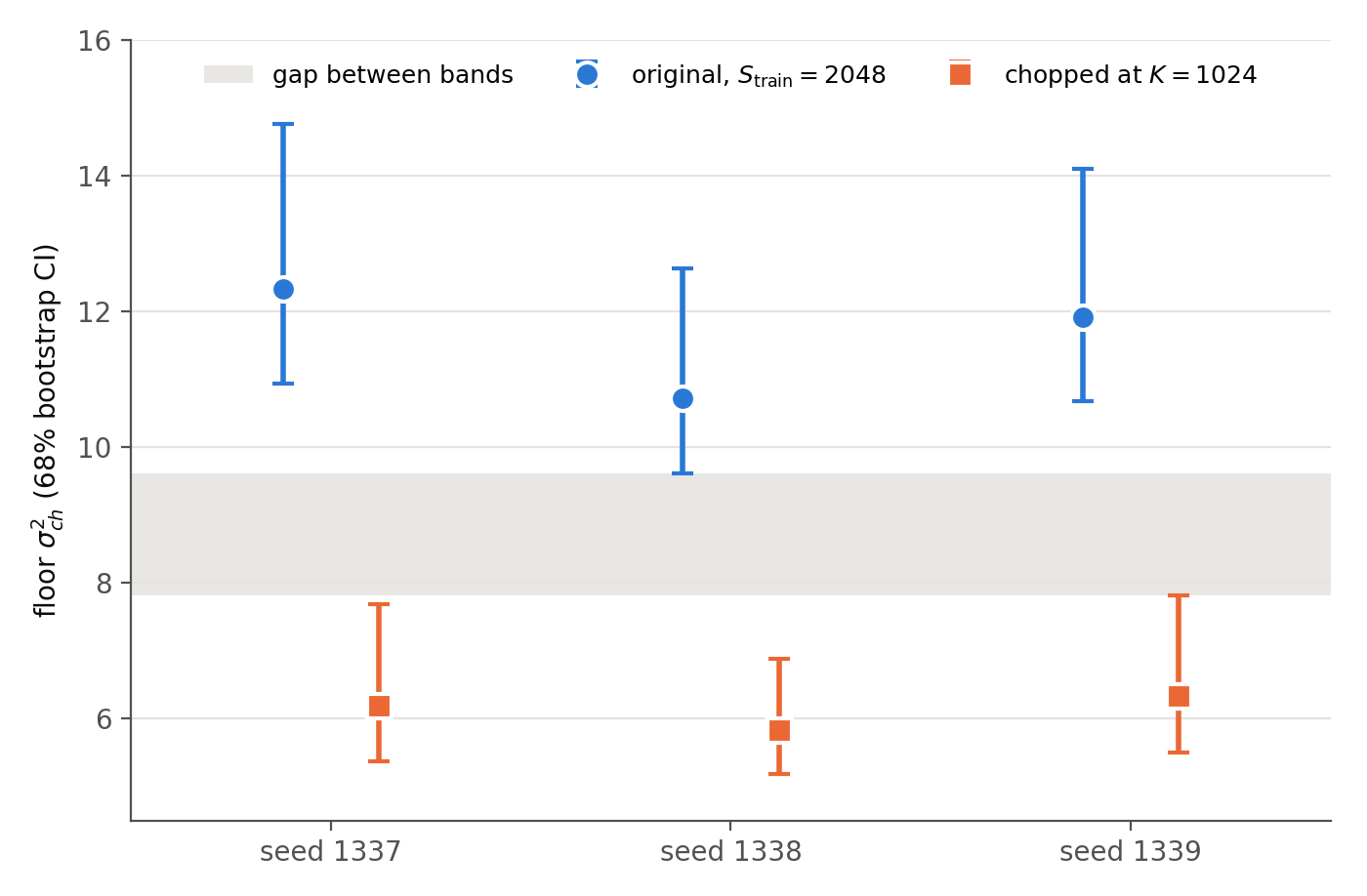}
\caption{\textbf{The chopping gap holds across seeds} (350M). Chopping documents at $K{=}1024$ roughly halves the floor $\sigch$, with the same gap in each of three random seeds, so it is not seed noise. Error bars are $68\%$ bootstrap confidence intervals.}
\label{fig:chop-seed}
\end{figure}

Figure~\ref{fig:chop-seed} repeats the 350M chopping experiment over three seeds, and Table~\ref{tab:chop} gives the full chopping results behind Figure~\ref{fig:chopping}.

\begin{table}[t]
\centering
\caption{\textbf{Full chopping results} (gradient frame, $s_{\min}{=}1024$ window). 125M is the full sweep ($\Str{=}4096$, step $1{,}200$) and 350M is the causal cell ($\Str{=}2048$, step $11$k). Chopping lowers the floor $\sigch$ and raises $\Sstar$, until the floor rebounds at the smallest $K$ (\S\ref{sec:chop}). $\sigh$ is shown only for 350M. Brackets are $68\%$ bootstrap confidence intervals \citep{efron1979bootstrap}.}
\label{tab:chop}
\small
\begin{tabular}{llcccc}
\toprule
Panel & $K$ & $\nu_{\mathrm{chop}}$ & $\sigh$ & $\sigch$ (68\% CI) & $\Sstar$ \\
\midrule
\multirow{6}{*}{125M}
 & $128$  & $31$ & --- & $25.7\,[24.2,26.3]$ & $1{,}059$ \quad(rebound) \\
 & $256$  & $15$ & --- & $7.8\,[6.7,10.6]$   & $6{,}647$ \\
 & $512$  & $7$  & --- & $9.4\,[8.6,11.2]$   & $4{,}043$ \\
 & $1024$ & $3$  & --- & $9.4\,[3.9,11.7]$   & $5{,}491$ \\
 & $2048$ & $1$  & --- & $10.4\,[1.9,31.5]$  & $4{,}437$ \\
 & orig   & $2.67$ & --- & $12.8\,[12.4,14.1]$ & $2{,}727$ \\
\midrule
\multirow{3}{*}{350M}
 & $256$  & $7$ & $28{,}344$ & $11.22\,[9.17,13.32]$ & $2{,}525$ \quad(rebound) \\
 & $1024$ & $1$ & $21{,}761$ & $\mathbf{6.20}\,[5.60,6.87]$ & $\mathbf{3{,}513}$ \quad(clean) \\
 & orig   & $0.84$ & $14{,}208$ & $12.40\,[11.59,13.24]$ & $1{,}145$ \\
\bottomrule
\end{tabular}
\end{table}

\begin{figure}[ht]
\centering
\includegraphics[width=0.95\textwidth]{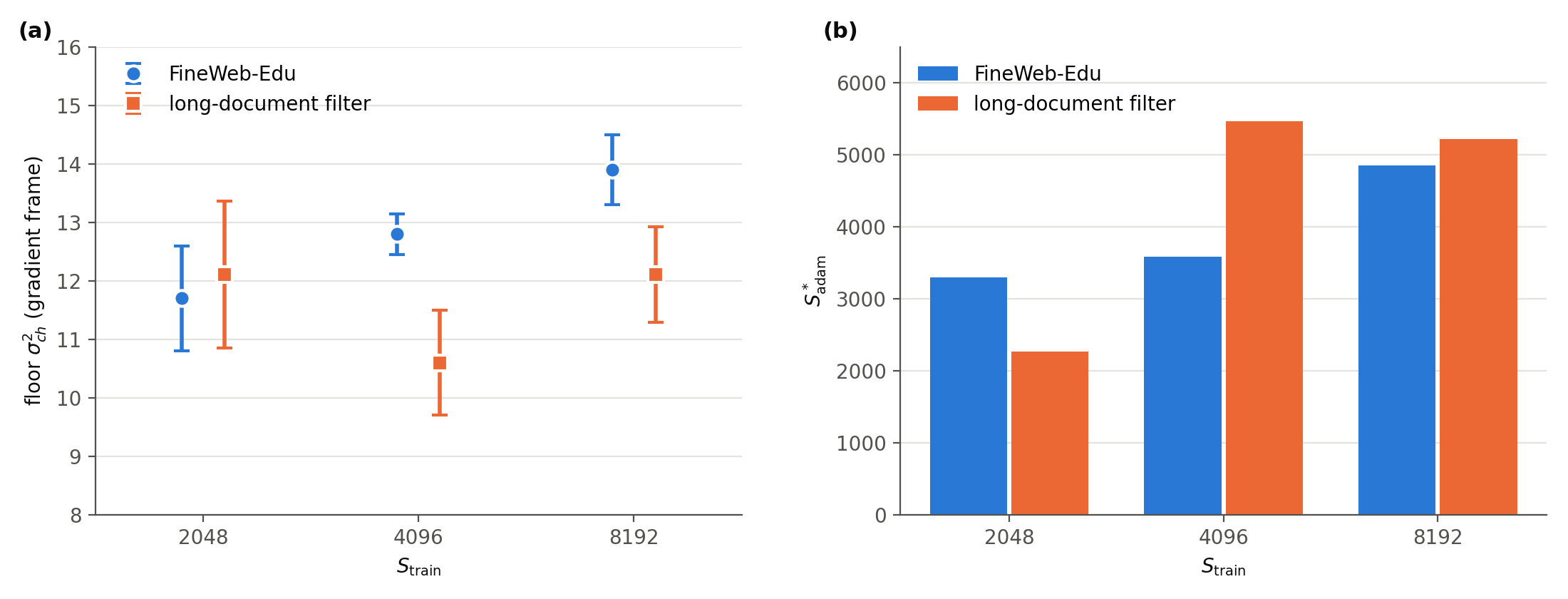}
\caption{\textbf{Long-document filter at 125M} (10 TPP). \textbf{(a)} The gradient-frame floor $\sigch$ for the original FineWeb-Edu runs and the long-document runs. Error bars are confidence intervals on the fit. \textbf{(b)} $\Sa$ for the same runs.}
\label{fig:longdoc}
\end{figure}

\textbf{Filtering for long documents does not raise the floor.} Section~\ref{sec:chop} argues that keeping only the longest documents of a corpus does not raise the floor $\sigch$. To test this, we filtered FineWeb-Edu to documents of at least 12k characters and trained the 125M model (10 TPP) from scratch at three training lengths. If longer documents gave the model more structure to learn, the floor should go up. It does not (Figure~\ref{fig:longdoc}a). At $\Str{=}2048$ the two runs are indistinguishable, and at $4096$ and $8192$ the filtered runs actually have a somewhat \emph{lower} floor. The AdamW frame tells the same story (Figure~\ref{fig:longdoc}b): $\Sa$ moves by up to about $50\%$ in either direction, with no consistent shift. This fits the reading in \S\ref{sec:chop}. The model has already learned the within-document structure this corpus supports, and filtering cannot add structure that is not there. A genuinely different corpus, such as books, does raise the floor (\S\ref{sec:gutenberg}).

\subsection{From chopped data to books}
\label{sec:sstar-data}
Chopping documents short (\S\ref{sec:chop}) and switching to the long documents of Project Gutenberg (\S\ref{sec:gutenberg}) move the same thing from opposite ends: how much long-range correlation the training data contains. Table~\ref{tab:ladder} puts the three conditions side by side for the same 350M model, optimizer and schedule. As the data carries more within-document structure, the floor $\sigch$ rises, from $6.2$ on chopped data to $12.4$ on FineWeb and $21.2$ on books. The per-token noise $\sigh$ falls at the same time, most sharply on books, which are locally easier to predict (Appendix~\ref{app:gut}). Both changes lower $\Sstar$, which falls from about $3{,}500$ to about $140$, a $25\times$ range with the model unchanged.

In practical terms, on chopped data almost any realistic training length is still in the regime where a longer sequence reduces gradient noise. On books the opposite holds: every usable length is already past $\Sstar$. Ordinary web text sits in between. Two cautions apply: the rows are not all at the same $\Str$, and the Gutenberg fit is borderline, so the table shows the direction and rough size of the effect rather than precise values.

\begin{table}[t]
\centering
\caption{\textbf{From chopped data to books, with the model fixed} (350M, gradient frame). As the data carries more within-document structure, the floor $\sigch$ rises and the per-token noise $\sigh$ falls, so $\Sstar$ drops by about $25\times$. $\Str$ is the largest cleanly fitted length for each condition. The Gutenberg fit is borderline ($R^2\approx0.78$). The FineWeb--Gutenberg ordering also holds at 1B (\S\ref{sec:gutenberg}).}
\label{tab:ladder}
\small
\begin{tabular}{lccccc}
\toprule
Condition (350M) & document length & $\Str$ & $\sigh$ & $\sigch$ & $\Sstar$ \\
\midrule
Chopped, $K{=}1024$ & $\le$$1024$ tokens & $2048$ & $21{,}761$ & $6.20$ & $3{,}513$ \\
FineWeb-Edu         & $\approx$$1.1$k tokens & $2048$ & $14{,}208$ & $12.40$ & $1{,}145$ \\
Gutenberg           & $\approx$$85$k tokens & $1024$ & $2{,}989$ & $21.2$ & $141$ \\
\bottomrule
\end{tabular}
\end{table}

\subsection{Opportunity and strength}
\textbf{The opportunity $p_{\mathrm{same}}$ is fixed by the data.} It falls as $\Str$ grows, because longer sequences pack more documents, so fewer token pairs stay inside one document (Table~\ref{tab:psame}). It also separates the two corpora sharply: at $\Str{=}2048$, FineWeb sits at $0.61$, while Gutenberg (whose books overflow the window) sits at $\approx$$1.00$. This difference is part of the corpus gap in $\sigch$ (Appendix~\ref{app:gut}).

\begin{table}[!ht]
\centering
\caption{\textbf{The opportunity $p_{\mathrm{same}}$}: the probability that two tokens in a packed sequence come from the same document (\S\ref{sec:factorization}).}
\label{tab:psame}
\small
\begin{tabular}{lccccc}
\toprule
Corpus & $\Str{=}1024$ & $2048$ & $4096$ & $8192$ & $16384$ \\
\midrule
FineWeb-Edu & $0.789$ & $0.610$ & $0.444$ & $0.325$ & $0.225$ \\
Gutenberg & $\approx$$1.00$ & $0.996$ & $\approx$$0.99$ & $\approx$$0.98$ & $\approx$$0.96$ \\
\bottomrule
\end{tabular}
\end{table}

\textbf{The strength $\sigchz$ is learned, and it generally grows with $\Str$.} If the strength were truly independent of $\Str$, then $\sigchz=\sigma_{ch}^{2,\mathrm{meas}}/p_{\mathrm{same}}$ would be constant, and a single measurement would predict $\sigch$ at every $\Str$. It is not: wherever we measure the full $\Str$ range, $\sigchz$ \emph{rises} with $\Str$ (by about $3\times$ at 125M and $13\times$ at 1B; Table~\ref{tab:sigch0}). The strength rises while the opportunity falls, and over the two lengths we measured at 350M the two nearly cancel in the product. At 1B the strength grows fast enough to beat the falling opportunity ($3.5\times$), so the cancellation breaks and $\sigch$ rises with $\Str$.

\begin{table}[t]
\centering
\caption{\textbf{The strength $\sigchz=\sigma_{ch}^{2,\mathrm{meas}}/p_{\mathrm{same}}$} (Eq.~\ref{eq:psame-fact}). It grows with $\Str$, by about $3\times$ at 125M and $13\times$ at 1B, so the strength is not independent of $\Str$. The 350M row covers only the two middle lengths, so its flatness is weak evidence. The 1B value at $\Str{=}8192$ uses an extrapolated $\sigch$.}
\label{tab:sigch0}
\small
\begin{tabular}{lccccl}
\toprule
$\sigchz$ at & $\Str{=}1024$ & $2048$ & $4096$ & $8192$ & across $\Str$ \\
\midrule
125M & $14.4$ & $19.2$ & $28.9$ & $42.7$ & grows $3.0\times$ \\
350M & --- & $20.3$ & $24.2$ & --- & flat, 2 pts ($8.8\%$) \\
1B   & $4.7$ & $16.3$ & $34.7$ & $\approx$$62$ & grows $13\times$ \\
\bottomrule
\end{tabular}
\end{table}

\subsection{FineWeb against Gutenberg}
\label{app:gut}
\begin{figure}[t]
\centering
\includegraphics[width=0.92\textwidth]{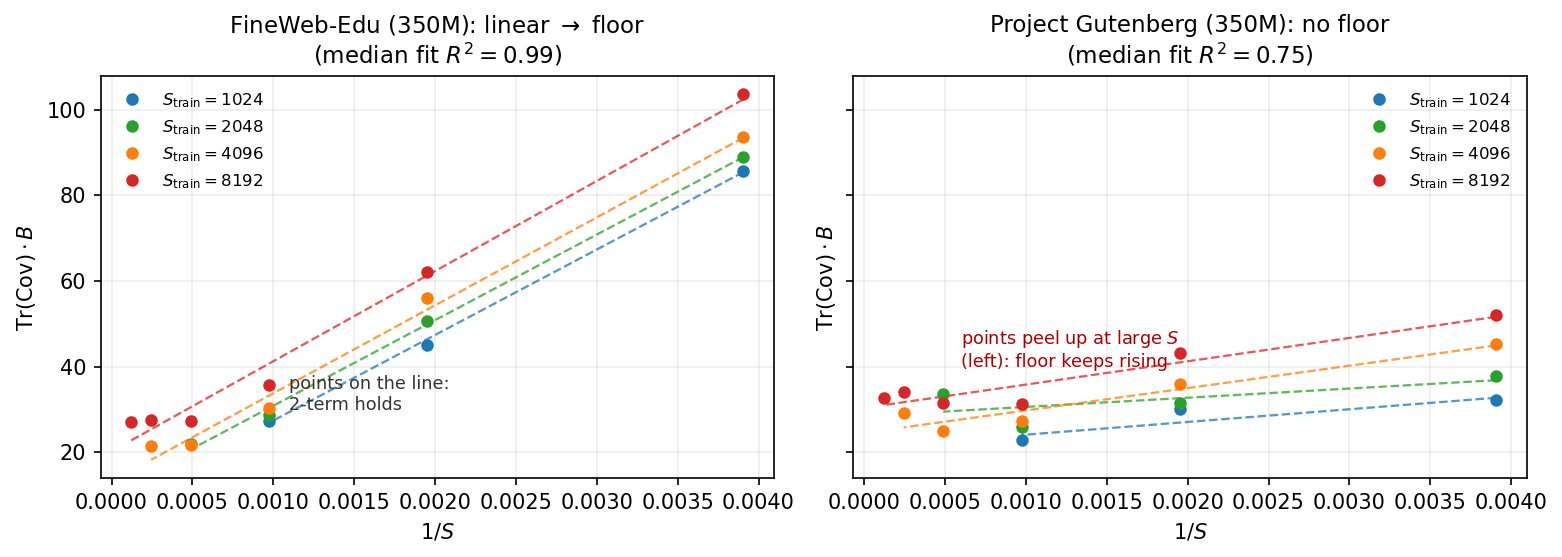}
\caption{\textbf{The 2-term form holds on FineWeb-Edu but not on long documents.} $\Tr(\Cov)\cdot B$ vs $1/S$ at the final 350M checkpoint for the four diagonal runs (one colour per $\Str$); dashed lines are per-run 2-term fits. \textbf{Left, FineWeb-Edu:} the points follow straight lines and level off toward the $\sigch$ floor at large $S$ (median $R^2{=}0.99$). \textbf{Right, Project Gutenberg} ($\nu\approx0$): at large $S$ (small $1/S$) the points rise above the fit. Within one long document the cross-token covariance keeps growing instead of levelling off, so there is no floor and the fit is poor (median $R^2{=}0.75$; at 1B, $R^2\approx0.87$).}
\label{fig:gut-misspec}
\end{figure}

\begin{figure}[t]
\centering
\includegraphics[width=0.97\textwidth]{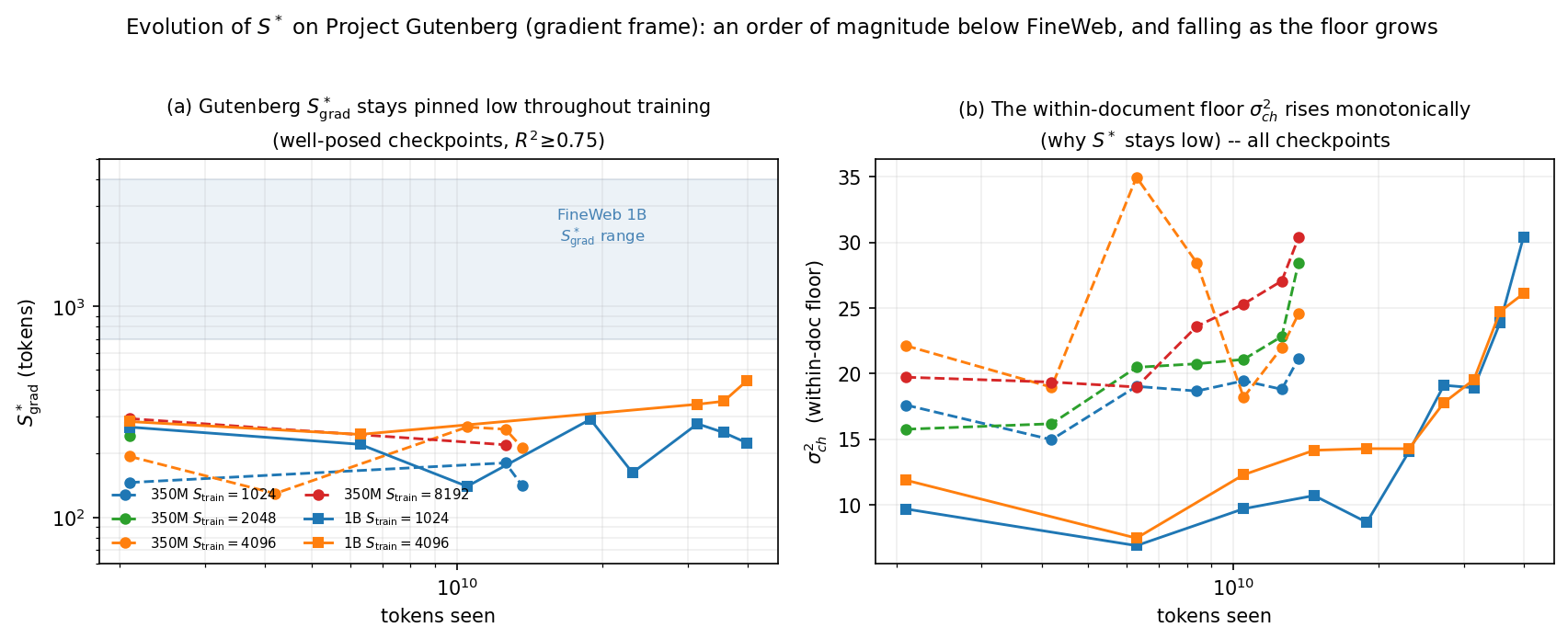}
\caption{\textbf{Gradient-frame $\Sstar$ on Gutenberg over training} (the Gutenberg version of Figure~\ref{fig:sstar}). \textbf{(a)} $\Sg$ vs tokens seen, one line per $\Str$, at 350M and 1B (fits with $R^2\!\ge\!0.75$). It stays pinned near $100$--$450$ for the whole run, roughly $5$--$20\times$ below the FineWeb 1B band (shaded), because the within-book floor is already large early on. \textbf{(b)} The floor $\sigch$ rises through training as the model learns more long-range structure, which keeps $\Sg$ low.}
\label{fig:gut-evol}
\end{figure}

\textbf{Long documents have no floor.} The two-term form assumes that the noise settles to a floor as $S$ grows. That happens once a sequence covers whole documents, because after that there is no new within-document correlation to add. On FineWeb, documents ($\approx$1.1k tokens) are shorter than $\Str$, so the curve levels off well inside the measured range (Figure~\ref{fig:gut-misspec}, left). On Gutenberg it never does. A book ($\approx$85k tokens) is far longer than any $\Str$, so the model keeps finding new long-range correlations as $S$ grows, and the points rise above the two-term fit at large $S$ (Figure~\ref{fig:gut-misspec}, right). The fit quality drops ($R^2$ of $0.7$ to $0.9$, against $\ge0.98$ on FineWeb), and the fitted $\Sg$ is noisy (Figure~\ref{fig:gut-evol}a). This is a structural limit of the gradient-frame fit on long documents, not a measurement error. That the decomposition breaks exactly where document boundaries disappear is itself evidence that document structure sets the floor.

\textbf{Why the two terms differ between corpora} (Table~\ref{tab:gut-sigma}, at 1B). At $\Str{=}1024$ the floor is $5.3\times$ higher on Gutenberg ($30.4$ against $5.8$). A book is one long, coherent story, so even distant tokens share content and their gradients point the same way. Part of the gap is dilution: a book fills the whole window ($p_{\mathrm{same}}\approx1$; Table~\ref{tab:psame}), while FineWeb packs several documents into each window ($p_{\mathrm{same}}=0.79$), which accounts for a factor of about $1.3$. The rest reflects a stronger correlation within books. The per-token noise moves the other way: it is $1.8\times$ lower on Gutenberg, because literary prose is easier to predict token by token than varied educational web text. Both effects lower $\Sg$, by about $10\times$ in total. At $\Str{=}4096$ the $\sigh$ gap closes, and the corpus difference is almost entirely in the floor.

\begin{table}[t]
\centering
\caption{\textbf{FineWeb vs Gutenberg at 1B (gradient frame, end-of-run).} Books have a \emph{lower} per-token noise $\sigh$ (locally more predictable) and a much \emph{higher} within-document floor $\sigch$ (long coherent documents); both depress $\Sg$. Arrows read FineWeb~$\to$~Gutenberg with the ratio.}
\label{tab:gut-sigma}
\small
\begin{tabular}{lccc}
\toprule
$\Str$ & $\sigh$ (FW~$\to$~Gut) & $\sigch$ (FW~$\to$~Gut) & $\Sg$ (FW~$\to$~Gut) \\
\midrule
$1024$ & $12{,}414\to6{,}841$ ($0.55\times$) & $5.8\to30.4$ ($5.3\times$) & $2{,}145\to225$ ($0.10\times$) \\
$4096$ & $11{,}171\to11{,}590$ ($1.0\times$) & $10.5\to26.1$ ($2.5\times$) & $1{,}069\to444$ ($0.42\times$) \\
\bottomrule
\end{tabular}
\end{table}

\subsection{Cross-scale fits}
On log-log axes the three points of Table~\ref{tab:crossscale} give $\sigh\propto N^{-0.43}$ and $\sigch\propto N^{-0.52}$, with nominal model sizes. The two exponents are close, and the floor has a $40$ to $50\%$ standard error at 350M and 1B, so we do not claim a scaling law for $\Sg$: with three points and errors this large, its slope ($\approx N^{+0.09}$) is consistent with zero.

\section{More on the AdamW Frame}
\label{app:adamx}
This appendix gives the comparison of the two frames across scale behind \S\ref{sec:sa-stable}, an explanation of why the preconditioner absorbs the gradient-frame U-shape, the corpus comparison, and the $\Sa$ trajectories through training.

\begin{figure}[t]
\centering
\includegraphics[width=0.98\textwidth]{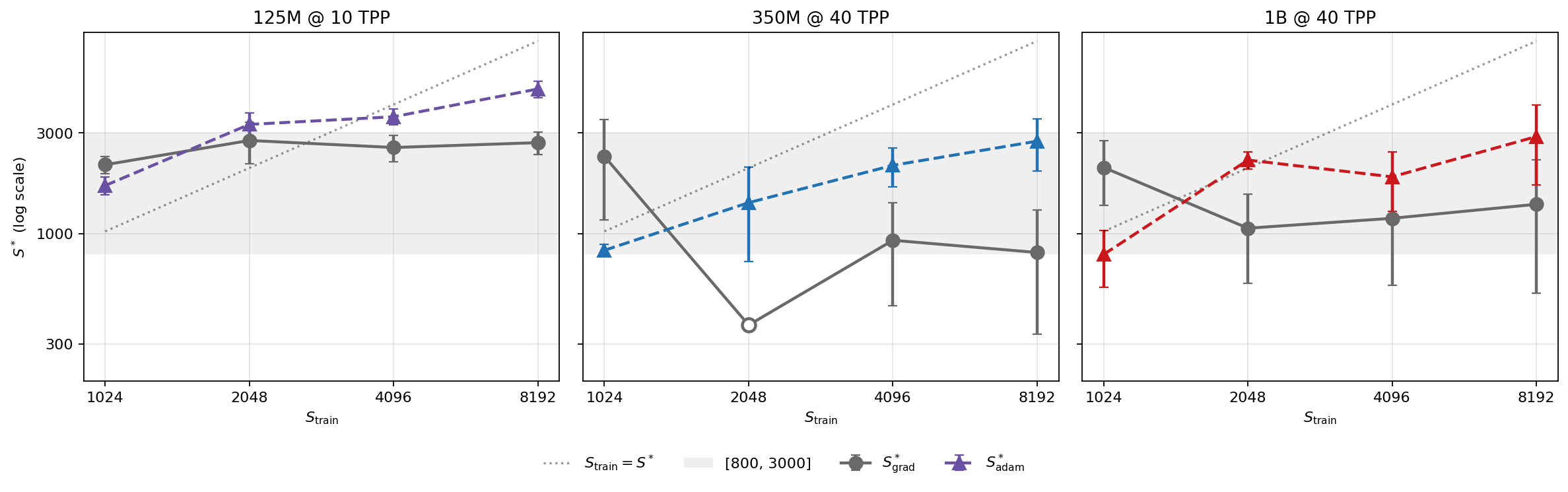}
\caption{\textbf{$\Sg$ (solid) vs $\Sa$ (dashed) across scale} (FineWeb, final checkpoint). Both frames are fit on the same AdamW-frame measurements and the long-range window; error bars are $\pm1$ standard error. The hollow marker is a failed fit ($R^2{=}0.24$, 350M at $\Str{=}2048$). The gradient-frame $\Sg$ falls between $\Str{=}1024$ and $2048$ at 350M and 1B and then stays roughly flat, with large errors; the AdamW-frame $\Sa$ rises with $\Str$ (with one small reversal at 1B, within the errors) and stays in the $[800,3000]$ band (shaded) at 350M and 1B. The under-trained 125M/10\,TPP panel sits above the band. At 1B both frames use measurements up to $S{=}2048$ only. The dotted line marks $\Str=\Sstar$.}
\label{fig:framesplit}
\end{figure}

\begin{figure}[t]
\centering
\includegraphics[width=0.85\textwidth]{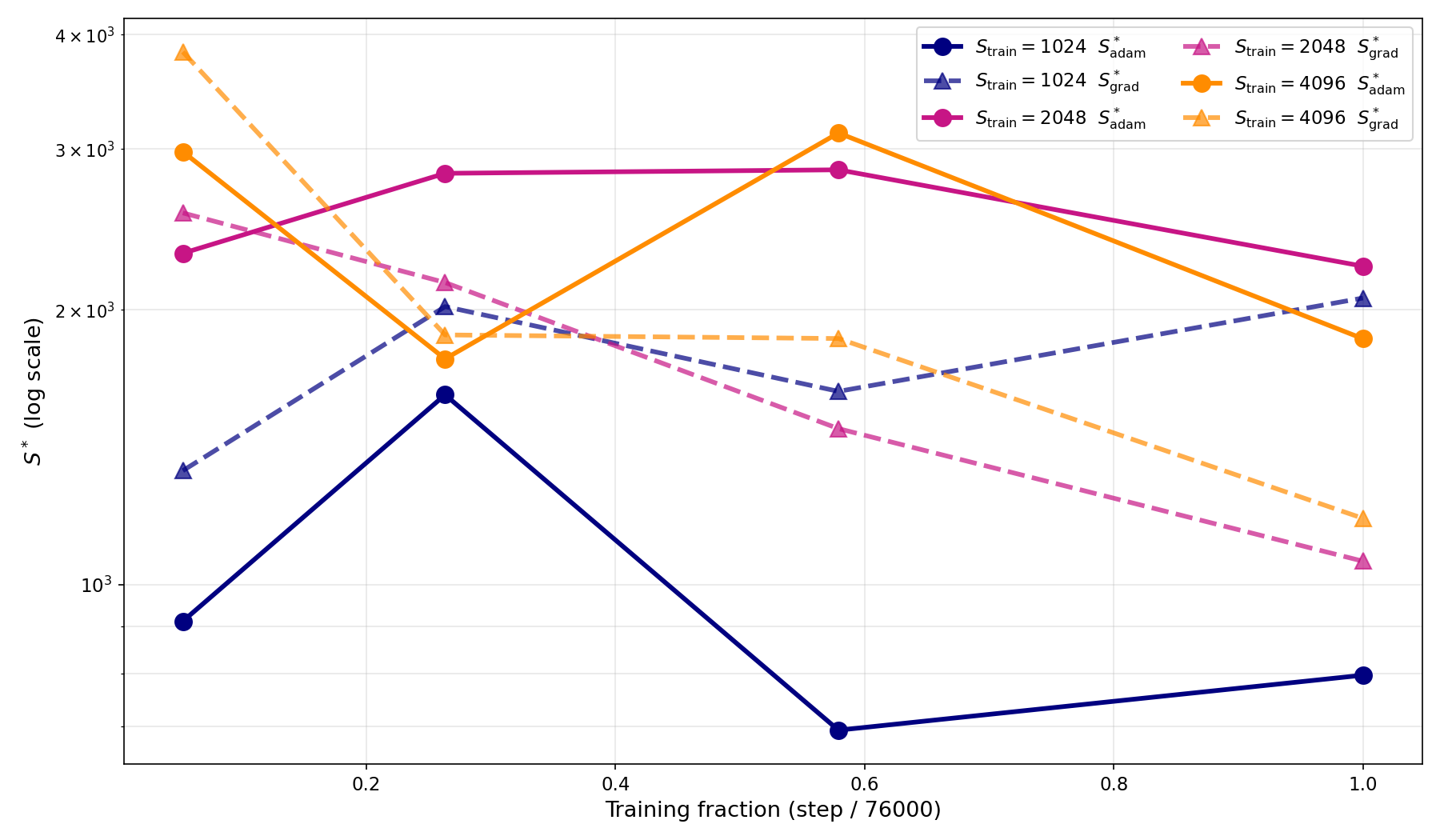}
\caption{\textbf{1B trajectory, both frames.} Through training at 1B, the gradient-frame $\Sg$ (dashed) at $\Str{=}2048$ and $4096$ drifts down by $2$ to $3\times$ as the late U-shape develops, while the AdamW-frame $\Sa$ (solid) stays within or near the $[800,3000]$ band. Same data, same checkpoints; the only difference is the $\hat v$-weighting.}
\label{fig:collapse}
\end{figure}

\textbf{Why the preconditioner absorbs the U-shape.} In the gradient frame, the noise curve $\Tr(\Cov)\cdot B$ sometimes turns back \emph{up} at large $S$ instead of settling onto the floor. This happens on Gutenberg (Figure~\ref{fig:gut-misspec}) and in the high-$\nu$ FineWeb cells at 1B, and it drives the downward drift of $\Sg$ in Figure~\ref{fig:collapse}. It comes from a small set of parameters that nearly every token uses, such as general attention heads and common MLP projections. Late in training and at long $\Str$, these start to pick up new long-range correlations, partly across documents, which add variance as $S$ grows instead of averaging away. But the same parameters receive large gradients at every step, so they have the largest $\hat v$, and AdamW divides them down. In the update that AdamW applies, their contribution is small and the curve stays monotone in $S$. We can see this directly at 350M, the largest model where both frames were measured at $S{=}4096$: at $\Str{=}4096$ and $8192$ the raw curve at $B{=}16$ is flat or rising between $S{=}2048$ and $4096$ ($22.1\to22.8$ and $27.4\to28.0$), while the AdamW-frame curve keeps falling ($2.00\to1.65$ and $2.23\to1.77$, in units of $10^{11}$). At 1B the gradient-frame fit on the long-range window breaks down ($R^2\approx0.04$) once the $S{=}4096$ point is included; the AdamW frame was not measured at that point, so at 1B this comparison rests on the 350M evidence and on the smaller models (Appendix~\ref{app:fit}).

\textbf{Why the corpus gap shrinks in the AdamW frame.} A harder corpus makes the model less certain almost everywhere, so it raises nearly every parameter's gradient by roughly the same factor, and $\hat v$, $\sigh$, and $\sigch$ all grow together. Dividing by $\hat v$ cancels that common factor and leaves only the balance between per-token and cross-token variance. That balance depends on how much within-document structure the data has and how the model uses it, and it is similar for the two natural-text corpora once scale is removed. What does \emph{not} cancel is the real structural difference between them: a packed book is one long coherent document ($p_{\mathrm{same}}\!\approx\!1$; Table~\ref{tab:psame}), so its floor is undiluted, while FineWeb's short documents dilute theirs. This is why the two bands overlap but do not coincide: the remaining $2.6\times$ likely reflects this real difference in structure, whereas most of the $9.5\times$ gap in $\Sg$ was overall gradient scale.

\begin{figure}[t]
\centering
\includegraphics[width=0.95\textwidth]{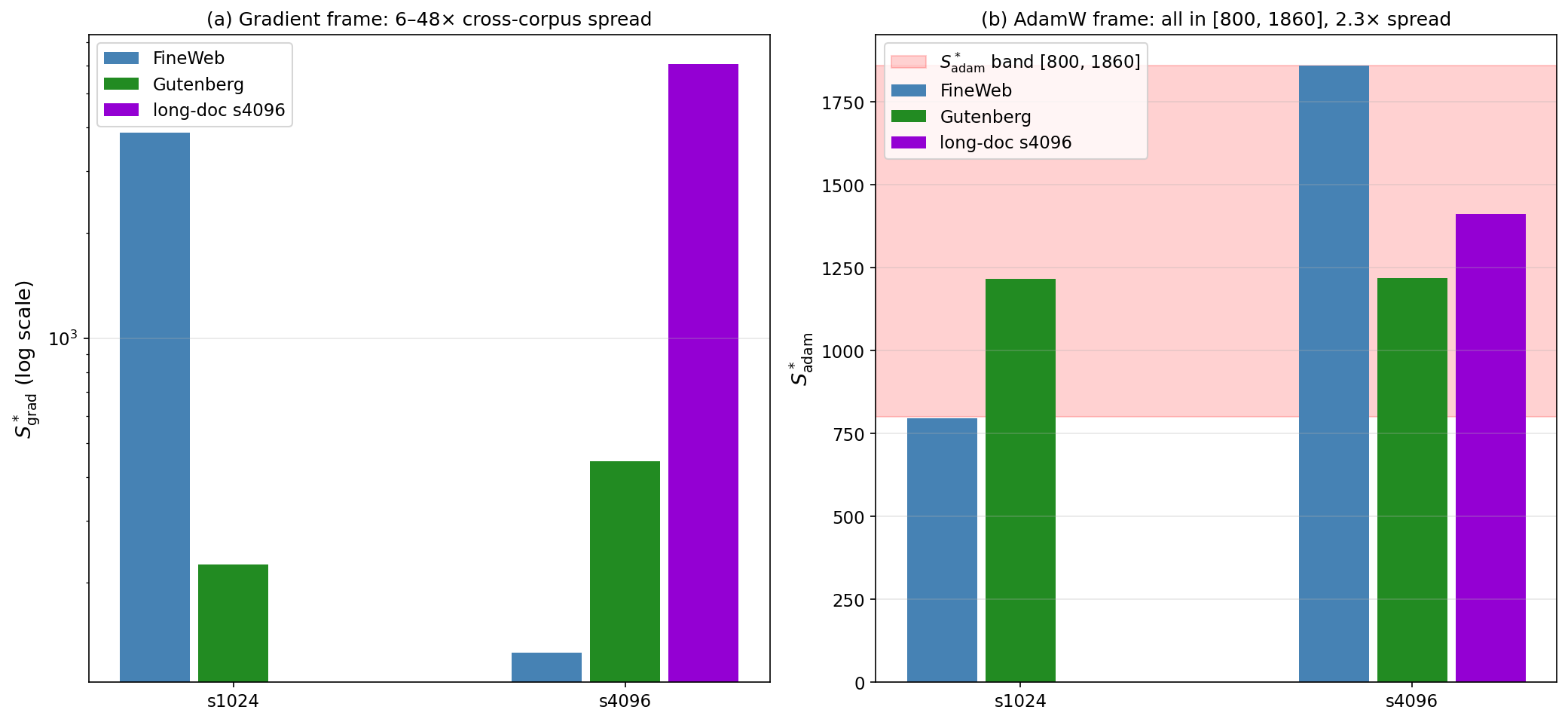}
\caption{\textbf{$\Sa$ normalizes the corpus gap at 1B.} \textbf{(a)} In the gradient frame (log scale), $\Sg$ spans orders of magnitude across FineWeb, Gutenberg, and the long-document cells. \textbf{(b)} In the AdamW frame, the $\hat v$-weighting removes the corpus-dependent gradient scale and puts every condition inside the $[800,1{,}860]$ band.}
\label{fig:corpus}
\end{figure}

\begin{table}[t]
\centering
\caption{\textbf{$\Sa$ is stable through training, at both scales} ($\nu{=}0$ anchor $\Str{=}1024$, 40 TPP). At 350M, $\Sa$ holds between $833$ and $1{,}635$ across the whole run, while the gradient-frame $\Sg$ drifts steadily from $1{,}295$ to $2{,}324$. At 1B, $\Sa$ holds in $[693,1{,}614]$ and settles to $796$. The two runs are sampled at different checkpoints (the 1B run is $76$k steps long).}
\label{tab:sa-evolution}
\small
\begin{tabular}{lccccccc}
\toprule
\multicolumn{8}{c}{\textit{350M @ 40 TPP}\quad($\Sa\in[833,1{,}635]$; gradient-frame $\Sg$ drifts $1{,}295\!\to\!2{,}324$)}\\
\midrule
Step (k) & $4$ & $8$ & $12$ & $16$ & $20$ & $24$ & $26$ (final) \\
$\Sa$ & $928$ & $1{,}038$ & $967$ & $1{,}635$ & $888$ & $1{,}225$ & $833$ \\
\bottomrule
\end{tabular}

\vspace{0.7em}

\begin{tabular}{lcccc}
\toprule
\multicolumn{5}{c}{\textit{1B @ 40 TPP}\quad($\Sa\in[693,1{,}614]$; settles to $796$)}\\
\midrule
Step (k) & $4$ & $20$ & $44$ & $76$ (final) \\
$\Sa$ & $913$ & $1{,}614$ & $693$ & $796$ \\
\bottomrule
\end{tabular}
\end{table}

\section{More on Loss, Capability, and Masking}
\label{app:consx}
This appendix collects the supporting results for \S\ref{sec:consequences}: validation loss on other corpora, loss against $\nu$, the sequence-length sweep at 1B, the masking mechanism, and a practitioner checklist.

\textbf{\underline{The result is not specific to FineWeb-Edu.}} For two panels we also kept held-out losses on other corpora: code, math, and WikiText \citep{merity2017pointer} at 350M/20\,TPP, and WikiText at 1B/40\,TPP (Table~\ref{tab:valloss-domains}). Both panels tell the same story as FineWeb-Edu: the loss minimum sits near the regime boundary, and training at other lengths costs little. The best $\Str$ shifts a little from corpus to corpus, which is expected because these corpora differ from the FineWeb-Edu training data. The one exception to the small cost is code at 350M, the noisiest of these evaluations, where the loss varies more across $\Str$.

\begin{table}[t]
\centering
\caption{\textbf{Held-out validation loss on other corpora}, for the two panels where we kept these logs. The lowest value in each column of a panel is in \textbf{bold}. \emph{350M @ 20 TPP:} code, math, and WikiText evaluations run during training at the run's own context length, read at the checkpoint with the best FineWeb-Edu loss. The FineWeb-Edu column repeats the 350M/20 rows of Table~\ref{tab:valloss}. \emph{1B @ 40 TPP:} the best FineWeb-Edu loss from Table~\ref{tab:valloss}, plus a separate WikiText evaluation of the final checkpoint at a fixed context of $1024$ tokens; code and math were not evaluated (---). Absolute values are not comparable across panels or protocols, but the trend in $\Str$ within a panel is. In both panels the minimum sits near the regime boundary, and going past it costs little. $\nu$ is from Table~\ref{tab:nu} and $\Sa$ from Table~\ref{tab:sa-headline}.}
\label{tab:valloss-domains}
\small
\begin{tabular}{llcccccc}
\toprule
Panel & $\Str$ & $\nu$ & $\Sa$ & FineWeb-Edu & code & math & WikiText \\
\midrule
\multirow{3}{*}{350M @ 20 TPP}
 & $1024$ & $0.00$ & $970$    & $\mathbf{2.838}$ & $2.538$ & $2.901$ & $3.961$ \\
 & $2048$ & $0.84$ & $1{,}731$ & $2.844$ & $\mathbf{2.288}$ & $2.858$ & $\mathbf{3.885}$ \\
 & $4096$ & $2.67$ & $2{,}975$ & $2.875$ & $2.561$ & $\mathbf{2.830}$ & $3.888$ \\
\midrule
\multirow{4}{*}{1B \ @ 40 TPP}
 & $1024$ & $0.00$ & $796$    & $2.401$ & --- & --- & $\mathbf{3.758}$ \\
 & $2048$ & $0.84$ & $2{,}232$ & $\mathbf{2.398}$ & --- & --- & $3.819$ \\
 & $4096$ & $2.67$ & $1{,}859$ & $2.404$ & --- & --- & $3.869$ \\
 & $8192$ & $6.35$ & $2{,}886$ & $2.417$ & --- & --- & $3.863$ \\
\bottomrule
\end{tabular}
\end{table}

\begin{figure}[t]
\centering
\includegraphics[width=0.62\textwidth]{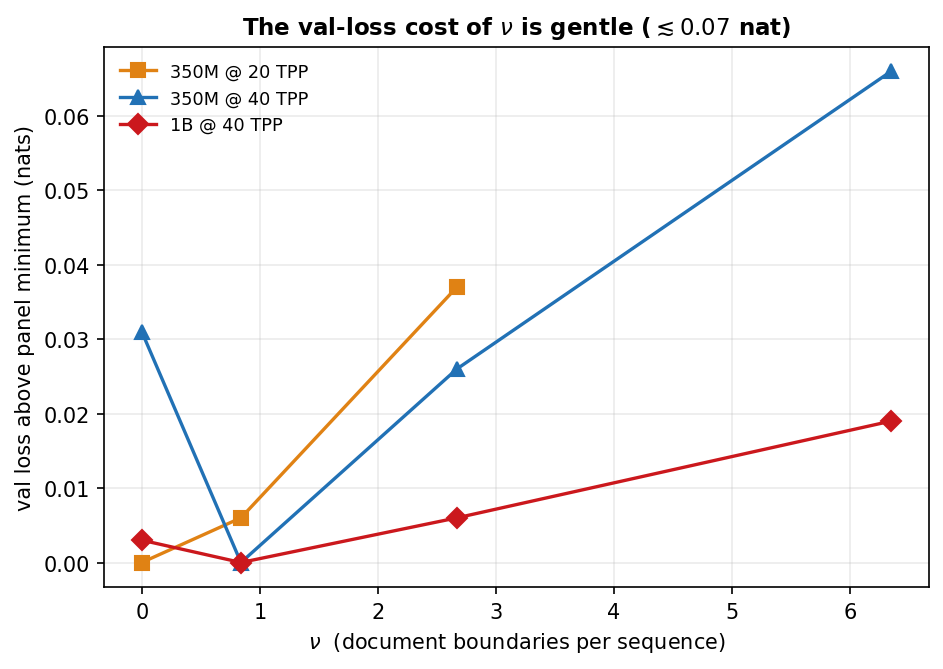}
\caption{\textbf{Packing more documents into each sequence costs little in validation loss.} Loss relative to each panel's minimum, plotted against $\nu$, for the three well-trained panels (the noisy 125M/10\,TPP panel is in Table~\ref{tab:valloss}). Even at $\nu\approx6$, about seven documents per sequence, the loss rises by less than $0.07\nats$. Compare the much larger capability cost in Table~\ref{tab:downstream}.}
\label{fig:valloss}
\end{figure}

\subsection{On a standard corpus, longer sequences alone cost little}
\label{sec:seqlen-sweep}
In Table~\ref{tab:downstream} we see two ways of raising $\nu$: longer sequences and chopped documents. A practitioner usually faces only the first: on a fixed, ordinary corpus, what does a longer training length cost? Table~\ref{tab:seqlen} isolates this case. The corpus is FineWeb throughout, only $\Str$ changes, and $\nu$ rises only as fast as packing requires.

\textbf{\underline{Benchmarks decline slowly.}} The benchmark average falls by a few points over a $16\times$ range of $\Str$, and most of the drop comes after $\Str{=}4096$, once $\Str$ is well past $\Sa$. This is the message of \S\ref{sec:valloss}, now seen in capability: overshooting $\Sa$ costs a little, but there is no cliff, because a longer $\Str$ on a normal corpus raises $\nu$ only slowly.

\textbf{\underline{Long-document perplexity barely moves.}} Across the sweep, held-out Gutenberg perplexity wanders up and down within a factor of about two, with no clear trend. Chopping, by contrast, raises the same perplexity by orders of magnitude (Table~\ref{tab:downstream}). The long-document cliff therefore comes from breaking documents apart, not from training at a long $\Str$.

\textbf{\underline{Low $\nu$ is not enough on its own.}} A run trained only on long FineWeb documents ($\nu\approx0$, $\Str{=}4096$) scores between the standard runs at $\Str=4096$ and $8192$, and well below the $\Str{=}1024$ run. Pushing $\nu$ to zero by selecting long documents does not by itself restore capability, possibly because the long-document subset differs in content from the full corpus.

\begin{table}[t]
\centering
\caption{\textbf{Raising only $\Str$ at 1B} (FineWeb, final checkpoints). With the corpus fixed, the benchmark average drops by a few points and long-document Gutenberg perplexity stays within a factor of about two. Compare the chopping cliff in Table~\ref{tab:downstream}, which uses the same evaluation suite and perplexity protocol. The bottom row, a run on long FineWeb documents only ($\nu\approx0$), is shown for contrast.}
\label{tab:seqlen}
\small
\begin{tabular}{lccccccc}
\toprule
$\Str$ & $\nu$ & MMLU & HellaSw. & ARC-E & ARC-C & \textbf{avg} & PPL$_{\rm Gut}$ \\
\midrule
$1024$  & $0$    & $30.40$ & $50.33$ & $45.92$ & $33.70$ & $\mathbf{40.09}$ & $89.8$ \\
$2048$  & $0.8$  & $30.41$ & $49.70$ & $46.84$ & $32.17$ & $39.78$ & $115.5$ \\
$4096$  & $2.7$  & $30.19$ & $48.65$ & $45.41$ & $33.28$ & $39.38$ & $90.6$ \\
$8192$  & $6.3$  & $29.77$ & $46.61$ & $42.13$ & $31.31$ & $37.46$ & $172.1$ \\
$16384$ & $13.7$ & $29.76$ & $46.68$ & $43.56$ & $31.83$ & $37.96$ & $121.1$ \\
\midrule
\multicolumn{8}{l}{\emph{Long-document-filtered FineWeb ($\nu\approx0$ by construction):}} \\
$4096$  & ${\sim}0$ & $29.95$ & $44.14$ & $46.89$ & $31.06$ & $38.01$ & $135.1$ \\
\bottomrule
\end{tabular}
\end{table}

\subsection{The masking mechanism}
\label{app:masking-mech}
This subsection looks at masking (\S\ref{sec:masking}) in the gradient frame. Averaged over $\Str$, masking lowers the per-token noise $\sigh$ by about $23\%$ and leaves the within-document floor $\sigch$ unchanged, as expected, because masking blocks only attention between documents and cannot touch a quantity defined within one. It also makes the two-term fit clean at every $\Str$ ($R^2\ge0.96$ per run).

Broken down by parameter group (Tables~\ref{tab:masking-mech} and~\ref{tab:masking-traj}), masking removes \emph{noise} from \texttt{mlp\_proj}, the group that carries most of the noise, late in training, and removes \emph{signal} from \texttt{attention\_qkv} early in training. The signal drop is the revealing part. Without masking, the model spends part of its training learning to ignore documents it should never have seen: attending to an unrelated document hurts the next-token prediction, so the attention weights receive a large, consistent gradient pushing those scores down. Masking builds the boundaries into the architecture, so this work disappears and both the signal and the loss go down.

\begin{table}[t]
\centering
\caption{\textbf{Masking does two separate things, in two parameter groups} (350M/40\,TPP, compared at matched training steps). Entries are masked/unmasked ratios of the noise $\sigh$ (measured at small $S$) and the signal $\lVert\mu_g\rVert^2$ (measured at $\Str$). The drop in total noise comes from \texttt{mlp\_proj} and appears late in training. The drop in total signal comes from \texttt{attention\_qkv} and appears early. The floor $\sigch$ does not change.}
\label{tab:masking-mech}
\small
\begin{tabular}{lccl}
\toprule
parameter group & $\sigh$ (noise) msk/unm & $\lVert\mu_g\rVert^2$ (signal) msk/unm & note \\
\midrule
\texttt{mlp\_proj}       & $0.58$\ ($-42\%$) & $0.95$\ ($-5\%$)  & dominates total noise ($\sim$$45\%$) \\
\texttt{attention\_qkv}  & $0.85$\ ($-15\%$) & $0.65$\ ($-35\%$) & dominates total signal ($4\times$ next) \\
\texttt{mlp\_fc}         & $0.96$            & $0.92$            & --- \\
\texttt{attention\_proj} & $1.14$            & $0.76$            & --- \\
embedding                & $1.10$            & $1.00$            & --- \\
layernorm                & $1.04$            & $0.72$            & --- \\
\bottomrule
\end{tabular}
\end{table}

\begin{table}[t]
\centering
\caption{\textbf{The signal drops early and the noise drops late} (350M/40\,TPP; masked/unmasked ratios at matched steps, averaged over $\Str$). The signal $\lVert\mu\rVert^2$ is already about $23\%$ lower by step $8$k and settles near $-35\%$. The noise $\sigh$ barely changes until late in training, then falls to about $-23\%$ between steps $16$k and $26$k. The floor $\sigch$ shows no consistent change.}
\label{tab:masking-traj}
\small
\begin{tabular}{cccc}
\toprule
step & $\sigh$ (noise) msk/unm & $\lVert\mu\rVert^2$ (signal) msk/unm & $\sigch$ (floor) msk/unm \\
\midrule
$4{,}000$  & $0.96$ & $0.94$ & $1.42$ \\
$8{,}000$  & $0.94$ & $0.77$ & $1.03$ \\
$12{,}000$ & $0.90$ & $0.69$ & $0.98$ \\
$16{,}000$ & $0.82$ & $0.67$ & $1.11$ \\
$20{,}000$ & $0.84$ & $0.60$ & $0.95$ \\
$24{,}000$ & $0.77$ & $0.66$ & $1.10$ \\
$26{,}000$ & $0.77$ & $0.65$ & $1.05$ \\
\bottomrule
\end{tabular}
\end{table}

\subsection{Practitioner checklist}
\label{sec:practitioner}
\begin{figure}[t]
\centering
\includegraphics[width=0.95\textwidth]{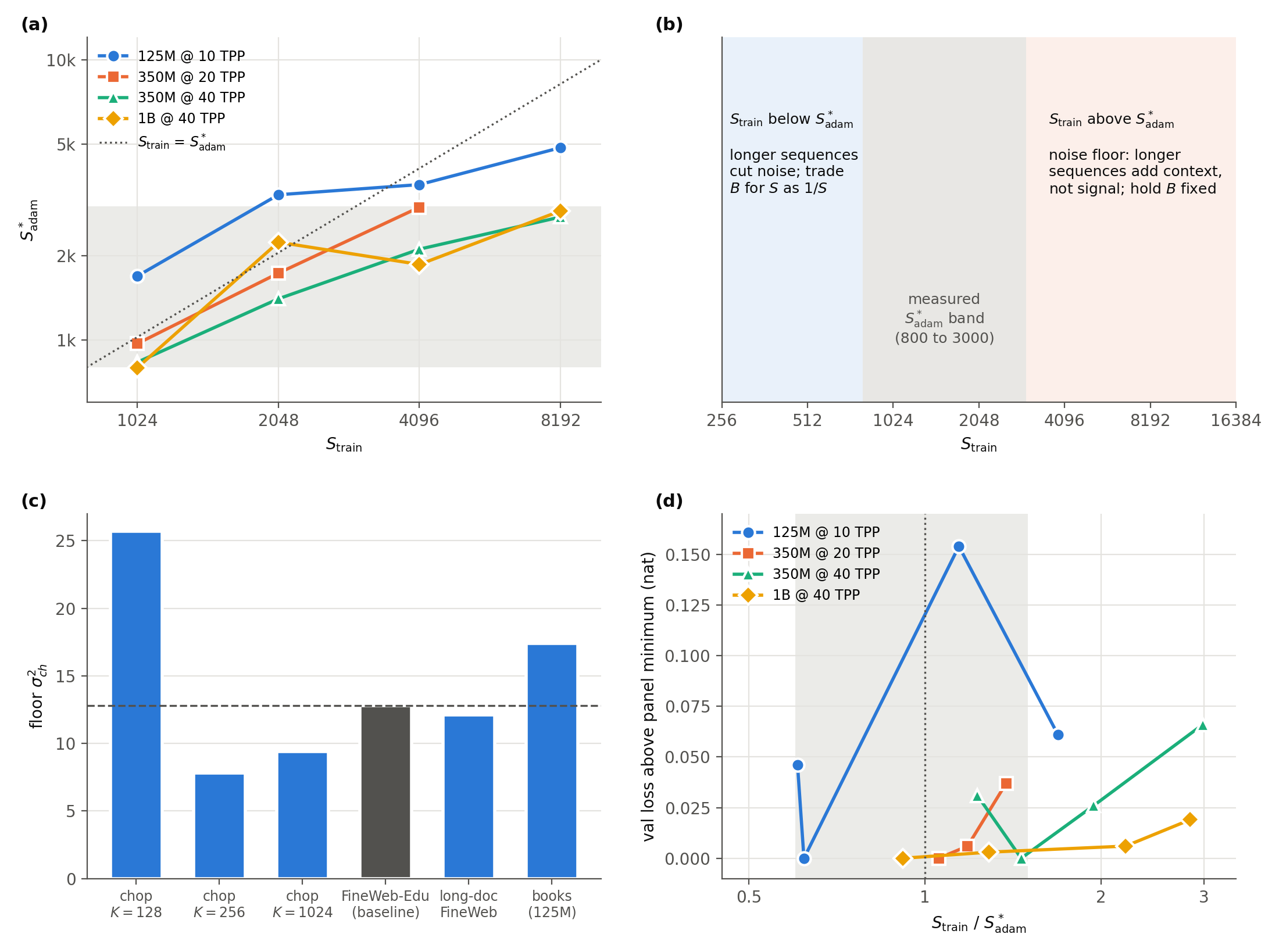}
\caption{\textbf{Practitioner summary.} \textbf{(a)} $\Sa$ for each scale and training length, with the line $\Str=\Sa$; the shaded band ($800$ to $3000$) holds most measured values of $\Sa$. \textbf{(b)} The regime map: below the band, a longer sequence still cuts gradient noise and batch can be traded for sequence length; above it, a longer sequence adds context but not signal, and the batch should be held fixed (\S\ref{sec:rule}). \textbf{(c)} How data choices move the floor $\sigch$ (gradient frame) relative to the FineWeb-Edu baseline (dashed): chopping documents at different lengths $K$ (\S\ref{sec:chop}), filtering for long documents, and training on books. \textbf{(d)} Held-out validation loss above each panel's minimum, against $\Str/\Sa$ (Table~\ref{tab:valloss}); the shaded region is $0.6\le\Str/\Sa\le1.5$.}
\label{fig:summary}
\end{figure}

The results of this section lead to a short checklist for choosing the training sequence length and the data that goes with it; Figure~\ref{fig:summary} collects the evidence behind it. Section~\ref{sec:rule} gives the matching rule for batch size.
\begin{itemize}
\item \textbf{Choose $\Str$ from $\Sa$, not from habit.} Estimate $\Sa$ once, from an early checkpoint (\S\ref{sec:sa-early}). For the scales and corpora in this paper it falls mostly between $800$ and $3000$. Because it grows with the training length, measure it at the length you plan to train at. Run the bulk of training at an $\Str$ close to $\Sa$, roughly between $0.6\,\Sa$ and $1.5\,\Sa$, where held-out loss is lowest (Table~\ref{tab:valloss}); the same picture holds on other held-out corpora (Table~\ref{tab:valloss-domains}). Below $\Sa$, a longer sequence still reduces gradient noise. Above it, a longer sequence buys long-context capability but no further noise reduction.
\item \textbf{Going past $\Sa$ costs little in loss, so do it on purpose when you need long context.} In the three well-trained panels, training past $\Sa$ raises the validation loss by less than $0.07\nats$, even at $\nu\approx6$ (Figure~\ref{fig:valloss}), and the cost shrinks with scale. If you need a long context window, a long-$\Str$ stage is affordable. Plan it for the capability it brings, not for gradient efficiency.
\item \textbf{Watch $\nu$, not just the loss.} Packing many documents into each sequence barely moves the loss but can hurt capability. At 1B, raising $\Str$ on FineWeb from $1024$ to $8192$ lowers the benchmark average by about $2.6$ points while the loss barely changes, and chopping documents into short pieces drives the average to chance (Table~\ref{tab:downstream}), although chopping also breaks documents apart. Keep $\nu$ low by matching the data to $\Str$: pack short documents only at short $\Str$, and build long-$\Str$ stages from genuinely long documents, so that each sequence stays close to a single document.
\item \textbf{If you must train at long $\Str$ on short documents, mask attention across documents.} Intra-document masking removes the high-$\nu$ problem. It keeps $\Sa$ near $1{,}000$ and improves loss most where $\nu$ is highest (Table~\ref{tab:masking}). It is the architectural alternative to collecting long documents.
\item \textbf{Low $\nu$ helps, but it is not enough.} Selecting only long documents pushes $\nu$ to zero but does not by itself restore capability (\S\ref{sec:seqlen-sweep}), and models trained on books score near chance on these benchmarks despite $\nu\approx0$ (Table~\ref{tab:downstream}). How well the training corpus matches the target domain matters separately.
\end{itemize}

\end{document}